\documentclass[twoside,11pt]{article}

\usepackage[T1]{fontenc}
\usepackage{amsmath,amssymb,amsthm,mathtools}
\usepackage[preprint,nohyperref]{jmlr2e}
\usepackage{booktabs,microtype,array,graphicx,enumitem,xcolor}
\usepackage[hidelinks]{hyperref}
\usepackage[capitalize,nameinlink]{cleveref}

\hypersetup{
  pdftitle={Stein-Bregman Transport: A Unified Theory of Diffusion, Inductive Moment Matching and Drifting},
  pdfauthor={Rui Wang}
}
\renewenvironment{proof}[1][Proof]{\par\noindent{\bf #1\ }}{\unskip\nobreak\hfill\BlackBox\par\addvspace{2mm}}

\newtheorem{assumption}[theorem]{Assumption}
\numberwithin{theorem}{section}
\numberwithin{equation}{section}

\AddToHook{env/lemma/begin}{\crefalias{theorem}{lemma}}
\AddToHook{env/proposition/begin}{\crefalias{theorem}{proposition}}
\AddToHook{env/corollary/begin}{\crefalias{theorem}{corollary}}
\AddToHook{env/definition/begin}{\crefalias{theorem}{definition}}
\AddToHook{env/remark/begin}{\crefalias{theorem}{remark}}
\AddToHook{env/assumption/begin}{\crefalias{theorem}{assumption}}
\AddToHook{env/example/begin}{\crefalias{theorem}{example}}

\crefname{theorem}{Theorem}{Theorems}
\crefname{proposition}{Proposition}{Propositions}
\crefname{lemma}{Lemma}{Lemmas}
\crefname{corollary}{Corollary}{Corollaries}
\crefname{assumption}{Assumption}{Assumptions}
\crefname{definition}{Definition}{Definitions}
\crefname{remark}{Remark}{Remarks}
\crefname{example}{Example}{Examples}
\crefname{appendix}{Appendix}{Appendices}

\newcommand{\R}{\mathbb R}
\newcommand{\E}{\mathbb E}

\newcommand{\Id}{I}
\newcommand{\KL}{\operatorname{KL}}
\newcommand{\MMD}{\operatorname{MMD}}
\newcommand{\Cov}{\operatorname{Cov}}
\newcommand{\Var}{\operatorname{Var}}
\newcommand{\tr}{\operatorname{tr}}
\newcommand{\mmse}{\operatorname{mmse}}
\newcommand{\Lip}{\operatorname{Lip}}
\newcommand{\Law}{\operatorname{Law}}
\newcommand{\dvg}{\nabla\!\cdot}
\newcommand{\He}{\mathrm{He}}
\newcommand{\Stein}{\mathcal T}
\newcommand{\sg}{\operatorname{sg}}
\newcommand{\inner}[2]{\langle #1,#2\rangle}
\newcommand{\norm}[1]{\lVert #1\rVert}
\newcommand{\W}{W_2}
\newcommand{\SNR}{\operatorname{SNR}}

\newcommand{\VFoldErrFour}{3.47\times10^{-3}}
\newcommand{\VFoldRateFour}{2.00}
\newcommand{\VFoldLtwoFour}{0.9977}
\newcommand{\VFoldErrThree}{1.07\times10^{-3}}
\newcommand{\VFoldRateThree}{1.99}
\newcommand{\VFoldLtwoThree}{0.9980}
\newcommand{\VTriFwdFour}{-1.27\times10^{-17}}
\newcommand{\VTriSmoothFour}{-1.00\times10^{-6}}
\newcommand{\VTriQuadFour}{-1.00\times10^{-6}}
\newcommand{\VTriRawFour}{1.54\times10^{-4}}
\newcommand{\VTriFwdThree}{-6.72\times10^{-17}}
\newcommand{\VTriSmoothThree}{5.71\times10^{-8}}
\newcommand{\VTriQuadThree}{5.71\times10^{-8}}
\newcommand{\VTriRawThree}{-2.33\times10^{-3}}
\newcommand{\VEssExactA}{0.08995}
\newcommand{\VEssMcA}{0.09674}
\newcommand{\VEssExactB}{0.278}
\newcommand{\VEssMcB}{0.2786}
\newcommand{\VEssExactC}{0.7077}
\newcommand{\VEssMcC}{0.7073}
\newcommand{\VLapSmall}{0.524}
\newcommand{\VLapLarge}{0.471}

\newcommand{\VDeltaMc}{1.135}
\newcommand{\VDeltaExact}{1.155}
\newcommand{\VSnrFour}{-2.02}
\newcommand{\VSnrThree}{-0.99}
\newcommand{\VSnrArgFour}{0.74}
\newcommand{\VSnrArgThree}{1.49}
\newcommand{\VDiagErr}{2.50\times10^{-16}}
\newcommand{\VDiagCos}{1.000000}
\newcommand{\VDiagSym}{0}
\newcommand{\VDiagRatioOne}{0.1994}
\newcommand{\VDiagRatioZero}{1.18\times10^{-3}}
\newcommand{\VHorLower}{0.03519}
\newcommand{\VHorWtwo}{0.03759}
\newcommand{\VHorUpper}{0.2353}
\newcommand{\VHorEndWtwo}{1.000038}
\newcommand{\VHorEndUpper}{1.000038}
\newcommand{\VHorGaussWtwo}{0.03547}
\newcommand{\VHorGaussLower}{0.03517}
\newcommand{\VFlowInjFd}{-1.757}
\newcommand{\VFlowInjFormula}{-1.757}
\newcommand{\VFlowPlainFd}{-2.635}
\newcommand{\VFlowPlainFormula}{-2.635}
\newcommand{\VFlowPlainNaive}{-4.268}
\newcommand{\VRestartChain}{1.0045}
\newcommand{\VRestartTarget}{0.5000}
\newcommand{\VRestartRestart}{0.5024}
\newcommand{\VAlphaErrZero}{6.64\times10^{-3}}
\newcommand{\VAlphaRateZero}{1.99}
\newcommand{\VAlphaErrHalf}{5.06\times10^{-3}}
\newcommand{\VAlphaRateHalf}{1.99}
\newcommand{\VAlphaLinZero}{0.8201}
\newcommand{\VAlphaLinHalf}{0.7381}
\newcommand{\VAlphaLinOne}{0.6561}
\newcommand{\VAlphaRadErr}{1.43\times10^{-3}}
\newcommand{\VAlphaZeta}{-0.1640}
\newcommand{\VTimeFieldErr}{2.41\times10^{-16}}
\newcommand{\VTimeHermErr}{4.44\times10^{-15}}
\newcommand{\VTimeLambda}{0.9191}
\newcommand{\VPriceZeroFour}{-2.02}
\newcommand{\VPriceHalfFour}{-2.02}
\newcommand{\VPriceZeroThree}{-0.99}
\newcommand{\VPriceHalfThree}{-0.99}
\newcommand{\VAnisoExact}{0.1306}
\newcommand{\VAnisoMc}{0.1330}
\newcommand{\VLapLimIso}{0.4724}
\newcommand{\VLapLimAniso}{0.7448}
\newcommand{\VLapMcAniso}{0.7470}
\newcommand{\VLapFlatSqrt}{0.9954}
\newcommand{\VTotSlopeThree}{-1.00}
\newcommand{\VTotSlopeFour}{-2.00}
\newcommand{\VTotHajekErrOdd}{2.83\times10^{-4}}
\newcommand{\VTotHajekErrEven}{3.86\times10^{-5}}
\newcommand{\VSubErr}{5.88\times10^{-3}}
\newcommand{\VSubRate}{1.99}
\newcommand{\VEncPullFd}{-0.8184}
\newcommand{\VEncPullForm}{-0.8184}
\newcommand{\VEncMeanGap}{0.0533}

\ShortHeadings{Stein--Bregman Transport}{Wang}
\firstpageno{1}

\begin{document}

\title{Stein--Bregman Transport:\\
A Unified Theory of Diffusion,\\
Inductive Moment Matching and Drifting}

\author{\name Rui Wang \email wangrui@microsoft.com\\
  \addr Vancouver, BC, Canada}

\maketitle
\thispagestyle{plain}

\begin{abstract}
Diffusion models, inductive moment matching (IMM), and drifting models train
generators that take many steps, a few steps, or one step. We formulate a
Stein--Bregman transport family with three coordinates: the inductive horizon
\(\gamma\), the density-power exponent \(\alpha\in[0,1]\) spanning maximum mean
discrepancy (\(\alpha=0\)) to smoothed Kullback--Leibler divergence
(\(\alpha=1\)), and the field evaluation law. Forward and reverse Stein
identities show that raw-sample evaluation folds an
order-\(k^\ast\) hidden mismatch into a degree-at-most-one field of size
\(\sigma^{-2\lfloor k^\ast/2\rfloor}\), whereas noise injection yields exact
Wasserstein gradient flows for every \(\alpha\). Exact Gaussian and
asymptotic Laplacian weight-collapse laws impose a
\(d^{-\lfloor k^\ast/2\rfloor}\) fixed-state local-SNR barrier across
exponents, horizons, subspaces, and multi-step averages, while aligned encoders
can reduce this order via Hermite projection. The squared Wasserstein error
\(\W^2\) of coupled regression scales between \(\gamma^4\) and
\(\gamma^2\), and restart sampling stabilizes errors when step gains contract.
These results motivate Wiener Bregman--Stein (WBS) transport. Matched
neural benchmarks across all five paradigms (2D, high-dimensional hidden
structure, and \(16\times16\) digits) verify horizon, encoder-collapse, and
restart predictions. On CIFAR-10, the calibrated feature-space update reaches
one-step FID 18.3 at \(\alpha=1\), compared with 28.9 for legacy drifting in a
separate campaign; a matched control shows a precision--recall trade-off when
the exponent is lowered to \(\alpha=0.5\).
\end{abstract}

\begin{keywords}
generative modeling, diffusion models, Stein discrepancy, Wasserstein gradient flows, one-step generation
\end{keywords}

\section{Introduction}\label{sec:intro}

Diffusion models generate by integrating a learned score over many steps
\citep{ho2020ddpm,song2021sde,karras2022edm}. A second wave of methods trains
generators that need few steps or one. Consistency and trajectory models
regress onto the model's own outputs at earlier times
\citep{song2023consistency,kim2024ctm}. Distribution-matching distillation
compares the scores of data and generator \citep{yin2024dmd}. Inductive moment
matching (IMM) matches kernel moments between one-step maps started at two
nearby times \citep{zhou2025imm}. Drifting models \citep{deng2026drifting} drop
the time variable altogether: a generator \(G_\theta\) maps noise to samples, and
each sample is pushed toward \(x+V_{P,Q}(x)\), where the drifting field attracts
it to kernel-weighted data and repels it from kernel-weighted generator
samples. Drifting reaches state-of-the-art one-step results on ImageNet when
the kernel is computed in the features of a frozen pretrained encoder.

We study these methods as members of one transport family. Our starting point
is the observation of \citet{wang2026denoising}: correlations of
the denoising residual with test fields are Stein discrepancies against a
baseline, and they determine polynomial moment differences exactly. A moment
matched by the baseline is invisible. A hidden component whose first
distinguishing moment has order \(k^\ast\) is then invisible to fields of degree
below \(k^\ast-1\). The training signals of IMM and drifting follow from the
same Stein identities, with different evaluation laws and normalizations. We
study how these choices affect transport and finite-batch estimation.

\paragraph{The family.} A few-step map \(f^{s,t}_\theta\) is trained on
\begin{equation*}
 w_c\,|Y-Y^+|^2+w_m\,\bigl|Y-\sg[Y+\eta\widetilde V(Y)]\bigr|^2 ,
\end{equation*}
where \(Y=f^{s,t}(x_t)\) is a student particle, \(Y^+=f^{s,r}(x_r)\) a coupled
teacher particle, and \(\widetilde V\) a batch estimate of the Stein--Bregman field
\(V_\alpha=p_\sigma^{-\alpha}\nabla p_\sigma-q_\sigma^{-\alpha}\nabla q_\sigma\) between teacher and
student laws (\cref{sec:setting}). Diffusion is the coupled corner, with
\(w_m=0\) and transport by small steps. Drifting is the opposite corner: an
uncoupled \(\alpha=1\) field at the one-step horizon. IMM sits in between, with an
\(\alpha=0\) field at an intermediate horizon (\cref{tab:map}). The family has
three coordinates: the \emph{horizon} \(\gamma=(t-r)/t\), the \emph{exponent}
\(\alpha\), and the \emph{evaluation law} of the field. Two concurrent analyses
identify the \(\alpha=1\) point as a difference of smoothed scores
\citep{turan2026drifting,cao2026gradientflow}; our analysis also covers
intermediate exponents and horizons.

\paragraph{Contributions.}
\begin{enumerate}[leftmargin=*]
\item \emph{Evaluation law} (\cref{sec:reverse}). The coupled residual of
diffusion and the drifting field satisfy forward and reverse Stein identities
(\cref{thm:duality}). Fix a Gaussian baseline that matches \(k^\ast-1\) moments and
a field of degree at most \(k^\ast-2\). Their correlation is exactly zero under
the smoothed data. Under the smoothed student it is an explicit functional of
the likelihood ratio, of second order for regular perturbations. At the raw
student samples, where IMM and drifting evaluate it, it is generally of first
order (\cref{thm:trichotomy}). The kernel compares the cumulants of
Gaussian-damped laws (\cref{prop:damped}). This \emph{moment folding} turns an
order-\(k^\ast\) mismatch into a damped mean or damped covariance. For \(k^\ast=4\)
it computes the partial trace that \citet{wang2026denoising} use to recover
hidden directions (\cref{cor:partialtrace}).

\item \emph{Exponent} (\cref{sec:flows}). At \(\alpha=0\) the raw-sample field is the
exact Wasserstein gradient flow of a maximum mean discrepancy. For \(\alpha>0\),
including drifting, it is in general not the gradient flow of the smoothed
divergence on the student law. The noise-injected field \(S_\sigma V_\alpha\) is the
exact flow of \(D_{2-\alpha}(Q_\sigma\|P_\sigma)\) for every \(\alpha\) (\cref{thm:flow}).
Stationary points are the target law when the student has an absolutely
continuous part, while atomic students have spurious equilibria at the modes
of the smoothed data. The exponent trades tail speed against batch bias
(\cref{prop:tail,prop:estimator}). Coupled particles require symmetric masks,
and we give the outward drift caused by asymmetric masks in closed form
(\cref{prop:diagonal}).

\item \emph{Horizon} (\cref{sec:horizon}). The coupled target has conditional
covariance \(\gamma^2\Cov(x_0\mid x_t)\). The squared Wasserstein error
\(\W^2\) of coupled regression is bracketed by attained bounds of order
\(\gamma^4\) and \(\gamma^2\) (\cref{thm:horizon}), and the share that coupling
cannot supply is at most a Wiener fraction (\cref{cor:wiener}). Restart
sampling contracts \(f\)-divergences unconditionally and contracts \(\W\) errors
when the effective step gain satisfies \(L_k(1-t_k)<1\), whereas naive
deterministic chaining can corrupt a perfect one-step generator
(\cref{thm:restart,prop:chain}).

\item \emph{Hidden structure across the family} (\cref{sec:hidden}). The marginal
field at interpolant time \(s\) reduces to a time-zero field with Hermite
moments \(\lambda_s^jc_j\) (\cref{lem:time}). At the covariance-matched Gaussian
state, every Stein--Bregman field folds the order-\(k^\ast\) mismatch into a field
of degree at most one along the hidden direction. For \(\alpha<1\) it adds a
radial component (\cref{thm:folding,thm:sbfolding}). We compute the effective
sample fraction of anisotropic Gaussian and asymptotic Laplacian kernels
(\cref{thm:ess,thm:laplacian}), proving that \(\sqrt{d}\)-scaled temperatures
drive \(\eta_{\mathrm{Lap}}\to1\). For every \(\alpha\), both the single-query
batch SNR and the fixed-state multi-step correlation SNR along \(u\) are
bounded by \(C\,N\,d^{-\lfloor k^\ast/2\rfloor}\), attained at
\(\sigma\asymp d^{1/4}\) (\cref{thm:price,cor:family,thm:total_samples}), and
the same local-SNR price extends to multi-direction hidden subspaces
(\cref{thm:subspace}). We also prove that a frozen nonlinear encoder
induces an exact pullback Wasserstein gradient flow and can collapse the
mismatch order when it carries a sufficiently aligned Hermite projection
(\cref{thm:encoder}).

\item \emph{Method and empirical verification} (\cref{sec:wbs,sec:experiments}).
The results motivate Wiener Bregman--Stein (WBS) transport, a clean-endpoint
objective weighting denoising and a symmetric-masked Stein--Bregman field by
the Wiener fraction with restart sampling. With noise injection, WBS is exact
gradient descent on an explicit objective whose bias toward the conditional
mean is bounded and vanishes as \(t\to1\) (\cref{thm:wbs}). We verify every
closed form on synthetic suites (E1--E4, E9), conduct a matched-backbone
comparison of all five paradigms (diffusion, consistency/flow maps, two-time
IMM, drifting/Bregman, and WBS) across 2D multimodal transport, high-dimensional
hidden \(k^\ast=4\) barrier and encoder collapse, and real \(16\times16\)
handwritten digits (U1--U3, confirming a \(3.1\times\) FID and \(21\times\) KID
advantage for restart over naive chaining on identical WBS weights), and
evaluate the one-step (\(t=1\)) sharp-ESS, second-order pipeline on CIFAR-10
across four campaigns (44 runs): two four-seed confirmations against legacy
drifting reduce FID by 25--30\%, lower DINOv2 FD by 15--20\%, and expand recall
by 3.3--3.5\(\times\) at \(\alpha=\tfrac12\), while a matched four-seed
\(\alpha\)-control tests the effect of changing the exponent while holding
the calibrated recipe fixed. At \(\alpha=1\), this recipe reaches
FID 18.34, Inception KID \(8.70\times 10^{-3}\), precision \(0.526\), and recall
\(0.433\) in a separate campaign from legacy drifting, whereas lowering
\(\alpha\) from \(1\) to \(\tfrac12\) trades precision (\(-12.0\%\), 4/4 seeds)
for recall (\(+9.3\%\), 4/4 seeds).
\end{enumerate}

\begin{figure}[t]
\centering
\includegraphics[width=\linewidth]{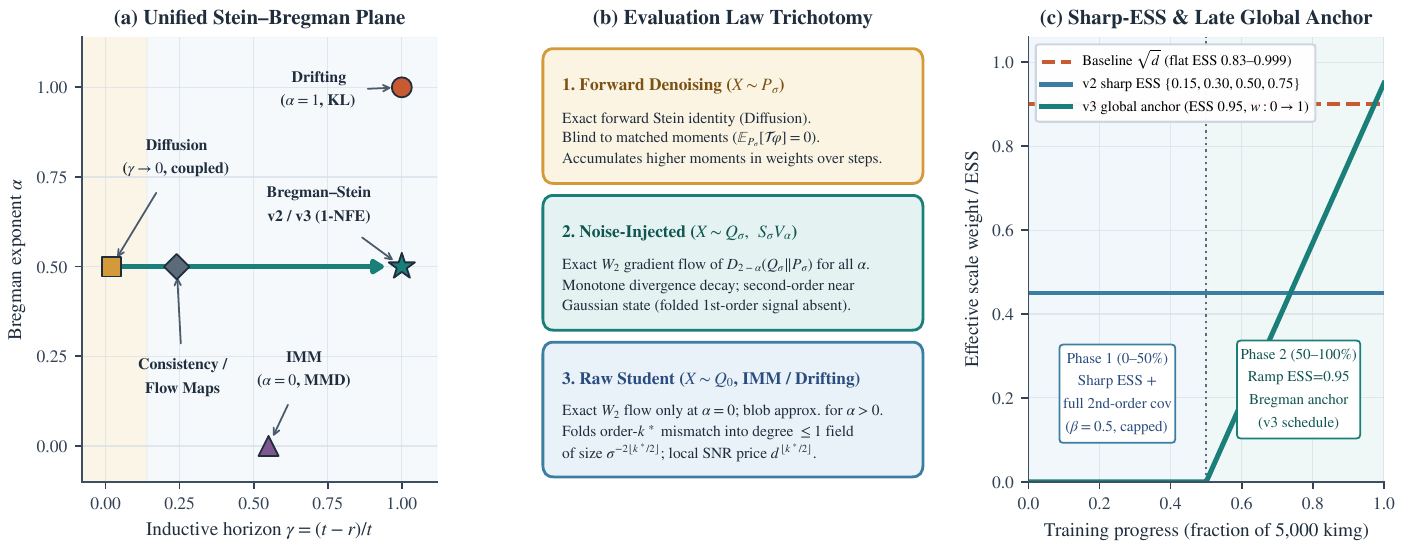}
\caption{Unified geometry of Stein--Bregman Transport. (a)~The horizon--exponent
plane places diffusion (\(\gamma\to0\)), consistency/flow maps, IMM
(\(\alpha=0\)), drifting (\(\alpha=1\)), and intermediate Bregman--Stein
transport (\(\alpha=\tfrac12\)) inside one objective family. (b)~Evaluation law
trichotomy (\cref{thm:trichotomy,thm:flow}): forward denoising, noise-injected
Wasserstein gradient flows, and raw-sample moment folding. (c)~Practical
multi-scale calibration used at image scale: replacing flat \(\sqrt{d}\)
temperatures with sharp ESS levels \(\{0.15,0.30,0.50,0.75\}\) plus a
second-half global anchor (\(\mathrm{ESS}=0.95\)).}
\label{fig:unified}
\end{figure}

Every closed form in the paper is checked against an independent numerical
computation in \cref{app:verification}, and \cref{sec:experiments} reports both
the synthetic theory-verification suite and the image-scale CIFAR-10 studies.

\paragraph{Scope.} The analysis treats the Gaussian kernel with separate
normalizations for target and student. For drifting this is the population
object behind Algorithm~2 of \citet{deng2026drifting}, up to a positive factor
for each query point; the column normalization of that algorithm is not
analysed. IMM and practical image-scale implementations use Laplacian kernels, whose
high-dimensional effective sample fraction we characterize in closed form
(\cref{thm:laplacian}) and test empirically via ESS calibration
(\cref{sec:experiments}). The hidden-structure results hold at the
covariance-matched Gaussian state across single queries, multi-step training
averages, multi-direction subspaces, and frozen feature encoders; end-to-end
nonlinear neural network dynamics away from the Gaussian state remain open
(\cref{sec:discussion}).

\paragraph{Related work.} Stein operators underlie kernel Stein discrepancies
\citep{gorham2015stein,liu2016ksd,chwialkowski2016kernel} and Stein variational
gradient descent \citep{liu2016svgd}. Tweedie's formula
\citep{robbins1956empirical,efron2011tweedie} links denoisers to scores
\citep{vincent2011connection,hyvarinen2005scorematching}. The self-normalized
kernel mean is the mean-shift vector
\citep{fukunaga1975meanshift,cheng1995meanshift,comaniciu2002meanshift}.
Wasserstein gradient flows go back to \citet{jko1998}; see \citet{ags2008}. The
maximum mean discrepancy flow is analysed by \citet{arbel2019mmdflow}, and
moment-matching generators include \citet{li2015gmmn} and IMM
\citep{zhou2025imm}. The blob method regularizes entropy by a convolution and
produces exactly the extra term that separates plain drifting from a gradient
flow \citep{carrillo2019blob}. Density-power divergences are due to \citet{basu1998dpd}.

Several closely related works connect drifting, score differences, and flow
maps. \citet{weber2023scorediff} introduced the score-difference flow on proxy
distributions to reduce Kullback--Leibler divergence and bridge diffusion and
adversarial models. Concurrent analyses of drifting by
\citet{turan2026drifting}, \citet{cao2026gradientflow}, and
\citet{lai2026unified} identify Gaussian-kernel drifting with smoothed score
differences via Tweedie's formula, analyse Wasserstein gradient-flow
interpretations (with \citealp{cao2026gradientflow} also including MMD), and
decompose radial and Laplacian kernels (\citealp{lai2026unified}).
\citet{li2026longshort} develop a semigroup long--short flow-map decomposition
of drifting and discuss feature-space linearization. Separately,
\citet{chazal2026steintransport} use the name ``Stein transport'' for a
nonparametric RKHS/Ornstein--Uhlenbeck probability-transport method for
small-data generative augmentation; our framework instead studies the
parametric/marginal Stein--Bregman family bridging diffusion, IMM, and drifting
(hence our title \emph{Stein--Bregman Transport}).

Our companion paper on denoising \citep{wang2026denoising} established the
forward Stein--Tweedie identity and the hidden-component partial-trace
hierarchy for denoisers. Relative to that work and the unifications above,
this paper contributes: (i)~the three-coordinate \((\gamma,\alpha,\text{evaluation law})\)
family and the forward/smoothed/raw evaluation trichotomy with damped-cumulant
moment folding (\cref{sec:reverse}); (ii)~exact vs.\ blob Wasserstein gradient
flows, atomic equilibria, tail--bias trade-offs, and diagonal-masking drift
across all \(\alpha\in[0,1]\) (\cref{sec:flows}); (iii)~attained \(\W^2\)
horizon bounds and restart vs.\ chaining stability (\cref{sec:horizon});
(iv)~exact Gaussian and asymptotic Laplacian ESS laws, fixed-state
\(d^{-\lfloor k^\ast/2\rfloor}\) single-query, multi-step, and multi-direction
SNR barriers, and conditional encoder order collapse (\cref{sec:hidden}); and
(v)~the WBS objective together with synthetic and CIFAR-10 empirical studies
(\cref{sec:wbs,sec:experiments}).

Hidden-direction problems with generative exponent \(k^\ast\) are
governed by statistical-query and low-degree lower bounds of order
\(d^{k^\ast/2}\) \citep{dks2017,damian2024gaps}; spectral methods attain them
\citep{tan2018ngca}, and online SGD on correlational losses pays the
information exponent \citep{bgj2021,damian2023smoothing}. The sample size needed
by self-normalized importance sampling is governed by a Kullback--Leibler
divergence \citep{chatterjee2018is}.

\paragraph{Organization.} \Cref{sec:setting} defines the family
(\cref{fig:unified}). \Cref{sec:reverse,sec:flows,sec:horizon} treat its three
coordinates: the evaluation law, the exponent, and the horizon.
\Cref{sec:hidden} studies hidden structure across the family, and
\cref{sec:wbs} derives WBS and its practical sharp-ESS instantiation.
\Cref{sec:experiments} presents the synthetic verification suite, local
controlled ablations, and matched-encoder CIFAR-10 studies, and
\cref{sec:discussion} discusses implications and limitations. Proofs are in
\cref{app:stein,app:flows,app:horizon,app:hidden,app:wbs}, with closed-form
numerical checks in \cref{app:verification}.
\section{A unified Stein transport family}\label{sec:setting}

\subsection{Interpolant, smoothed laws, denoisers and Stein operators}

Let \(x_0\sim P_0\) be data on \(\R^d\) and \(\epsilon\sim N(0,\Id_d)\) independent. The
interpolant is \(x_t=(1-t)x_0+t\epsilon\) for \(t\in[0,1]\), with law \(p_t\)
\citep{lipman2023flow,liu2023rectified}. Separately, kernels smooth laws at a
bandwidth \(\sigma>0\). For a law \(R_0\), let \(\xi\sim N(0,\Id_d)\) be independent,
\(R_\sigma=\Law(Y+\sigma\xi)\) with \(Y\sim R_0\), and \(r_\sigma=R_0*\varphi_\sigma\) its
density, where \(\varphi_\sigma\) is the density of \(N(0,\sigma^2\Id_d)\). We write
\(S_\sigma f(x)=\E f(x+\sigma\xi)\). The Bayes denoiser of \(R_0\) at bandwidth
\(\sigma\) is
\[
 m^R_\sigma(x)=\E[Y\mid Y+\sigma\xi=x]
 =\frac{\int y\,k_\sigma(x,y)\,R_0(dy)}{\int k_\sigma(x,y)\,R_0(dy)},
 \qquad k_\sigma(x,y)=e^{-|x-y|^2/2\sigma^2},
\]
and Tweedie's formula \citep{robbins1956empirical,efron2011tweedie} reads
\(m^R_\sigma(x)=x+\sigma^2\nabla\log r_\sigma(x)\). The Langevin--Stein operator of a
smooth positive density \(r\) acts on \(C^1\) fields by
\(\Stein_R\varphi=\dvg\varphi+\inner{\nabla\log r}{\varphi}\), and
\(\E_R\Stein_R\varphi=0\) for fields with enough decay \citep{gorham2015stein}. For
\(R=N(\bar m,C)\), \(\Stein_R\varphi=\dvg\varphi-\inner{C^{-1}(x-\bar m)}{\varphi}\).

\subsection{One loss, three coordinates}

A few-step generator is a family of maps \(f^{s,t}_\theta\), for \(0\le s<t\le1\),
each meant to transport \(p_t\) to \(p_s\). Training draws \((x_0,\epsilon)\) and
times \(s\le r<t\). It forms \emph{student particles}
\(Y=f^{s,t}_\theta(x_t)\), with law \(Q=f^{s,t}_\theta\#p_t\), and \emph{teacher
particles} \(Y^+=\sg[f^{s,r}_\theta(x_r)]\), with law \(P=f^{s,r}_\theta\#p_r\). Here
\(\sg\) is the stop-gradient, and \(Y^+=x_s\) when \(r=s\). The two particles share
\((x_0,\epsilon)\) and are therefore \emph{coupled}. All methods we study minimize
a loss of the form
\begin{equation}\label{eq:family}
 \mathcal L(\theta)=\E\Bigl[w_c\,|Y-Y^+|^2+w_m\,\bigl|Y-\sg[Y+\eta\,\widetilde V(Y)]\bigr|^2\Bigr],
\end{equation}
or a loss with the same gradient. Here \(w_c,w_m\ge0\) may depend on the times,
\(\eta>0\) is a step size, and \(\widetilde V\) is a batch estimate of the
\emph{marginal field}
\begin{equation}\label{eq:sbfield}
 V^\sigma_\alpha[P,Q](y)=\frac{\nabla p_\sigma(y)}{p_\sigma(y)^\alpha}-\frac{\nabla q_\sigma(y)}{q_\sigma(y)^\alpha},
 \qquad\alpha\in[0,1].
\end{equation}
The batch estimate uses the teacher particles as positives and the student
particles as negatives. The gradient of \eqref{eq:family} is
\begin{equation}\label{eq:driftgrad}
 \nabla_\theta\mathcal L=-2\,\E\Bigl[(\partial_\theta Y)^\top\bigl(w_c\,(Y^+-Y)+w_m\,\eta\,\widetilde V(Y)\bigr)\Bigr].
\end{equation}
The training gradient correlates a vector field with the parameter derivatives
\(\partial_\theta Y\). We analyse this correlation using Stein identities and
describe the family by three coordinates.
\begin{itemize}[leftmargin=*]
\item \emph{The inductive horizon} \(\gamma=(t-r)/t\in(0,1]\). It sets how much of the
transport the coupled term can supply (\cref{sec:horizon}).
\item \emph{The divergence exponent} \(\alpha\). It sets the geometry of the marginal
field. Here \(\alpha=0\) is a maximum mean discrepancy and \(\alpha=1\) is the
smoothed Kullback--Leibler divergence (\cref{sec:flows}).
\item \emph{The evaluation law.} The marginal field is evaluated at the raw student
particles, or, in a noise-injected variant, averaged over \(Y+\sigma\xi\). The
coupled term instead sees the data through a regression residual. These
choices decide which moments the training signal can see
(\cref{sec:reverse,sec:hidden}).
\end{itemize}

\begin{table}[t]
\centering
\small
\resizebox{\linewidth}{!}{%
\begin{tabular}{@{}llccll@{}}
\toprule
Method & times & \((w_c,w_m)\) & \(\alpha\) & field and evaluation & horizon used for transport\\
\midrule
Denoising / diffusion \citep{ho2020ddpm,song2021sde} & \(s=r=0\), all \(t\) & \((1,0)\) & --- & residual \(x_0-f\), forward (\(P_t\)) & DDIM steps, \(\gamma\to0\)\\
Consistency / flow maps \citep{song2023consistency,kim2024ctm} & \(s<r<t\) & \((1,0)\) & --- & coupled self-consistency & small \(\gamma\)\\
IMM \citep{zhou2025imm} & \(s<r<t\) & \((0,1)\) & \(0\) & MMD field, raw student particles & \(\gamma\in(0,1)\)\\
Drifting \citep{deng2026drifting} & \(s=r=0\), \(t=1\) & \((0,1)\) & \(1\) & KL field, raw generator samples & \(\gamma=1\)\\
WBS (\cref{sec:wbs}) & \(s=r=0\), all \(t\) & \((1-\rho_W,\rho_W)\) & \([0,1]\) & both; symmetric masks & restart steps\\
\bottomrule
\end{tabular}}
\caption{The methods as points of the family \eqref{eq:family}. IMM minimizes the
empirical maximum mean discrepancy (a V-statistic) between groups of student and
teacher particles. Its gradient with respect to a particle is, up to a
constant, the \(\alpha=0\) batch field with the same \(1/B\) normalization on both
sides and no mask; the self-term has zero gradient
(\cref{thm:flow}(2)). Diffusion trains the clean-endpoint regression and
transports with many small DDIM steps; \(\rho_W\) is the Wiener weight of
\cref{cor:wiener}.}
\label{tab:map}
\end{table}

\Cref{tab:map} places the methods in the family. Diffusion is the coupled
corner: its training signal is a regression residual, which by \cref{thm:duality}
is a forward Stein discrepancy. Drifting is the opposite corner: an uncoupled
KL field at the one-step horizon, evaluated at the generator's raw samples.
IMM sits in between. It matches the marginal law at an intermediate horizon
with the linear \(\alpha=0\) field, while coupling keeps the two particle sets
close. The Wiener Bregman--Stein (WBS) objective of \cref{sec:wbs} interpolates
between the two corners along the time axis. Its weights are chosen from the
conditional-variance law of \cref{sec:horizon}.

\subsection{Batch estimators}

Given teacher samples \(Y^+_j\) and student samples \(Y_j\), the batch field
replaces \(p_\sigma\) and \(\nabla p_\sigma\) by
\[
 \widehat p(y)=\frac1B\sum_j\varphi_\sigma(y-Y^+_j),\qquad
 \widehat{\nabla p}(y)=\frac1B\sum_j\varphi_\sigma(y-Y^+_j)\,\frac{Y^+_j-y}{\sigma^2}.
\]
It treats \(q_\sigma\) in the same way. For \(\alpha>0\), the query point is
excluded from its own negatives. For IMM's \(\alpha=0\) V-statistic it may stay in,
because its term \(k_\sigma(y,y)(y-y)\) vanishes. At \(\alpha=1\) the field is
self-normalized:
\begin{equation}\label{eq:batchfield}
 \sigma^2\widehat V_1(y)=\widehat m^{P}(y)-\widehat m^{Q}(y),\qquad
 \widehat m^{R}(y)=\frac{\sum_jk_\sigma(y,Y^{\pm}_j)\,Y^{\pm}_j}{\sum_jk_\sigma(y,Y^{\pm}_j)} .
\end{equation}
This is the drifting field of \citet{deng2026drifting} with a Gaussian kernel. We
write \(V^\sigma=V^\sigma_{P,Q}=\sigma^2V^\sigma_1\) for its population version.

\begin{remark}[Relation to Algorithm~2 of \citet{deng2026drifting}]\label{rem:deng}
Deng et al.\ use a Laplacian kernel \(e^{-|x-y|/\tau}\) at several temperatures,
compute it in the features of a frozen encoder, and normalize the kernel
matrix jointly over data and generator samples. If only the row normalization
is kept, their field at a query \(x\) is \(c(x)\,(\widehat m^P(x)-\widehat
m^Q(x))\) for a positive scalar \(c(x)\). A per-query positive factor changes
neither the zero set nor the direction of the field. Our statements about
equilibria, directions and signal-to-noise ratios are invariant to it. The
additional column normalization is not analysed here. IMM likewise uses a
Laplacian kernel; we analyse the Gaussian kernel throughout.
\end{remark}

\subsection{Moments, Hermite polynomials and the generative exponent}

\(\He_j\) is the probabilists' Hermite polynomial, orthogonal under
\(N(0,1)\) with \(\E\He_j(\xi)^2=j!\). For a real random variable \(Z\), write
\(c_j=\E\He_j(Z)\) for its \emph{Hermite moments}. Then \(c_j=0\) for all
\(1\le j<k\) exactly when the first \(k-1\) moments of \(Z\) are those of
\(N(0,1)\), and in that case \(c_k=\E Z^k-\E\xi^k\). The \emph{generative
exponent} is \(k^\ast=\min\{j\ge1:\ c_j\neq0\}\), as in \citet{wang2026denoising}
and \citet{damian2024gaps}. For a symmetric tensor \(T\), \(T[a_1,\dots,a_r]\)
denotes its contraction with vectors or matrices; a slot filled with \(\Id\)
consumes two indices, so \(T[x,\cdot\,,\Id]\) has components
\(\sum_{i,b}T_{i\,a\,b\,b}\,x_i\). We write \(\ell(k)=2\lfloor k/2\rfloor\).

\subsection{Assumptions}

\begin{assumption}[Moments]\label{ass:moments}
The laws \(P_0\) and \(Q_0\) compared by a field have finite moments of every order.
\end{assumption}

\begin{assumption}[Bounded support]\label{ass:bounded}
\(P_0\) and \(Q_0\) are supported in a ball \(\{|y|\le R\}\).
\end{assumption}

\Cref{ass:bounded} holds for images in \([-1,1]^d\) and for generators with a
bounded output nonlinearity. It is used only for the gradient-flow and
identifiability statements of \cref{sec:flows}. In \cref{sec:reverse,sec:flows,sec:hidden}
we compare two laws at a fixed time and write them \(P_0\) (target) and \(Q_0\)
(student).

\begin{assumption}[Hidden component]\label{ass:hidden}
Fix a unit vector \(u\in\R^d\). Data are \(X_0=uZ+(\Id-uu^\top)G\) with
\(G\sim N(0,\Id_d)\) independent of the scalar \(Z\). Assume that \(\E Z=0\),
\(\E e^{c_0Z^2}<\infty\) for some \(c_0>1/4\), and that \(k^\ast\ge2\).
Assume also that there is a constant \(C_Z\) such that
\(|\E[Z\mid Z+\sigma\xi=t]|\le C_Z(1+|t|)\) for all \(\sigma>0\) and
\(t\in\R\). The \emph{Gaussian state} is the student law \(Q_0=N(0,\Id_d)\).
\end{assumption}

When \(\E Z^2=1\) we have \(k^\ast\ge3\): the Gaussian state matches the
covariance of the data, and \(u\) is hidden from second moments. This is the
covariance-matched regime of \citet{wang2026denoising}. It models a student that
has fitted the Gaussian part of the data and must now find the rest. When
\(\E Z^2\ne1\) we have \(k^\ast=2\): covariance reveals \(u\). Bounded \(Z\) and
finite Gaussian mixtures satisfy \cref{ass:hidden}. For mixtures the posterior
mean is a convex combination of affine functions of \(t\) with slopes in
\([0,1]\). Our running example is the symmetric mixture
\(Z=\epsilon\mu+\sqrt{1-\mu^2}\,\xi'\) with a Rademacher \(\epsilon\). It has
\(k^\ast=4\) and \(c_4=-2\mu^4\).
\section{Moment access: forward, reverse and raw evaluation}\label{sec:reverse}

This section studies the third coordinate of the family, the evaluation law.
Every training signal in \eqref{eq:driftgrad} correlates a field with the test
fields \(\partial_\theta Y\). We show that the coupled residual of diffusion and
the marginal fields of IMM and drifting are the same Stein object, averaged
over different laws, and that the averaging law decides which moments are
visible. We compare a target law \(P_0\) with a student law \(Q_0\) and work
mostly at \(\alpha=1\), where the field is a difference of denoisers.

\subsection{The field as a difference of denoisers}

\begin{proposition}[Tweedie form of the drifting field;
\citealp{turan2026drifting,cao2026gradientflow}]\label{prop:tweedie}
Let \(P_0,Q_0\) have finite first moments. For every \(\sigma>0\) and
\(x\in\R^d\),
\[
 V^\sigma(x)=m^P_\sigma(x)-m^Q_\sigma(x)=\sigma^2\,\nabla\log\frac{p_\sigma}{q_\sigma}(x).
\]
\end{proposition}

The self-normalized Gaussian kernel mean is a posterior mean, and Tweedie's
formula converts it to a score. The first equality uses no smoothing of
\(x\): the field is defined at every point, including the raw generator
samples where drifting evaluates it.

\begin{theorem}[Forward--reverse Stein duality]\label{thm:duality}
Assume \cref{ass:moments} and \(|m^P_\sigma(x)|+|m^Q_\sigma(x)|\le c(1+|x|^q)\).
Let \(\varphi\colon\R^d\to\R^d\) be \(C^1\) with
\(|\varphi(x)|+\norm{D\varphi(x)}\le c(1+|x|^q)\). Let \(X=Y+\sigma\xi\) with
\(Y\sim P_0\), and \(X'=Y'+\sigma\xi\) with \(Y'\sim Q_0\). Then
\begin{align}
 \E_{P_\sigma}\inner{V^\sigma}{\varphi}
 &=\E\inner{Y-m^Q_\sigma(X)}{\varphi(X)}
 =-\sigma^2\,\E_{P_\sigma}\bigl[\Stein_{Q_\sigma}\varphi\bigr],\label{eq:forward}\\
 \E_{Q_\sigma}\inner{V^\sigma}{\varphi}
 &=-\E\inner{Y'-m^P_\sigma(X')}{\varphi(X')}
 =\sigma^2\,\E_{Q_\sigma}\bigl[\Stein_{P_\sigma}\varphi\bigr].\label{eq:reverse}
\end{align}
\end{theorem}

Identity \eqref{eq:forward} is the Stein--Tweedie identity of
\citet{wang2026denoising} for the variance-exploding channel. It is the signal
of the coupled corner of the family: the denoising residual of the target,
measured against the student's denoiser, averaged over the smoothed target.
Identity \eqref{eq:reverse} exchanges the roles of the two laws. The student
now plays the data, and the target denoiser plays the baseline. Averaged over
the smoothed student, the marginal field is minus the denoising correlation of
student samples measured against the target, which is a \emph{reverse} Stein
discrepancy. Neither identity describes the marginal term of
\eqref{eq:driftgrad} in IMM or drifting, which averages over the \emph{raw}
student law \(Q_0\). The next theorem shows that the evaluation point matters.

\subsection{Three evaluation points}

\begin{theorem}[Evaluation trichotomy]\label{thm:trichotomy}
Let \(Q_0=N(\bar m,C)\) be Gaussian. Let \(P_0\) satisfy the hypotheses of
\cref{thm:duality} and have the same moments as \(Q_0\) of every order at most
\(k-1\), for some \(k\ge2\). Write \(h=p_\sigma/q_\sigma\), and let \(\varphi\)
be a polynomial field of degree at most \(k-2\). Then:
\begin{enumerate}
\item \emph{(Forward evaluation.)} \(\E_{P_\sigma}\inner{V^\sigma}{\varphi}=0\).
\item \emph{(Smoothed evaluation.)}
\[
 \E_{Q_\sigma}\inner{V^\sigma}{\varphi}
 =-\sigma^2\,\E_{Q_\sigma}\bigl[(h-1)\inner{\nabla\log h}{\varphi}\bigr],
\]
so \(|\E_{Q_\sigma}\inner{V^\sigma}{\varphi}|\le\sigma^2\,
\chi^2(P_\sigma\|Q_\sigma)^{1/2}\,\norm{\inner{\nabla\log h}{\varphi}}_{L^2(Q_\sigma)}\).
In particular, for a regular perturbation \(h=1+\varepsilon f\) with \(h\ge h_{\min}>0\)
and \(f,\inner{\nabla f}{\varphi}\in L^2(Q_\sigma)\), the correlation is at most
\(\varepsilon^2\sigma^2h_{\min}^{-1}\norm f_{L^2(Q_\sigma)}\norm{\inner{\nabla f}{\varphi}}_{L^2(Q_\sigma)}\),
which is of second order in \(\varepsilon\).
\item \emph{(Raw evaluation.)} \(\E_{Q_0}\inner{V^\sigma}{\varphi}\) is in general
of first order. Under \cref{ass:hidden} with \(\E Z^2=1\) and \(k=k^\ast\ge3\),
take \(\varphi(x)=(u^\top x)\,u\) if \(k^\ast\) is even and \(\varphi\equiv u\)
if \(k^\ast\) is odd. Then, as \(\sigma\to\infty\),
\[
 \E_{Q_0}\inner{V^\sigma}{\varphi}=\sigma^{-\ell(k^\ast)}\bigl(\varkappa_{k^\ast}+o(1)\bigr),\qquad
 \varkappa_{k}=\begin{cases}(-1)^{k/2-1}c_{k}/(k-2)!!, & k\text{ even},\\
 (-1)^{(k-1)/2}c_{k}/(k-1)!!, & k\text{ odd}.\end{cases}
\]
\end{enumerate}
\end{theorem}

Part~1 is the baseline principle of \citet{wang2026denoising}: a baseline that
matches a moment hides it from every field of low degree. Part~2 shows that the
reverse discrepancy is an exact functional of the product of \(h-1\) and
\(\nabla\log h\). For regular perturbations of the baseline, this is a
second-order remainder. Part~3 shows that raw-sample evaluation, which the
marginal terms of IMM and drifting use, sees low-degree signal at first order. The
statistics behind part~3 are explained by the following representation.

\subsection{Damped cumulants and moment folding}

For a law \(R_0\) define the \emph{Gaussian-damped law}
\(\widetilde R_\sigma(dy)\propto e^{-|y|^2/2\sigma^2}R_0(dy)\) and its cumulant
generating function
\(K_{R,\sigma}(\theta)=\log\E_{\widetilde R_\sigma}e^{\inner\theta Y}\). Since
\(\inner\theta y-|y|^2/2\sigma^2\le\sigma^2|\theta|^2/2\), the function
\(K_{R,\sigma}\) is finite and real-analytic on all of \(\R^d\), for every
probability measure \(R_0\).

\begin{proposition}[Damped-cumulant representation]\label{prop:damped}
For every \(\sigma>0\), every pair \(P_0,Q_0\) and every \(x\),
\[
 m^R_\sigma(x)=\nabla K_{R,\sigma}(x/\sigma^2),\qquad
 V^\sigma(x)=\nabla K_{P,\sigma}(x/\sigma^2)-\nabla K_{Q,\sigma}(x/\sigma^2).
\]
Consequently, for \(|x|\) small compared with \(\sigma^2\),
\(V^\sigma(x)=\sum_{j\ge1}\frac1{(j-1)!}\bigl(\kappa_j(\widetilde
P_\sigma)-\kappa_j(\widetilde Q_\sigma)\bigr)[(x/\sigma^2)^{\otimes(j-1)},\cdot\,]\),
where \(\kappa_j\) is the \(j\)-th cumulant tensor.
\end{proposition}

The drifting field compares the cumulants of the damped laws. The
\(j\)-th cumulant is weighted by \(\sigma^{-2(j-1)}\) and enters as a field of
degree \(j-1\). The damping weight \(e^{-|y|^2/2\sigma^2}\) couples every moment
with \(|y|^2\). A mismatch of order \(k\) in the raw laws appears in
the damped cumulants of every order \(j\le k\), with weight
\(\sigma^{-2\lceil(k-j)/2\rceil}\). The lowest total power of \(\sigma^{-1}\)
comes from \(j=1\) (the damped mean) when \(k\) is odd, and from \(j=2\) (the
damped covariance) when \(k\) is even. In both cases the power is \(\ell(k)\).
We call this \emph{moment folding}. Its first two cases are explicit.

\begin{corollary}[The kernel computes partial traces]\label{cor:partialtrace}
Let \(P_0,Q_0\) be centred with \(\E e^{c|Y|^2}<\infty\) for some \(c>0\), and
write \(\Delta M_j=\E_{P_0}Y^{\otimes j}-\E_{Q_0}Y^{\otimes j}\). Uniformly for
\(x\) in compact sets, as \(\sigma\to\infty\):
\begin{enumerate}
\item if \(\Delta M_2=0\), then
\(V^\sigma(x)=-\frac1{2\sigma^2}\,\Delta M_3[\cdot\,,\Id]+O(\sigma^{-4})\);
\item if \(\Delta M_2=0\) and \(\Delta M_3=0\), then
\[
 V^\sigma(x)=\frac1{\sigma^4}\Bigl(-\tfrac12\,\Delta M_4[x,\cdot\,,\Id]
 +\tfrac18\,\Delta M_5[\cdot\,,\Id,\Id]\Bigr)+O(\sigma^{-6}).
\]
\end{enumerate}
\end{corollary}

\begin{figure}[t]
\centering
\includegraphics[width=\linewidth]{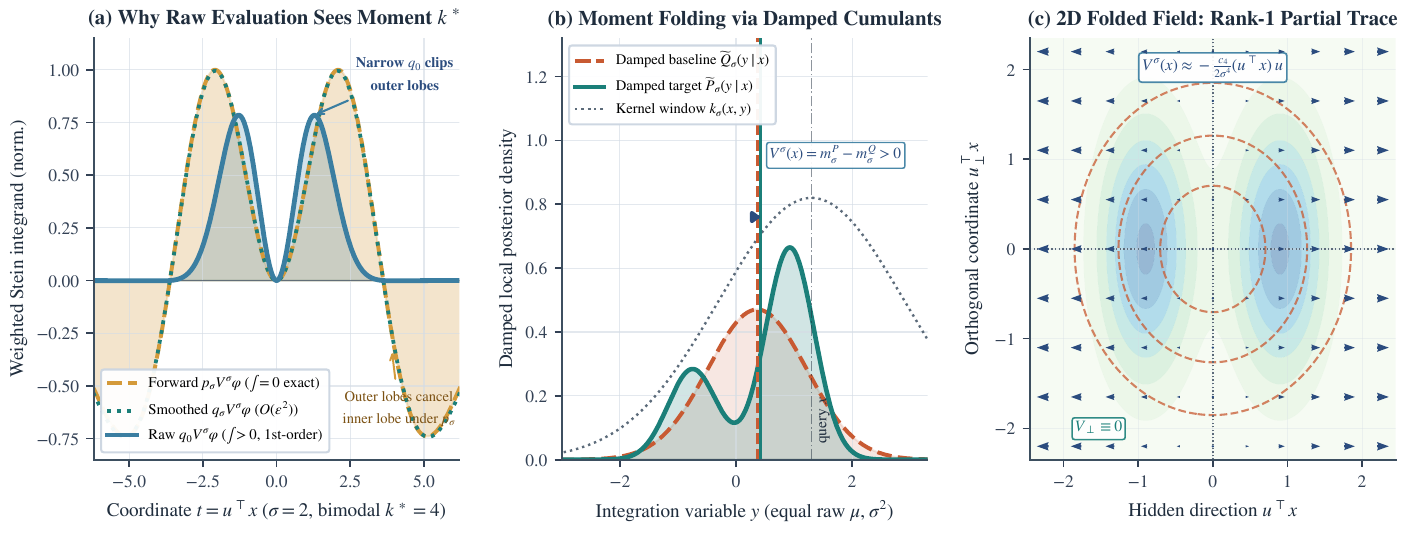}
\caption{Geometric mechanism of the evaluation trichotomy and moment folding
(\cref{thm:trichotomy,prop:damped,cor:partialtrace}). (a)~Weighted Stein
integrand \(V^\sigma(x)\varphi(x)\) for a bimodal hidden-component law
(\(k^\ast=4\), \(\sigma=2\)): under the smoothed data \(p_\sigma\) the outer
lobes cancel the inner lobe identically (\(\int=0\)), whereas under the narrow
raw student \(q_0\) the outer lobes are clipped so a first-order positive
signal survives. (b)~Gaussian damping (\cref{prop:damped}): centering a kernel
window around \(x>0\) tilts the bimodal target relative to the variance-matched
Gaussian baseline, creating a damped mean shift \(V^\sigma(x)=m^P_\sigma-m^Q_\sigma>0\).
(c)~2-D vector field \(V^\sigma(x)=v_\sigma(u^\top x)\,u\) revealing the
rank-one partial trace along the hidden direction \(u\) with identically zero
orthogonal component.}
\label{fig:moment_folding_geom}
\end{figure}

Take \(Q_0=N(0,\Id)\) in part~2. Then
\(\Delta M_4[\cdot\,,\cdot\,,\Id]=\E_{P_0}\He_4(X)[\cdot\,,\cdot\,,\Id]\) is the
population \emph{partial trace} that \citet{wang2026denoising} extract from the
denoising loss, by reusing clean points or by smoothing, in order to recover a
hidden direction with \(k^\ast=4\) at the statistical-query rate
\(d^{2}\). The Gaussian kernel computes this matrix unprompted: the linear part
of the drifting field at the Gaussian state is \(-\frac1{2\sigma^4}\) times the
partial trace applied to \(x\). In the hidden-component model,
\(\Delta M_4=c_4u^{\otimes4}\) and \(\Delta M_5=c_5u^{\otimes 5}\), so
\(V^\sigma(x)\approx\sigma^{-4}(-\frac{c_4}2u^\top x+\frac{c_5}8)u\). For the
bimodal example (\(c_4<0\), \(c_5=0\)) the field pushes outward along \(u\),
toward the two modes, even though the Gaussian state already has the
correct covariance. \Cref{thm:folding} gives the general \(k^\ast\), and
\cref{sec:hidden} prices the estimation of this folded signal from a batch.
\Cref{fig:moment_folding_geom} summarizes the geometric mechanism of all three
results in this section.

\section{The divergence exponent: flows, equilibria and estimators}\label{sec:flows}

This section studies the second coordinate of the family, the exponent
\(\alpha\) of the marginal field \eqref{eq:sbfield}. It runs from the maximum mean
discrepancy of IMM (\(\alpha=0\)) to the Kullback--Leibler field of drifting
(\(\alpha=1\)). We ask which values give gradient flows, what their equilibria
are, and what each costs in a batch.

\subsection{The Stein--Bregman fields}

\begin{definition}[Stein--Bregman field]\label{def:sb}
For \(\alpha\in[0,1]\) and \(\sigma>0\), let
\begin{align*}
 V^\sigma_\alpha(x)&=\frac{\nabla p_\sigma(x)}{p_\sigma(x)^{\alpha}}-\frac{\nabla q_\sigma(x)}{q_\sigma(x)^{\alpha}}
 =\nabla\bigl(\Phi_\alpha(p_\sigma)-\Phi_\alpha(q_\sigma)\bigr)(x),\\
 \Phi_\alpha(z)&=\begin{cases}z^{1-\alpha}/(1-\alpha),&\alpha<1,\\ \log z,&\alpha=1.\end{cases}
\end{align*}
\end{definition}

\(V^\sigma_1=\sigma^{-2}V^\sigma\) is the drifting field, and
\(V^\sigma_0=\nabla(p_\sigma-q_\sigma)\) is the witness gradient of a maximum
mean discrepancy. The batch estimator replaces \(p_\sigma\) by
\(\widehat p(x)=B^{-1}\sum_j\varphi_\sigma(x-Y^+_j)\) and \(\nabla p_\sigma\) by
\(\widehat{\nabla p}(x)=B^{-1}\sum_j\varphi_\sigma(x-Y^+_j)(Y^+_j-x)/\sigma^2\), and
does the same for \(q_\sigma\). The estimator is unnormalized for \(\alpha=0\) and
self-normalized for \(\alpha=1\). The family is tied to the density-power
divergences of \citet{basu1998dpd}:
\[
 D_\beta(q\|p)=\int\Bigl[\frac{q^\beta}{\beta(\beta-1)}+\frac{p^\beta}{\beta}
 -\frac{q\,p^{\beta-1}}{\beta-1}\Bigr]dx\quad(1<\beta\le2),\qquad D_1=\KL ,
\]
which are Bregman divergences of \(z\mapsto z^\beta/(\beta(\beta-1))\). They are
nonnegative and vanish only at \(q=p\). We have
\(D_2(q\|p)=\frac12\norm{q-p}_{L^2}^2\), and \(D_\beta\) tends to the
Kullback--Leibler divergence as \(\beta\downarrow1\). We use
\(\beta=2-\alpha\) throughout.

\subsection{Which flows are gradient flows}

\begin{theorem}[Gradient structure and stationary points]\label{thm:flow}
Assume \cref{ass:bounded}. Fix \(\alpha\in[0,1]\) and \(\sigma>0\), and let
\(\mathcal F_\alpha(Q_0)=D_{2-\alpha}(Q_\sigma\|P_\sigma)\).
\begin{enumerate}
\item \emph{(Noise-injected fields are exact gradient flows.)} Let
\((Q_0^\tau)_\tau\) solve \(\partial_\tau Q_0^\tau+\dvg(Q_0^\tau v)=0\) weakly, for a
locally Lipschitz velocity \(v\) of linear growth, with \(Q_0^0=Q_0\). Then
\[
 \frac{d}{d\tau}\mathcal F_\alpha(Q_0^\tau)\Big|_{\tau=0}
 =-\E_{Q_0}\inner{S_\sigma V^\sigma_\alpha}{v}.
\]
The Wasserstein gradient of \(\mathcal F_\alpha\) at \(Q_0\) is therefore
\(-S_\sigma V^\sigma_\alpha\). The particle flow \(\dot x=S_\sigma
V^\sigma_\alpha(x)\), which evaluates the field at
\(x+\sigma\xi\) and averages over fresh noise \(\xi\), dissipates
\(\mathcal F_\alpha\) at the rate \(\E_{Q_0}|S_\sigma V^\sigma_\alpha|^2\).
\item \emph{(The case \(\alpha=0\) on raw samples.)} \(V^\sigma_0\) is the exact
Wasserstein gradient flow of \(\frac12\MMD^2(Q_0,P_0)\) for the kernel
\(\varphi_\sigma(x-y)\):
\(\frac{d}{d\tau}\frac12\MMD^2(Q_0^\tau,P_0)|_{\tau=0}=-\E_{Q_0}\inner{V^\sigma_0}{v}\).
\item \emph{(Plain drifting.)} For \(\alpha\in(0,1]\), the raw-sample field
\(V^\sigma_\alpha\) is the gradient-descent velocity (the negative Wasserstein
gradient) of \(D_{2-\alpha}(\cdot\|P_\sigma)\) taken at the smoothed law
\(Q_\sigma\) and evaluated at the raw samples. Along
the plain flow \(v=V^\sigma_\alpha\), part~1 gives
\(\frac{d}{d\tau}\mathcal F_\alpha=-\E_{Q_0}\inner{S_\sigma
V^\sigma_\alpha}{V^\sigma_\alpha}\). This rate is in general not
\(-\E_{Q_0}|V^\sigma_\alpha|^2\).
\item \emph{(Identifiability.)} Suppose that \(Q_0\) has a nonzero absolutely
continuous part. If \(S_\sigma V^\sigma_\alpha=0\) \(Q_0\)-almost everywhere,
or \(V^\sigma_\alpha=0\) \(Q_0\)-almost everywhere, then \(Q_0=P_0\).
\item \emph{(Spurious atomic equilibria.)} If \(Q_0=\delta_c\), then
\(V^\sigma_\alpha(c)=p_\sigma(c)^{-\alpha}\nabla p_\sigma(c)\) and
\(S_\sigma V^\sigma_\alpha(c)=\nabla S_\sigma[\Phi_\alpha(p_\sigma)](c)\). Hence
\(\delta_c\) is an equilibrium of the plain flow exactly when \(c\) is a
critical point of \(p_\sigma\). It is an equilibrium of the noise-injected flow
exactly when \(c\) is a critical point of \(S_\sigma\Phi_\alpha(p_\sigma)\).
\end{enumerate}
\end{theorem}

Plain drifting is the
\emph{blob} discretization of the smoothed flow, in the sense of
\citet{carrillo2019blob}: the velocity of \(D(\cdot\|P_\sigma)\) at \(Q_\sigma\)
is evaluated at the raw particles. In general it is not the gradient flow of
\(\mathcal F_\alpha\) on the law of the generator. Noise injection restores
this gradient-flow identity through a Gaussian convolution, approximated in a
batch by evaluating the field at \(x+\sigma\xi\). At \(\alpha=0\) the
two readings coincide up to the bandwidth, since
\(S_\sigma V^\sigma_0=V^{\sqrt2\sigma}_0\). In a one-dimensional example, the
dissipation rate of plain drifting is \(\VFlowPlainFd\), while the rate
\(-\E_{Q_0}|V_1|^2\) that a gradient-flow reading would predict is
\(\VFlowPlainNaive\) (\cref{app:verification}).

The identifiability results of \citet{turan2026drifting,cao2026gradientflow}
require a generator law
that charges sets of positive Lebesgue measure. Point masses at the modes of
\(p_\sigma\) are equilibria of plain drifting for every \(\alpha\). Point masses
at the critical points of \(S_\sigma\Phi_\alpha(p_\sigma)\) are equilibria of the
noise-injected flow. A generator that has collapsed to a constant map at a
mode of \(p_\sigma\) receives zero field and stays collapsed. Avoiding these
states requires suitable generator parameterization and initialization.

\subsection{Tail speed versus estimator bias}

\begin{proposition}[Tail speed]\label{prop:tail}
Assume \(P_0\) is supported in \(\{|y|\le R\}\) and let \(|x|>R\). Then the
attraction term of \(V^\sigma_\alpha\) satisfies
\[
 \frac{(|x|-R)}{\sigma^2}\,p_\sigma(x)^{1-\alpha}
 \le-\Bigl\langle\frac{\nabla p_\sigma(x)}{p_\sigma(x)^\alpha},\frac{x}{|x|}\Bigr\rangle
 \le\Bigl|\frac{\nabla p_\sigma(x)}{p_\sigma(x)^\alpha}\Bigr|
 \le\frac{|x|+R}{\sigma^2}\,p_\sigma(x)^{1-\alpha},
\]
with \((2\pi\sigma^2)^{-d/2}e^{-(|x|+R)^2/2\sigma^2}\le p_\sigma(x)\le(2\pi\sigma^2)^{-d/2}e^{-(|x|-R)^2/2\sigma^2}\).
\end{proposition}

At \(\alpha=1\) a sample far from the data is pulled back at a speed that
grows linearly with its distance. For \(\alpha<1\) the pull is smaller by the
factor \(p_\sigma^{1-\alpha}\), which decays like a Gaussian of variance
\(\sigma^2/(1-\alpha)\). Generator mass that lands between distant modes
can stall under small \(\alpha\). For \(\alpha>0\), the finite-batch estimator
also incurs ratio bias.

\begin{proposition}[Unbiasedness versus ratio bias]\label{prop:estimator}
Assume \(P_0\) is supported in \(\{|y|\le R\}\), fix \(x\), and let \(W=\varphi_\sigma(x-Y)\),
\(A=(Y-x)/\sigma^2\) with \(Y\sim P_0\). Write \(D=\E W=p_\sigma(x)\),
\(N=\E[WA]=\nabla p_\sigma(x)\) and \(g=N/D=\nabla\log p_\sigma(x)\). For
\(B\) independent samples:
\begin{enumerate}
\item for \(\alpha=0\) the estimator \(\widehat{\nabla p}\) is unbiased, with
covariance \(B^{-1}\Cov(WA)\);
\item for \(\alpha\in(0,1]\),
\(\E[\widehat{\nabla p}\,\widehat p^{-\alpha}]=ND^{-\alpha}+b_\alpha/B+O(B^{-3/2})\) with
\[
 b_\alpha=D^{-\alpha}\Bigl[\tfrac{\alpha(\alpha+1)}2\,g\,\frac{\Var W}{D}-\alpha\,\frac{\Cov(WA,W)}{D}\Bigr],
\]
and \(\sqrt B(\widehat{\nabla p}\,\widehat p^{-\alpha}-ND^{-\alpha})\) is
asymptotically normal with covariance \(D^{-2\alpha}\Cov\bigl(W(A-\alpha g)\bigr)\).
\end{enumerate}
\end{proposition}

The bias involves \(\Var W/D^2=1/\eta-1\), where
\(\eta=(\E W)^2/\E W^2\) is the effective sample fraction studied in
\cref{sec:hidden}, so it is of order \(1/(B\eta)\). Unbiased errors average
out over training steps, but this bias does not. The exponent \(\alpha\)
therefore trades tail transport (\cref{prop:tail}) against small-batch bias.
When \(B\eta\) is small, the unnormalized end \(\alpha\) near \(0\) is
favoured. When modes are far apart and \(B\eta\) is large, the drifting end
\(\alpha=1\) is favoured.

\subsection{Coupled particles and the diagonal}

Inductive and consistency-type objectives compare a student particle
\(y_i=f_\theta(x_t^{(i)})\) with a teacher particle \(y_i^+=f_{\theta^-}(x_r^{(i)})\)
built from the same clean point and noise \citep{zhou2025imm,song2023consistency}.
At the coupled equilibrium \(y_i=y_i^+\) for every \(i\). When such particles
enter a batch Stein--Bregman field, the field at \(y_i\) uses positives
\(\{y^+_j\}_{j\in A_i^+}\) and negatives \(\{y_j\}_{j\in A_i^-}\), each with
the count normalization of \cref{def:sb}.

\begin{proposition}[Diagonal consistency]\label{prop:diagonal}
Let \(B\ge2\) and \(y_i=y_i^+\) for all \(i\le B\), and compute the batch field with the
unnormalized kernel \(k_\sigma\) in place of \(\varphi_\sigma\), as implementations
do. With \(\varphi_\sigma=(2\pi\sigma^2)^{-d/2}k_\sigma\), every \(\lambda_{\alpha,i}\) below
is multiplied by \((2\pi\sigma^2)^{-d(1-\alpha)/2}\). Write
\(k_{ij}=e^{-|y_i-y_j|^2/2\sigma^2}\), \(K_i=\sum_{j\ne i}k_{ij}\) and
\(\bar y_i=K_i^{-1}\sum_{j\ne i}k_{ij}y_j\).
\begin{enumerate}
\item If \(A_i^+=A_i^-\), the batch field vanishes at every \(y_i\), for every
\(\alpha\).
\item If \(A_i^+=\{1,\dots,B\}\) and \(A_i^-=\{1,\dots,B\}\setminus\{i\}\) (only
the self-interaction of the negatives is masked), then
\[
 \widehat V_\alpha(y_i)=\lambda_{\alpha,i}\,(y_i-\bar y_i),\qquad
 \lambda_{\alpha,i}=\frac{K_i}{\sigma^2}\Bigl[(B-1)^{\alpha-1}K_i^{-\alpha}-B^{\alpha-1}(1+K_i)^{-\alpha}\Bigr]>0 .
\]
The field points away from the local kernel mean for every \(\alpha\in[0,1]\).
We have \(\lambda_{1,i}=1/(\sigma^2(1+K_i))\) and
\(\lambda_{0,i}=K_i/(\sigma^2B(B-1))\).
\end{enumerate}
\end{proposition}

\begin{figure}[t]
\centering
\includegraphics[width=\linewidth]{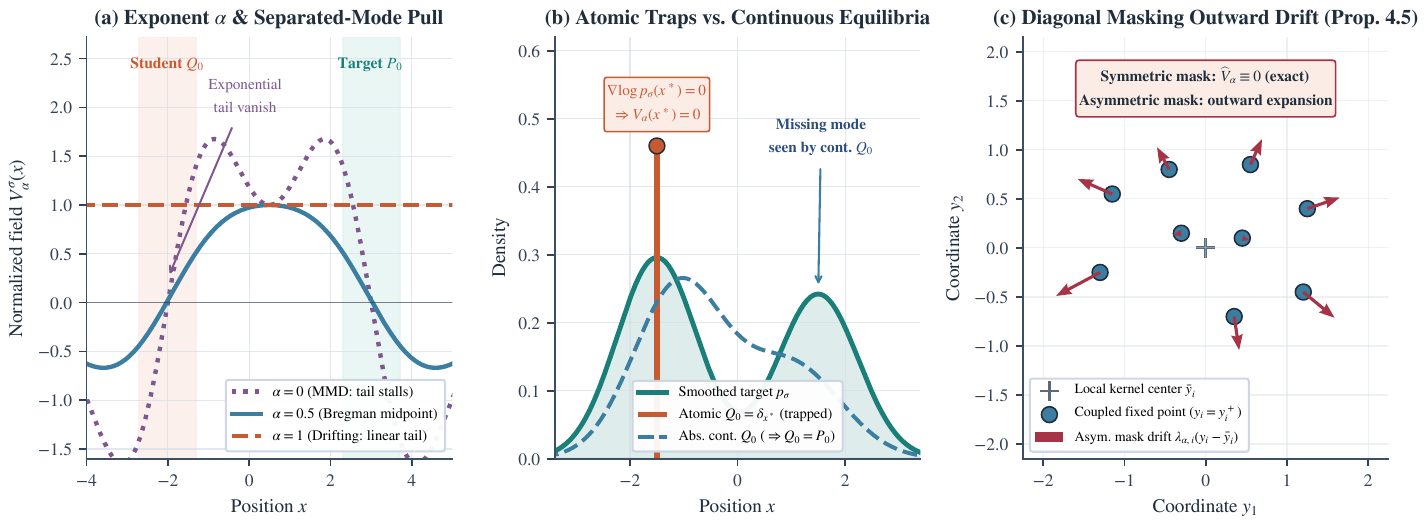}
\caption{Geometry of the Stein--Bregman continuum (\cref{thm:flow,prop:tail,prop:diagonal}).
(a)~Normalized marginal field \(V^\sigma_\alpha(x)\) between separated student
and target modes: MMD (\(\alpha=0\)) vanishes exponentially in the tails,
drifting (\(\alpha=1\)) pulls linearly across empty space, and the Bregman
midpoint (\(\alpha=\tfrac12\)) interpolates between them. (b)~Stationary points
(\cref{thm:flow}(2)): an atomic student \(Q_0=\delta_{x^\ast}\) can stall at a
mode of \(p_\sigma\) where \(\nabla\log p_\sigma(x^\ast)=0\), whereas an
absolutely continuous student sees the missing mode and converges uniquely to
\(P_0\). (c)~Coupled fixed-point particle cloud (\(y_i=y_i^+\)): symmetric
diagonal masking yields \(\widehat V_\alpha\equiv0\), while asymmetric masking
induces an exact outward radial drift \(\lambda_{\alpha,i}(y_i-\bar y_i)\).}
\label{fig:bregman_flows_geom}
\end{figure}

With asymmetric masking, a batch at its coupled equilibrium drifts radially
outward. At \(\alpha=1\) the rate is \(1/(1+K_i)\), which is of order one when
the particles are spread out (\(K_i=O(1)\)). With the unnormalized kernel, the
rate at \(\alpha=0\) is smaller by the factor \(K_i(1+K_i)/(B(B-1))\). This is why combining coupled
particles with a normalized field requires the same mask on both sides, while
the linear \(\alpha=0\) field barely notices the difference. With IMM's
V-statistic, which uses the same \(1/B\) normalization on both sides and keeps the
self-term, the \(\alpha=0\) field vanishes exactly at \(y_i=y_i^+\). For every
\(\alpha\), the defect disappears exactly when the two masks coincide (part~1),
whether both diagonals are kept or both are masked. The rates above are for raw evaluation; noise injection changes
them (at \(\alpha=0\) it replaces \(\sigma\) by \(\sqrt2\sigma\)). \Cref{fig:bregman_flows_geom} illustrates the three geometric phenomena of this section: separated-mode tail pull across \(\alpha\), atomic traps versus continuous recovery, and the outward masking drift of \cref{prop:diagonal}.

\section{The inductive horizon and multi-step transport}\label{sec:horizon}

Drifting maps noise to data in one step. Diffusion takes many small steps,
and IMM takes steps of intermediate size. This section studies the first
coordinate of the family, the horizon, and shows what coupled regression can
and cannot supply along it. We take the coupled target at \(r=s\), so that
\(Y^+=x_s\) and \(\gamma=(t-s)/t\in(0,1]\). We assume \(x_0\) has finite second
moment and write \(\mmse(t)=\E\tr\Cov(x_0\mid x_t)\).

\begin{lemma}[Horizon identity]\label{lem:horizon}
\(x_s=(1-\gamma)x_t+\gamma x_0\) identically. Hence
\(\E[x_s\mid x_t]=(1-\gamma)x_t+\gamma\,\E[x_0\mid x_t]\) is one DDIM step with
the Bayes denoiser, and
\(\Cov(x_s\mid x_t)=\gamma^2\Cov(x_0\mid x_t)\).
\end{lemma}

Coupled regression of \(x_s\) on \(x_t\) is exact up to a conditional spread
that shrinks as \(\gamma^2\). The next theorem measures how far its output is
from a transport.

\begin{theorem}[Two-sided transport error of coupled regression]\label{thm:horizon}
Let \(\mu_{\mathrm{reg}}=\Law(\E[x_s\mid x_t])\) and
\(V_s=\E|x_s-\E x_s|^2\). Then \(V_s-\tr\Cov(\mu_{\mathrm{reg}})=\gamma^2\mmse(t)\), and
\[
 \Bigl(\sqrt{V_s}-\sqrt{V_s-\gamma^2\mmse(t)}\Bigr)^2
 \le\W^2(\mu_{\mathrm{reg}},p_s)\le\gamma^2\mmse(t).
\]
The left side is at least \(\gamma^4\mmse(t)^2/(4V_s)\). The upper bound is
attained at \((t,s)=(1,0)\). The lower bound is attained for isotropic Gaussian
data.
\end{theorem}

At small horizons, coupled regression approximates transport. Its squared
Wasserstein error \(\W^2(\mu_{\mathrm{reg}},p_s)\) lies between orders
\(\gamma^4\) and \(\gamma^2\): the order is \(\gamma^4\) when the conditional
law is close to Gaussian, and closer to \(\gamma^2\) when it is multimodal. At
the one-step endpoint \((t,s)=(1,0)\), the squared error equals the full
variance: coupled regression returns the data mean, so a marginal
(distribution-level) term is needed for one-step generation. Drifting uses
this endpoint. Diffusion uses \(\gamma\to0\), and IMM uses horizons in
between, adding a marginal kernel term for the conditional spread.

\begin{corollary}[Wiener bound on the marginal budget]\label{cor:wiener}
If \(\Cov(x_0)=\Sigma\) with eigenvalues \(\lambda_i\), then
\[
 \mmse(t)\le\sum_i\frac{t^2\lambda_i}{(1-t)^2\lambda_i+t^2},
\]
with equality if and only if \(\E[x_0\mid x_t]\) is affine, for example for
Gaussian data. For \(\Sigma=\sigma_{\mathrm d}^2\Id\), the fraction of the variance of
\(x_0\) that clean-endpoint regression (\(s=0\)) cannot reproduce is at most
\(\rho_W(t)=t^2/((1-t)^2\sigma_{\mathrm d}^2+t^2)\).
\end{corollary}

\subsection{Multi-step sampling: restart versus chaining}

Consider clean-endpoint maps \(f_t\), each intended to send \(p_t\) to \(P_0\), on a grid
\(1=t_1>t_2>\dots>t_K>0\), sampled by \emph{restart}: \(x_{t_1}=\epsilon_1\),
\(\widehat x_k=f_{t_k}(x_{t_k})\) and
\(x_{t_{k+1}}=(1-t_{k+1})\widehat x_k+t_{k+1}\epsilon_{k+1}\), with fresh
independent noise. Let \(\delta_k=\W(f_{t_k}\#p_{t_k},P_0)\) be the in-distribution
one-step error, \(L_k=\Lip(f_{t_k})\), and \(e_k=\W(\Law(\widehat x_k),P_0)\).

\begin{theorem}[Restart stability and contraction]\label{thm:restart}
For every \(k\ge2\), \(e_k\le L_k(1-t_k)\,e_{k-1}+\delta_k\), and \(e_1=\delta_1\).
Hence \(e_K\le\sum_{k}\delta_k\prod_{j>k}L_j(1-t_j)\). Moreover, for every
\(f\)-divergence \(D_f\),
\(D_f(\Law(x_{t_{k+1}})\|p_{t_{k+1}})\le D_f(\Law(\widehat x_k)\|P_0)\).
\end{theorem}

The re-noising step contracts any \(f\)-divergence unconditionally because it
applies the same Markov kernel to the model output and to the data, while the
\(\W\) recursion contracts earlier errors whenever the effective step gain
satisfies \(L_k(1-t_k)<1\) (when \(L_k(1-t_k)\ge1\), errors can amplify across
steps). Naive deterministic chaining \(x_s=\frac st x_t+(1-\frac st)f_t(x_t)\)
has no such Markov-kernel alignment when \(f_t\) is trained only on marginals.

\begin{proposition}[Chaining can corrupt the marginals of a perfect generator]\label{prop:chain}
Let \(d=1\), \(P_0=N(0,1)\), and \(f_1(\epsilon)=\epsilon\). Then
\(f_1\#p_1=P_0\), so \(f_1\) is a perfect one-step generator. Yet for every
\(s\in(0,1)\) the chained state \(sx_1+(1-s)f_1(x_1)=\epsilon\) has law
\(N(0,1)\neq p_s=N(0,(1-s)^2+s^2)\). The restart state
\((1-s)f_1(\epsilon)+s\epsilon'\) has law exactly \(p_s\).
\end{proposition}

The chained state retains the noise \(\epsilon\) twice, once directly and once
through \(f_1(\epsilon)\). A one-step map trained only on marginals has no
reason to produce outputs independent of its input noise. Its outputs then
violate the independence of \(x_0\) and \(\epsilon\) that defines \(p_s\).

\begin{figure}[t]
\centering
\includegraphics[width=\linewidth]{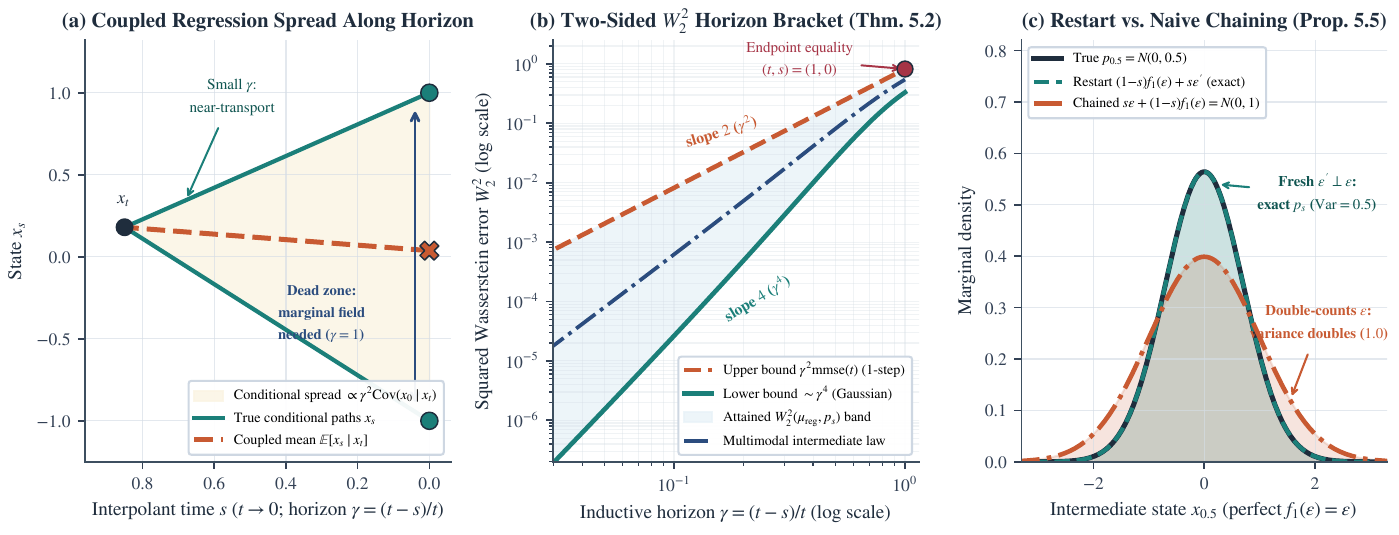}
\caption{Geometry of the inductive horizon and multi-step sampling
(\cref{lem:horizon,thm:horizon,thm:restart,prop:chain}). (a)~Conditional
trajectories from \(x_t\) toward two clean modes: at small \(\gamma=(t-s)/t\)
the conditional spread \(\gamma^2\Cov(x_0\mid x_t)\) is tight, whereas at
\(\gamma=1\) coupled regression collapses into the low-density dead zone
between modes. (b)~Two-sided \(\W^2(\mu_{\mathrm{reg}},p_s)\) bracket of
\cref{thm:horizon} spanning order \(\gamma^4\) (attained for Gaussian data) to
order \(\gamma^2\) (attained at the one-step endpoint). (c)~Marginal densities
at \(s=0.5\) for the perfect one-step map \(f_1(\epsilon)=\epsilon\)
(\cref{prop:chain}): fresh-noise restart hits the exact target \(N(0,0.5)\),
whereas naive deterministic chaining double-counts \(\epsilon\) and inflates
variance to \(1.0\).}
\label{fig:horizon_restart_geom}
\end{figure}

The conditional spread left by coupled regression is \(\gamma^2\mmse(t)\),
which becomes the full variance at the one-step endpoint
(\cref{fig:horizon_restart_geom}). \Cref{sec:hidden} studies the cost of
estimating a marginal field for hidden structure, and \cref{sec:wbs} uses
\cref{cor:wiener,thm:restart} to choose the coupled and marginal weights.

\section{Hidden structure across the family}\label{sec:hidden}

This section asks what the marginal fields of the family can learn, and at
what batch cost, when the structure missing from the student is hidden from
second moments. We work at the Gaussian state of the hidden-component model
(\cref{ass:hidden}). There every field is explicit, its signal is folded into
degree at most one, and the noise of its batch estimate can be computed in
closed form. A first lemma reduces every time \(s\) of the family to time
zero, so IMM and drifting can be treated together.

\subsection{Reduction to time zero}

\begin{lemma}[Time reduction]\label{lem:time}
Assume \cref{ass:hidden} with \(\E Z^2=1\). For \(s\in[0,1)\), let
\(v_s=(1-s)^2+s^2\), \(\lambda_s=(1-s)/\sqrt{v_s}\), and
\(Z_s=\lambda_sZ+\sqrt{1-\lambda_s^2}\,\xi'\) with \(\xi'\sim N(0,1)\) independent.
Then \(p_s=\Law(\sqrt{v_s}\,X^{(s)})\), where
\(X^{(s)}=uZ_s+(\Id-uu^\top)G\) is again a hidden-component law, now with Hermite
moments \(c_j(Z_s)=\lambda_s^{\,j}c_j(Z)\). The covariance-matched Gaussian state at
time \(s\) is \(Q_s=N(0,v_s\Id)\). For every \(\sigma>0\), \(\alpha\in[0,1]\) and
\(y\in\R^d\),
\[
 V^\sigma_\alpha[p_s,Q_s](y)=v_s^{-(1+d(1-\alpha))/2}\;
 V^{\sigma/\sqrt{v_s}}_\alpha\bigl[\Law(X^{(s)}),N(0,\Id)\bigr]\bigl(y/\sqrt{v_s}\bigr).
\]
\end{lemma}

A marginal field that matches the time-\(s\) law therefore behaves like a
time-zero field with bandwidth \(\sigma/\sqrt{v_s}\) and Hermite moments
attenuated by \(\lambda_s^j\). This is the forward-process action of
\citet{wang2026denoising} transported to the marginal fields. The
signal-to-noise ratios below are invariant under the rescaling. So every
statement at time zero applies to IMM's marginal term at its target time
\(s\), with \(c_j\) replaced by \(\lambda_s^jc_j\). Drifting is the case \(s=0\).

\subsection{Moment folding at the Gaussian state}

\begin{theorem}[Moment folding]\label{thm:folding}
Assume \cref{ass:hidden} and \(Q_0=N(0,\Id_d)\). Write \(s^2=1+\sigma^2\),
\(\ell=\ell(k^\ast)\), and define the polynomial of degree at most one
\[
 \pi_{k^\ast}(t)=\begin{cases}
 (-1)^{(k^\ast-1)/2}\,c_{k^\ast}/(k^\ast-1)!!, & k^\ast\text{ odd},\\[2pt]
 (-1)^{k^\ast/2-1}\,c_{k^\ast}\,t/(k^\ast-2)!!+(-1)^{k^\ast/2}\,c_{k^\ast+1}/k^\ast!!, & k^\ast\text{ even}.
 \end{cases}
\]
\begin{enumerate}
\item \emph{(Exact field.)} \(V^\sigma(x)=v_\sigma(u^\top x)\,u\), where
\[
 v_\sigma(t)=\E[Z\mid Z+\sigma\xi=t]-\frac{t}{1+\sigma^2}=\sigma^2(\log h_\sigma)'(t),\qquad
 h_\sigma(t)=\sum_{j\ge0}\frac{c_j}{j!\,s^{j}}\He_j(t/s),
\]
and \(h_\sigma\), the density ratio of \(Z+\sigma\xi\) to \(N(0,s^2)\), is given
by an absolutely convergent series.
\item \emph{(Folding limit.)} As \(\sigma\to\infty\),
\(\sigma^{\ell}v_\sigma\to\pi_{k^\ast}\) uniformly on compact sets, with error
\(O(\sigma^{-2})\), and in \(L^2(N(0,1))\). In particular
\(\norm{V^\sigma}_{L^2(Q_0)}=\sigma^{-\ell}(\norm{\pi_{k^\ast}}_{L^2(N(0,1))}+o(1))\).
\item \emph{(Uniform bound.)} There are \(r_0,\sigma_0,C>0\) such that
\(|v_\sigma(t)|\le C(1+|t|)^{k^\ast}\sigma^{-\ell}\) for all \(\sigma\ge\sigma_0\)
and \(|t|\le r_0\sigma^2\).
\end{enumerate}
\end{theorem}

The field is exactly one-dimensional: orthogonal to \(u\) the two laws coincide,
and the field vanishes there identically. Along \(u\) it has size
\(\sigma^{-\ell}\) and degree at most one. A degree-\(k^\ast\) mismatch is seen
through a field of degree at most one because the raw evaluation point
\(x\sim N(0,1)\) has smaller variance than the smoothed law \(N(0,s^2)\) for
which the Hermite structure is orthogonal. Projecting \(\He_{k^\ast-1}(t/s)\) onto
low-degree polynomials under \(N(0,1)\) leaves a term of degree \(0\) or \(1\)
with coefficient \(s^{-(k^\ast-1)}\) or \(s^{-k^\ast}\).

\begin{corollary}[The population drifting gradient reveals \(u\)]\label{cor:linear}
Under the assumptions of \cref{thm:folding}, as \(\sigma\to\infty\),
\[
 \E_{Q_0}\bigl[V^\sigma(x)\,x^\top\bigr]=\sigma^{-\ell}\bigl(\E[\pi_{k^\ast}(\xi)\xi]+o(1)\bigr)\,uu^\top,
 \qquad
 \E_{Q_0}V^\sigma=\sigma^{-\ell}\bigl(\E\pi_{k^\ast}(\xi)+o(1)\bigr)\,u .
\]
For even \(k^\ast\), \(\E[\pi_{k^\ast}(\xi)\xi]=(-1)^{k^\ast/2-1}c_{k^\ast}/(k^\ast-2)!!\neq0\).
For odd \(k^\ast\), \(\E\pi_{k^\ast}(\xi)=(-1)^{(k^\ast-1)/2}c_{k^\ast}/(k^\ast-1)!!\neq0\).
\end{corollary}

For a generator with a linear path, \(G(e)=We+\dots\), the population gradient
\eqref{eq:driftgrad} at \(W=\Id\) contains the term
\(-2\,\E_{Q_0}[V^\sigma(x)x^\top]\). For even \(k^\ast\) this is a rank-one
matrix along \(u\); for odd \(k^\ast\) the bias receives a push along \(u\).
At this Gaussian state, the population drifting gradient is nonzero, whereas
correlational losses have information exponent \(k^\ast\) \citep{bgj2021}.
The remaining estimation problem concerns a signal of size
\(\sigma^{-\ell}\) and must be estimated from a batch.

The other marginal fields of the family fold in the same way. Two features
are new for \(\alpha<1\): an extra contribution to the linear coefficient, and
a radial component.

\begin{theorem}[Stein--Bregman fields at the Gaussian state]\label{thm:sbfolding}
Under the assumptions of \cref{thm:folding}, let \(\alpha\in[0,1]\), \(t=u^\top x\),
\(x_\perp=x-tu\), and \(h=h_\sigma\).
\begin{enumerate}
\item \emph{(Exact field.)}
\begin{align*}
 V^\sigma_\alpha(x)&=q_\sigma(x)^{1-\alpha}\Bigl[w_\alpha(t)\,u-\frac{h(t)^{1-\alpha}-1}{s^2}\,x_\perp\Bigr],\\
 w_\alpha(t)&=h(t)^{-\alpha}h'(t)-\bigl(h(t)^{1-\alpha}-1\bigr)\frac{t}{s^2}.
\end{align*}
At \(\alpha=1\) the radial term vanishes and \(w_1=(\log h)'=v_\sigma/\sigma^2\).
\item \emph{(Folding limits.)} Uniformly on compact sets, with error
\(O(\sigma^{-2})\),
\[
 \sigma^{\ell+2}w_\alpha(t)\to\pi^{(\alpha)}_{k^\ast}(t)=\pi_{k^\ast}(t)+\mathbb 1[k^\ast\text{ even}]\,(1-\alpha)\,\frac{(-1)^{k^\ast/2-1}c_{k^\ast}}{k^\ast!!}\,t,
\]
\[
 \sigma^{\ell}\bigl(h(t)-1\bigr)\to\zeta_{k^\ast}=\mathbb 1[k^\ast\text{ even}]\,\frac{(-1)^{k^\ast/2}c_{k^\ast}}{k^\ast!!}.
\]
\end{enumerate}
\end{theorem}

The \(u\)-component has the same order \(\sigma^{-\ell-2}\) for every \(\alpha\).
For even \(k^\ast\), its linear coefficient grows from
\(c_{k^\ast}/(k^\ast-2)!!\) at drifting (\(\alpha=1\)) to
\((k^\ast+1)c_{k^\ast}/k^\ast!!\) at IMM (\(\alpha=0\)), up to sign. For the bimodal
example, the three coefficients at \(\alpha=0,\tfrac12,1\) are
\(\VAlphaLinZero\), \(\VAlphaLinHalf\) and \(\VAlphaLinOne\)
(\cref{app:verification}). For \(\alpha<1\) and even \(k^\ast\), the field also has
a radial part of size \((1-\alpha)|\zeta_{k^\ast}|\,|x_\perp|\,\sigma^{-\ell-2}\), which
is \(\sqrt d\) times larger than the \(u\)-component. This part reacts to the
density mismatch \(h-1\) rather than to its gradient. It depends on \(u\) only
through the scalar \(u^\top x\), so it rescales samples radially and does not
point toward \(u\). The factor \(q_\sigma(x)^{1-\alpha}\) is positive, but it varies
with \(x\): at \(\sigma^4\asymp d\), \(\log q_\sigma(X)\) has variance of order one under
\(Q_0\). A per-batch normalization removes only its common scale, not this
point-dependent weight.

\subsection{Effective sample size of the kernel weights}

\begin{theorem}[Effective sample fraction and batch noise]\label{thm:ess}
Let \(Y\sim N(0,\Id_d)\), fix \(x\in\R^d\) and \(\sigma>0\), and put
\(W=k_\sigma(x,Y)\).
\begin{enumerate}
\item The effective sample fraction is
\begin{align*}
 \eta(\sigma,x):=\frac{(\E W)^2}{\E W^2}
 &=\Bigl(1-\frac1{(1+\sigma^2)^2}\Bigr)^{d/2}\exp\Bigl(-\frac{|x|^2}{(1+\sigma^2)(2+\sigma^2)}\Bigr)\\
 &\le\exp\Bigl(-\frac{d}{2(1+\sigma^2)^2}\Bigr).
\end{align*}
\item The self-normalized mean \(\widehat m^Q(x)\) from \(B\) independent
copies satisfies \(\sqrt B(\widehat m^Q(x)-m^Q_\sigma(x))\Rightarrow N(0,\Gamma^Q)\),
where \(m^Q_\sigma(x)=x/(1+\sigma^2)\) and
\[
 \Gamma^Q(\sigma,x)=\frac1{\eta(\sigma,x)}\Bigl[\frac{\sigma^2}{\sigma^2+2}\,\Id
 +\frac{\sigma^4}{(\sigma^2+1)^2(\sigma^2+2)^2}\,xx^\top\Bigr].
\]
\item The posterior \(\pi_x=N(x/(1+\sigma^2),\,\sigma^2/(1+\sigma^2)\,\Id)\) that
the weights target satisfies
\[
 \KL(\pi_x\|N(0,\Id))=\tfrac12\bigl[d\log(1+\sigma^{-2})-d/(1+\sigma^2)+|x|^2/(1+\sigma^2)^2\bigr].
\]
If \(|x|^2=d\), then \(\log(1/\eta)=\frac{3d}{2\sigma^4}(1+o(1))\) and
\(\KL(\pi_x\|N(0,\Id))=\frac{3d}{4\sigma^4}(1+o(1))\) as \(\sigma\to\infty\).
\end{enumerate}
\end{theorem}

The fraction \(\eta\) is exponentially small in \(d/\sigma^4\). Self-normalized
importance sampling with \(B\) samples is accurate only when \(\log B\) exceeds
the divergence \(\KL(\pi_x\|N(0,\Id))\) \citep{chatterjee2018is}. Below the scale
\(\sigma^4\asymp d/\log B\), the batch field therefore collapses onto a few
nearest neighbours of \(x\). Above that scale it is a well-averaged
estimate, but by \cref{thm:folding} its signal is only of order
\(\sigma^{-\ell}\le(d/\log B)^{-\ell/4}\).

\subsection{The price}

For \(\alpha\in[0,1]\) and \(R\in\{P,Q\}\), let \(W_R=\varphi_\sigma(x-Y)\),
\(A=(Y-x)/\sigma^2\), \(D_R=\E W_R\) and \(g_R=\E[W_RA]/D_R\), with \(Y\sim R_0\).
\Cref{prop:estimator} gives the delta-method covariance
\(\Gamma^R_\alpha=D_R^{-2\alpha}\Cov(W_R(A-\alpha g_R))\) of the \(R\)-side batch
estimator. Define the per-point signal-to-noise ratio of the batch field along
the signal direction by
\[
 \SNR_{\alpha,B}(\sigma,x)^2=\frac{B\,\bigl(u^\top V^\sigma_\alpha(x)\bigr)^2}{u^\top(\Gamma^P_\alpha+\Gamma^Q_\alpha)u}.
\]
This is the asymptotic ratio of the squared signal to the variance of the
\(u\)-component of the batch field when positives and negatives are independent
batches of size \(B\). At \(\alpha=1\) it equals
\(B\,v_\sigma(u^\top x)^2/(\Gamma^P_{uu}+\Gamma^Q_{uu})\), where \(\Gamma^Q\) is the
covariance of \cref{thm:ess} and \(\Gamma^P\) its positive-side analogue
(\cref{app:hidden}).

\begin{theorem}[Batch price of the marginal fields]\label{thm:price}
Assume \cref{ass:hidden} and \(Q_0=N(0,\Id_d)\), and fix \(T>0\) and \(\alpha\in[0,1]\).
\begin{enumerate}
\item There are constants \(C\) and \(\sigma_1\), depending on \(T\), \(\alpha\) and
the law of \(Z\) but not on \(d\), \(\sigma\) or \(B\), such that for all \(d\ge2\) and
all \(x\) with \(|u^\top x|\le T\),
\[
 \SNR_{\alpha,B}(\sigma,x)^2\le C\,B\,d^{-\lfloor k^\ast/2\rfloor}
\]
for every \(\sigma\ge\sigma_1\). For \(\alpha=1\) the bound holds for every \(\sigma>0\).
\item The rate is attained: there is \(c>0\) such that, for \(\sigma=d^{1/4}\),
\(|x|^2\le2d\) and \(|u^\top x|\le T\),
\(\SNR_{\alpha,B}(\sigma,x)^2\ge B\,d^{-\lfloor k^\ast/2\rfloor}\bigl(c\,\pi^{(\alpha)}_{k^\ast}(u^\top x)^2-o(1)\bigr)\)
as \(d\to\infty\).
\end{enumerate}
\end{theorem}

For \(\alpha<1\) the restriction \(\sigma\ge\sigma_1\) excludes only bandwidths
below a constant. There \(\eta\le e^{-cd}\) (\cref{thm:ess}), so the estimator is
in the degenerate regime where the delta-method ratio does not describe it.

In the regime where the delta-method variance describes the estimator
(\(B\eta\gg1\)), the batch field resolves its own signal at a point only if
\(B\gtrsim d^{\lfloor k^\ast/2\rfloor}\), and no bandwidth avoids this. When
\(B\eta\lesssim1\), the estimator is in the degenerate importance-sampling
regime of \cref{thm:ess}(3). \Cref{thm:price} makes no finite-batch claim
there. Small
bandwidths lose the effective sample size. Large bandwidths shrink the folded
signal. The best compromise is at \(\sigma^4\asymp d\); numerically the
maximizer is \(\sigma^4/d\approx\VSnrArgFour\) for \(k^\ast=4\) and
\(\approx\VSnrArgThree\) for \(k^\ast=3\) (\cref{app:verification}). Fitted
exponents over \(d\in[3\cdot10^3,10^5]\) are \(\VSnrFour\) and \(\VSnrThree\) at
\(\alpha=1\), against \(-2\) and \(-1\). They are \(\VPriceZeroFour\) and
\(\VPriceZeroThree\) at \(\alpha=0\), and \(\VPriceHalfFour\) and \(\VPriceHalfThree\)
at \(\alpha=\tfrac12\).

\begin{corollary}[One exponent across the family]\label{cor:family}
Assume \cref{ass:hidden} with \(\E Z^2=1\), and suppose \(Z_s\) also satisfies it,
as it does for Gaussian-mixture latents. Consider the marginal field of any
method in \cref{tab:map} that matches the time-\(s\) law \(p_s\) with exponent
\(\alpha\) and bandwidth \(\sigma\), at the Gaussian state \(Q_s\), with teacher and
student batches sampled independently. Its per-point
signal-to-noise ratio obeys \cref{thm:price} with \(\sigma\) replaced by
\(\sigma/\sqrt{v_s}\) and \(Z\) by \(Z_s\). In particular:
\begin{enumerate}
\item the exponent \(d^{-\lfloor k^\ast/2\rfloor}\) is the same for IMM at any target
time \(s\), for any \(\alpha\), and for drifting (\(s=0\), \(\alpha=1\));
\item for symmetric \(Z\), the attained constant scales as
\(\lambda_s^{2k^\ast}\pi^{(\alpha)}_{k^\ast}(t)^2\), so matching at a later target time
attenuates the folded signal by \(\lambda_s^{k^\ast}\).
\end{enumerate}
\end{corollary}

Within the family, then, the hidden structure has the same polynomial price
wherever it is read from a marginal field. For a single query and one
independently sampled batch, an order-one signal-to-noise ratio needs
\(B\gtrsim d^{\lfloor k^\ast/2\rfloor}\). IMM couples its teacher and student particles.
The covariance of its field then has cross terms that \cref{thm:price} does not
cover, so for IMM the corollary describes independently resampled groups. The
corollary is not a necessary condition on every training batch: a generator
aggregates the field over query points and steps, and at \(\alpha=0\) the
estimator is unbiased (\cref{prop:estimator}). The coupled corner learns the same
structure through forward Stein correlations. These vanish below degree
\(k^\ast-1\) (\cref{thm:trichotomy}), so a single denoising correlation carries no
folded signal. The denoiser instead stores moment information in its weights
across steps. There the known costs are \(d^{k^\ast-1}\) for orientation-blind
features and for online SGD, and \(d^{k^\ast/2}\log d\) clean points for the
two-stage learner \citep{wang2026denoising}. Those are budgets for the whole training run; \cref{thm:total_samples} below
gives the matching total-sample analysis for marginal-field training across
steps and queries.

\begin{remark}[Reading the price]\label{rem:price}
(i) \emph{Order of the remaining mismatch.} The exponent depends on the order of
the first moment in which the current student differs from its target. If
covariance still differs (\(k^\ast=2\)), or the third moment differs
(\(k^\ast=3\)), a batch of order \(d\) suffices. Once the generator has
matched the first three moments and the remaining mismatch is a fourth
cumulant, the batch must grow to order \(d^2\). This predicts a staged
behaviour in which marginal-field methods quickly fit low-order structure and then slow down.
For a frozen encoder, \(d\) is the feature dimension, and \cref{thm:encoder}
formalizes how a nonlinear encoder collapses the remaining mismatch order to
one or two.
(ii) \emph{Comparison with lower bounds.} For even \(k^\ast\),
\(d^{k^\ast/2}\) is the statistical-query and low-degree exponent for
recovering a hidden direction \citep{dks2017,damian2024gaps}. It is also the
rate of the two-stage denoising learner of \citet{wang2026denoising}. For one
query, a single batch of the marginal field thus needs as many samples as a
rate-optimal learner needs in total. \Cref{thm:price} is a necessary condition
at a single point, in the delta-method regime. It does not bound the total number of samples used by a
training run, because a generator can average independent batch errors across
steps. It cannot average the self-normalization bias of order \(1/(B\eta)\)
(\cref{prop:estimator}). Keeping \(B\eta\gtrsim1\) forces
\(\sigma^4\gtrsim d/\log B\), and then the signal is at most of order
\((\log B/d)^{\ell/4}\).
\end{remark}

\subsection{Extensions: Laplacian scaling, total samples, subspaces and encoders}\label{sec:hidden_extensions}

We now resolve four structural questions left open by the single-point,
single-direction Gaussian analysis above: the exact high-dimensional behavior
of anisotropic and Laplacian kernels, the total-sample budget when averaging
over training steps and queries, multi-direction hidden subspaces, and the role
of frozen pretrained encoders.

\begin{theorem}[Anisotropic Gaussian and asymptotic Laplacian ESS]\label{thm:laplacian}
\begin{enumerate}
\item \emph{(Anisotropic Gaussian ESS.)} Let \(Y\sim N(0,\Sigma)\) on \(\R^m\)
with positive-definite covariance \(\Sigma\). For every \(\sigma>0\) and
\(x\in\R^m\), the effective sample fraction of \(W=\exp(-|x-Y|^2/(2\sigma^2))\)
is
\begin{align*}
 \eta(\sigma,x;\Sigma)&=\det\!\bigl(\Id_m-\Sigma^2(\Sigma+\sigma^2\Id_m)^{-2}\bigr)^{1/2}\\
 &\quad\times\exp\!\bigl(-x^\top\Sigma(\Sigma+\sigma^2\Id_m)^{-1}(2\Sigma+\sigma^2\Id_m)^{-1}x\bigr).
\end{align*}
For \(X\sim N(0,\Sigma)\),
\(\E[\log(1/\eta(\sigma,X;\Sigma))]=\frac{3\tr(\Sigma^2)}{2\sigma^4}\bigl(1+O(\norm{\Sigma}_{\mathrm{op}}/\sigma^2)\bigr)\)
as \(\sigma^2/\norm{\Sigma}_{\mathrm{op}}\to\infty\).
\item \emph{(Asymptotic Laplacian ESS.)} Let \(\Sigma_m\in\R^{m\times m}\) be
positive definite with \(\tr(\Sigma_m)\to\infty\) and \(\norm{\Sigma_m}_{\mathrm{op}}\le\Lambda\),
and let \(x_m\in\R^m\) satisfy \(|x_m|^2=\tr(\Sigma_m)(1+o(1))\),
\(x_m^\top\Sigma_mx_m=\tr(\Sigma_m^2)(1+o(1))\), and
\(\max_j|(\Sigma_m^{1/2}U_m^\top x_m)_j|/\sqrt{\tr(\Sigma_m^2)}\to0\) in the
eigenbasis \(U_m\) of \(\Sigma_m\) (all three hold with probability \(1-o(1)\)
for \(x_m\sim N(0,\Sigma_m)\) whenever
\(d_{\mathrm{eff}}(\Sigma_m):=(\tr\Sigma_m)^2/\tr(\Sigma_m^2)\to\infty\) and
\(\tr(\Sigma_m^2)/(\Lambda^2\log m)\to\infty\), in particular for isotropic
\(N(0,\Id_m)\)). Then for every fixed \(\tau>0\) and
\(W_{\mathrm{Lap}}=\exp(-|x_m-Y|/\tau)\) with \(Y\sim N(0,\Sigma_m)\),
\[
 \frac{\eta_{\mathrm{Lap}}(\tau,x_m;\Sigma_m)}{\exp\!\bigl(-3\tr(\Sigma_m^2)/(4\tau^2\tr(\Sigma_m))\bigr)}\to1
 \qquad(m\to\infty).
\]
In particular, for isotropic \(N(0,\Id_m)\),
\(\lim_{m\to\infty}\eta_{\mathrm{Lap}}(\tau,x_m;\Id_m)=\exp(-3/(4\tau^2))\).
\item \emph{(Flat-ESS collapse under \(\sqrt m\)-scaled temperatures.)} If
features are unit-RMS normalized (\(\tr(\Sigma_m)=m\)) and \(\tau_m=c\sqrt m\)
for fixed \(c>0\), then \(\eta_{\mathrm{Lap}}(\tau_m,x_m;\Sigma_m)\to1\) as
\(d_{\mathrm{eff}}(\Sigma_m)\to\infty\).
\end{enumerate}
\end{theorem}

\Cref{thm:laplacian} replaces the heuristic local linearization of the
Laplacian kernel with an exact high-dimensional limit: at fixed \(\tau=1\) on
isotropic Gaussians, \(\eta_{\mathrm{Lap}}\to e^{-3/4}\approx\VLapLimIso\),
matching the Monte Carlo values \(\VLapSmall\) (\(d=16\)) and \(\VLapLarge\)
(\(d=4096\)) of \cref{app:verification}. Part~3 agrees with the E7 observations
in \cref{sec:exp_local}: scaling Laplacian temperatures by
\(\sqrt m\) on unit-RMS encoder features drives \(\eta_{\mathrm{Lap}}\to1\),
collapsing local neighborhoods into nearly uniform batch averaging.

\begin{theorem}[Multi-step fixed-state correlation SNR across steps and queries]\label{thm:total_samples}
Assume \cref{ass:hidden} with \(\E Z^2=1\) and \(Q_0=N(0,\Id_d)\). Fix the
known-direction test field \(\varphi(x)=u\) if \(k^\ast\) is odd and
\(\varphi(x)=(u^\top x)\,u\) if \(k^\ast\) is even. Across \(T\ge1\)
independent steps at this fixed Gaussian student state, draw independent
batches \(\{Y^+_{t,j}\}_{j=1}^B\sim P_0\), \(\{Y^-_{t,j}\}_{j=1}^B\sim Q_0\)
and \(M\ge1\) independent queries \(\{X_{t,i}\}_{i=1}^M\sim Q_0\), and form
the unbiased \(\alpha=0\) (IMM/MMD) multi-step correlation estimator
\[
 \widehat{\mathcal C}_{T,M,B}(\sigma)=\frac1T\sum_{t=1}^T\frac1M\sum_{i=1}^M
 \inner{\widehat V^{(t)}_0(X_{t,i})}{\varphi(X_{t,i})}.
\]
\begin{enumerate}
\item \emph{(Fixed-state total-sample SNR upper bound.)} There is a constant \(C\),
depending only on the law of \(Z\), such that for every \(d\ge2\), every
\(\sigma>0\), and every \(T,M,B\ge1\) (including the infinite-query limit
\(M\to\infty\)),
\[
 \SNR^2_{\mathrm{tot}}(T,M,B;\sigma):=\frac{(\E\,\widehat{\mathcal C}_{T,M,B}(\sigma))^2}{\Var(\widehat{\mathcal C}_{T,M,B}(\sigma))}
 \le C\,(T B)\,d^{-\lfloor k^\ast/2\rfloor}.
\]
\item \emph{(Attainment and amortization at \(\alpha=0\).)} At \(\sigma=d^{1/4}\),
there is \(c>0\) depending only on the law of \(Z\) such that for all
sufficiently large \(d\) and all \(T,M,B\ge1\),
\[
 \SNR^2_{\mathrm{tot}}(T,M,B;d^{1/4})\ge c\,\min\!\bigl(TM,\;TB\,d^{-\lfloor k^\ast/2\rfloor}\bigr).
\]
In particular, whenever \(M\ge B\,d^{-\lfloor k^\ast/2\rfloor}\) (for instance
\(M=B\), or \(M=1\) with \(B\le d^{\lfloor k^\ast/2\rfloor}\)), the unbiased
\(\alpha=0\) estimator attains order-one SNR at total sample budget
\(N_{\mathrm{tot}}=TB\asymp d^{\lfloor k^\ast/2\rfloor}\) by averaging across
steps.
\item \emph{(Per-step batch floor for \(\alpha>0\).)} For \(\alpha\in(0,1]\),
averaging over \(T\) independent steps divides the delta-method variance by
\(T\) while leaving the finite-batch self-normalization bias
\(\E[\widehat V_\alpha(x)]-V_\alpha(x)\) of \cref{prop:estimator} unchanged.
Maintaining \(B\,\eta(\sigma,x)\ge\kappa\) at \(|x|^2=d\) forces
\(\sigma^4\ge\frac{3d}{2\log(B/\kappa)}(1+o(1))\), capping the folded signal
at \(O\bigl((\log(B/\kappa)/d)^{\ell(k^\ast)/4}\bigr)\).
\end{enumerate}
\end{theorem}

\Cref{thm:total_samples} places local fixed-state correlation estimation for
marginal fields on the same total-sample footing as the amortized budgets of
denoising \citep{wang2026denoising}: even with infinite queries per step and
averaging over \(T\) independent steps, resolving the correlation along \(u\) at
the Gaussian state requires \(N_{\mathrm{tot}}=TB\asymp d^{\lfloor k^\ast/2\rfloor}\).
This characterizes local estimator SNR rather than unknown-direction recovery
or adaptive neural-network training complexity (\cref{sec:discussion}), and it
separates \(\alpha=0\) (unbiased, amortizable across small batches) from
\(\alpha>0\) (subject to a non-averaging per-step batch bias floor).

\begin{theorem}[Multi-direction hidden subspace folding and batch price]\label{thm:subspace}
Let \(U\in\R^{d\times r}\) have orthonormal columns (\(1\le r<d\)) and let
\(P_0=\Law(UZ+(\Id_d-UU^\top)G)\), where \(G\sim N(0,\Id_d)\) is independent of
\(Z\in\R^r\), \(\E e^{c|Z|^2}<\infty\) for some \(c>0\), and \(Z\) matches all
moments of \(N(0,\Id_r)\) up to order \(k^\ast-1\) (\(k^\ast\ge3\)) while
differing at order \(k^\ast\) with cumulant tensor difference
\(\Delta M_{k^\ast}=\E Z^{\otimes k^\ast}-\E G_r^{\otimes k^\ast}\neq0\). Put
\(Q_0=N(0,\Id_d)\) and \(\ell=\ell(k^\ast)\). Then:
\begin{enumerate}
\item \emph{(Subspace confinement.)} For every \(\sigma>0\) and \(x\in\R^d\),
\(V^\sigma(x)=U\,v_\sigma(U^\top x)\in\operatorname{span}(U)\), where
\(v_\sigma(t)=\E[Z\mid Z+\sigma\xi_r=t]-t/(1+\sigma^2)\) on \(\R^r\).
\item \emph{(Multivariate folding limit.)} Uniformly on compact subsets of
\(\R^r\), \(\sigma^{\ell}v_\sigma(t)\to\pi_{k^\ast}(t)\) with error
\(O(\sigma^{-2})\), where \(\pi_{k^\ast}\colon\R^r\to\R^r\) is affine of degree
at most one. For \(k^\ast=3\), \(\pi_3(t)\equiv-\frac12\Delta M_3[\cdot,\Id_r]\);
for \(k^\ast=4\),
\(\pi_4(t)=-\frac12\Delta M_4[t,\cdot,\Id_r]+\frac18\Delta M_5[\cdot,\Id_r,\Id_r]\).
Note that for \(r\ge2\), a nonzero tensor \(\Delta M_4\) can have vanishing
partial trace \(\Delta M_4[\cdot,\cdot,\Id_r]=0\), in which case the leading
affine folded term vanishes and higher-order terms govern the field.
\item \emph{(Local batch-SNR price.)} Fix \(r\), \(T>0\), \(\alpha\in[0,1]\),
and any unit direction \(v\in\operatorname{span}(U)\). There are constants
\(C,\sigma_1\) independent of \(d,\sigma,B\) such that for all \(d\ge r+1\) and
\(|U^\top x|\le T\),
\[
 \frac{B\,(v^\top V^\sigma_\alpha(x))^2}{v^\top(\Gamma^P_\alpha+\Gamma^Q_\alpha)v}
 \le C\,B\,d^{-\lfloor k^\ast/2\rfloor}
\]
for every \(\sigma\ge\sigma_1\) (and every \(\sigma>0\) when \(\alpha=1\)).
Conversely, there is \(c>0\) such that for \(\sigma=d^{1/4}\), \(|x|^2\le2d\),
and \(|U^\top x|\le T\), the rate is attained with lower bound
\(B\,d^{-\lfloor k^\ast/2\rfloor}\bigl(c\,(v^\top U\pi^{(\alpha)}_{k^\ast}(U^\top x))^2-o(1)\bigr)\)
as \(d\to\infty\), which is non-degenerate whenever
\(v^\top U\pi^{(\alpha)}_{k^\ast}(U^\top x)\neq0\).
\end{enumerate}
\end{theorem}

\begin{theorem}[Feature-space pullback flow and encoder order collapse]\label{thm:encoder}
Let \(\phi\colon\R^D\to\R^m\) be a frozen \(C^2\) feature map with bounded
first and second derivatives and Jacobian \(J_\phi(x)\in\R^{m\times D}\).
\begin{enumerate}
\item \emph{(Pullback Wasserstein gradient flow.)} For any \(\alpha\in[0,1]\),
\(\sigma>0\), and compactly supported \(P_0,Q_0\) on \(\R^D\), along any smooth
continuity equation \(\partial_tQ_t+\dvg(Q_tv)=0\),
\begin{align*}
 &\frac{d}{dt}\Big|_{t=0}D_{2-\alpha}\bigl((\phi_\#Q_t)_\sigma\,\big\|\,(\phi_\#P_0)_\sigma\bigr)\\
 &\qquad=-\int_{\R^D}\Bigl\langle J_\phi(x)^\top\bigl(S_\sigma V^\sigma_\alpha[\phi_\#P_0,\phi_\#Q_0]\bigr)(\phi(x)),\;v(x)\Bigr\rangle dQ_0(x).
\end{align*}
Hence the pullback noise-injected field
\(v_\phi(x)=J_\phi(x)^\top(S_\sigma V^\sigma_\alpha[\phi_\#P_0,\phi_\#Q_0])(\phi(x))\)
is the exact \(W_2\) gradient flow of the feature-space divergence. If
\(v_\phi=0\) \(Q_0\)-a.e., \(J_\phi(x)\) has full row rank \(m\) on
\(\operatorname{supp}(Q_0)\), and \(\phi_\#Q_0\) has a nonzero absolutely
continuous part on \(\R^m\), then \(\phi_\#Q_0=\phi_\#P_0\).
\item \emph{(Conditional encoder order collapse.)} Under \cref{ass:hidden} in
ambient dimension \(D\) with order \(k^\ast\ge3\) and \(Q_0=N(0,\Id_D)\),
suppose \(\phi\in L^2(Q_0;\R^m)\). Then the feature-mean difference admits the
Hermite expansion
\[
 \Delta\mu_\phi:=\E_{P_0}\phi(X)-\E_{Q_0}\phi(X)
 =\sum_{j\ge k^\ast}\frac{c_j}{j!}\,\E_{Q_0}\bigl[\phi(X)\,\He_j(u^\top X)\bigr].
\]
Whenever \(\Delta\mu_\phi\neq0\), the mismatch order drops from \(k^\ast\) in
\(\R^D\) to \(k_\phi^\ast=1\) in \(\R^m\). In particular, if
\(\phi_\#Q_0=N(\mu_\phi,\Sigma_\phi)\) and
\(\phi_\#P_0=N(\mu_\phi+\Delta\mu_\phi,\Sigma_\phi)\) with
\(e_\phi=\Delta\mu_\phi/|\Delta\mu_\phi|\), fix \(C_0>0\) and set the critical
anisotropic bandwidth \(\sigma_\phi^4=\tr(\Sigma_\phi^2)\)
(\cref{thm:laplacian}) with \(\sigma_\phi^2\ge2\norm{\Sigma_\phi}_{\mathrm{op}}\).
Then for every mean shift with \(|\Delta\mu_\phi|^2\le C_0\sigma_\phi^2\) and
every feature query \(z\in\R^m\) satisfying the quadratic norm bound
\[
 (z-\mu_\phi)^\top\Sigma_\phi(\Sigma_\phi+\sigma_\phi^2\Id_m)^{-1}(2\Sigma_\phi+\sigma_\phi^2\Id_m)^{-1}(z-\mu_\phi)\le C_0
\]
(which holds with high probability for \(z\sim N(\mu_\phi,\Sigma_\phi)\) as
\(C_0\) grows, since its expectation is at most \(1\)), the feature-space
drifting field satisfies
\(e_\phi^\top V^{\sigma_\phi}(z)=|\Delta\mu_\phi|+O(\norm{\Sigma_\phi}_{\mathrm{op}}|\Delta\mu_\phi|/\sigma_\phi^2)\)
and its single-query signal-to-noise ratio along \(e_\phi\) satisfies
\[
 \SNR^2_{1,B}(\sigma_\phi,z)=\Theta\!\left(B\,\frac{|\Delta\mu_\phi|^2}{e_\phi^\top\Sigma_\phi e_\phi}\right),
\]
with constants depending only on \(C_0\) (and not on \(D\) or \(m\)).
\end{enumerate}
\end{theorem}

\begin{figure}[t]
\centering
\includegraphics[width=\linewidth]{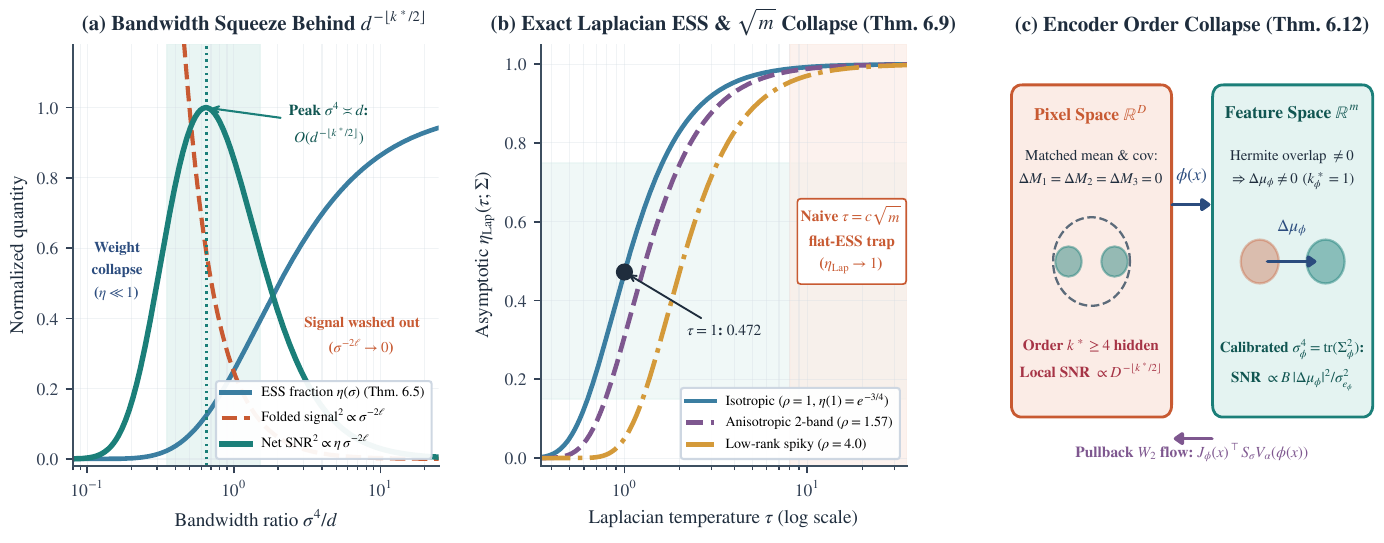}
\caption{High-dimensional kernel concentration and feature-space order collapse
(\cref{thm:ess,thm:price,thm:laplacian,thm:encoder}). (a)~The bandwidth
squeeze: shrinking \(\sigma^4/d\) causes exponential weight collapse
(\(\eta\ll1\)), while enlarging \(\sigma^4/d\) washes out the folded signal
(\(\sigma^{-2\ell}\to0\)), leaving a narrow peak at \(\sigma^4\asymp d\) of
height \(O(d^{-\lfloor k^\ast/2\rfloor})\). (b)~Exact asymptotic Laplacian ESS
\(\exp(-3\tr(\Sigma^2)/(4\tau^2\tr(\Sigma)))\) (\cref{thm:laplacian}): fixed
\(\tau=1\) on isotropic data converges to \(e^{-3/4}\approx0.472\), whereas
\(\tau=c\sqrt m\) pushes \(\eta_{\mathrm{Lap}}\to1\) into the flat-ESS trap.
(c)~Conditional encoder order collapse (\cref{thm:encoder}): an aligned
nonlinear feature map \(\phi\) converts an order-\(k^\ast\) pixel mismatch into
a first-order feature mean shift \(\Delta\mu_\phi\), driving pixel updates via
the pullback flow \(J_\phi(x)^\top S_\sigma V_\alpha(\phi(x))\).}
\label{fig:highdim_encoder_geom}
\end{figure}

Under \cref{thm:encoder}, a nonlinear encoder with a sufficiently
strong, aligned order-\(k^\ast\) Hermite projection satisfying
\(|\Delta\mu_\phi|^2/(e_\phi^\top\Sigma_\phi e_\phi)=\Omega(1)\) replaces
the \(D^{\lfloor k^\ast/2\rfloor}\) pixel-space local-SNR barrier with an
order-one feature mean mismatch when the feature-space bandwidth is calibrated
to the anisotropic scale \(\sigma_\phi^4\asymp\tr(\Sigma_\phi^2)\).
The flat \(\tau\propto\sqrt m\) regime of \cref{thm:laplacian}(3) does not
provide that calibration. Freezing an encoder does not guarantee alignment for
arbitrary hidden structure. \Cref{fig:highdim_encoder_geom} visualizes the bandwidth
squeeze behind \(d^{-\lfloor k^\ast/2\rfloor}\), the exact asymptotic Laplacian
ESS law of \cref{thm:laplacian}, and the encoder order-collapse map of
\cref{thm:encoder}.

\section{Wiener Bregman--Stein transport}\label{sec:wbs}

The previous sections describe each coordinate of the family separately. This
section combines them into one objective, Wiener Bregman--Stein (WBS)
transport. Each design choice of WBS is fixed by a result above. A
clean-endpoint model \(f_\theta(x_t,t)\), the case \(s=r=0\) of \eqref{eq:family},
is trained on the coupled denoising target and a marginal Stein--Bregman field
at once. The weights come from the Wiener law of \cref{cor:wiener}, and the
model is sampled by restart.

\begin{definition}[WBS objective]\label{def:wbs}
Fix a kernel bandwidth \(\sigma\), an exponent \(\alpha\in[0,1]\), step sizes
\(\eta_t>0\), and a data scale \(\sigma_{\mathrm d}\). Let
\(\rho_W(t)=t^2/((1-t)^2\sigma_{\mathrm d}^2+t^2)\). For a batch
\(\{(x_0^{(i)},\epsilon^{(i)})\}_{i\le B}\) at time \(t\), put \(y_i=f_\theta(x_t^{(i)},t)\).
The WBS loss is
\[
 \widehat{\mathcal L}_t(\theta)=\frac1B\sum_{i}\Bigl[(1-\rho_W(t))\,|y_i-x_0^{(i)}|^2
 +\rho_W(t)\,\bigl|y_i-\sg[y_i+\eta_t\,c_B\,\widetilde V_\alpha(y_i)]\bigr|^2\Bigr],
\]
where \(\widetilde V_\alpha(y_i)\) is the batch Stein--Bregman field with positives
\(\{x_0^{(j)}\}_{j\ne i}\) and negatives \(\{y_j\}_{j\ne i}\). Both diagonals are
masked, so the coupled partner \(x_0^{(i)}\) never enters the marginal field at
\(y_i\). The factor \(c_B\in(0,c_{\max}]\) is a positive per-batch normalization.
In the \emph{noise-injected} variant, \(\widetilde V_\alpha(y_i)\) is averaged over
evaluations at \(y_i+\sigma\xi\). Samples are drawn by restart
(\cref{thm:restart}) on a grid \(1=t_1>\dots>t_K\).
\end{definition}

At \(t\to0\) the weight \(\rho_W\) vanishes and WBS is denoising. At \(t=1\)
it equals one, and WBS is drifting with exponent \(\alpha\). In between, the
marginal weight equals the Wiener bound on the fraction of the variance that
coupled regression cannot reproduce (\cref{cor:wiener}). In image-scale
feature spaces, practical multi-scale instantiations evaluate the marginal
field with a Laplacian kernel at several calibrated temperatures, paired with
per-scale RMS normalization or a capped scaling factor
\(c_B=\min(1,c/\mathrm{rms})\).

\subsection{What WBS optimizes}

We first state the general fact behind any mixture of a coupled and a marginal
term. Let
\[
 J_\rho(f)=(1-\rho)\,\E|f(x_t)-x_0|^2+\rho\,D(f\#p_t,P_0)
\]
for a divergence \(D\ge0\) that vanishes only at equality.

\begin{proposition}[Bias of mixing]\label{prop:mixing}
Let \(\Delta(t)=\inf\{\E|T(x_t)-\E[x_0\mid x_t]|^2:\ T\#p_t=P_0\}\), which is
finite for \(t>0\). Every \(f^\ast\) with \(J_\rho(f^\ast)\le J_\rho(T)\) for all
\(T\) with \(T\#p_t=P_0\), in particular every minimizer of \(J_\rho\) with
\(\rho\in(0,1)\), satisfies
\[
 D(f^\ast\#p_t,P_0)\le\frac{1-\rho}{\rho}\,\Delta(t),\qquad
 \E|f^\ast(x_t)-\E[x_0\mid x_t]|^2\le\Delta(t),
\]
and \(\Delta(t)\ge\W^2(\Law(\E[x_0\mid x_t]),P_0)\ge(\sqrt{V_0}-\sqrt{V_0-\mmse(t)})^2\).
\end{proposition}

The two terms pull in different directions: regression pulls toward the
conditional mean, whose law has the wrong variance (\cref{thm:horizon}). A
mixed objective can therefore be biased when \(\rho<1\); whether it is depends
on \(D\) and on the data. The next theorem shows that WBS with noise injection
is exactly such a mixture, with an explicit divergence.

\begin{theorem}[WBS is a gradient method]\label{thm:wbs}
Let \(P_0\) and the outputs of \(f\) be supported in a ball, fix \(t\in(0,1)\),
and write \(\rho=\rho_W(t)\). Consider the population version of \cref{def:wbs}
with \(c_B=1\) and \(B\to\infty\), so that the marginal field at \(y=f(x_t)\) is
\(V^\sigma_\alpha[P_0,f\#p_t]\).
\begin{enumerate}
\item \emph{(Potential.)} With noise injection, the population WBS gradient
with respect to \(f\) in any bounded direction \(\psi\) equals the directional
derivative of
\[
 J_t(f)=(1-\rho)\,\E|f(x_t)-x_0|^2+2\eta_t\rho\,D_{2-\alpha}\bigl((f\#p_t)_\sigma\,\big\|\,P_\sigma\bigr).
\]
The same holds with raw evaluation when \(\alpha=0\), with \(D_{2-\alpha}((f\#p_t)_\sigma\|P_\sigma)\)
replaced by \(\frac12\MMD^2(f\#p_t,P_0)\) for the kernel \(\varphi_\sigma\).
\item \emph{(Bias.)} Every minimizer \(f^\ast\) of \(J_t\) satisfies
\[
 D_{2-\alpha}\bigl((f^\ast\#p_t)_\sigma\,\big\|\,P_\sigma\bigr)\le\frac{1-\rho}{2\eta_t\rho}\,\Delta(t)
 =\frac{(1-t)^2\sigma_{\mathrm d}^2}{2\eta_t\,t^2}\,\Delta(t),
\]
and \(\E|f^\ast(x_t)-\E[x_0\mid x_t]|^2\le\Delta(t)\).
\item \emph{(Endpoints.)} At \(\rho=0\) the unique minimizer is
\(\E[x_0\mid x_t]\). At \(\rho=1\), every stationary \(f\) whose output law has
a nonzero absolutely continuous part satisfies \(f\#p_t=P_0\).
\end{enumerate}
\end{theorem}

With noise injection, WBS descends \(J_t\), whose bias is bounded by part~2.
As \(t\to1\), the bound on
\(D_{2-\alpha}\) vanishes provided \((1-t)^2/\eta_t\to0\), for example with a constant
step. As \(t\to0\), \(\Delta(t)\le2\W^2(p_t,P_0)+2\E|x_t-x_0|^2\to0\), so the minimizer
approaches the conditional mean, which approaches the data. With raw
evaluation and \(\alpha>0\), the marginal term is the blob approximation of
\cref{thm:flow}(3). It keeps the first-order folded signal of
\cref{thm:trichotomy}(3), but it is no longer the gradient of \(J_t\).

\begin{corollary}[Equilibrium safety]\label{cor:wbssafe}
In the batch objective of \cref{def:wbs}, suppose a batch reaches the coupled
configuration \(y_i=x_0^{(i)}\) for all \(i\). Then the WBS gradient vanishes
for every \(\alpha\). If instead only the negative diagonal were masked, then
with raw evaluation the marginal term would move every \(y_i\) away from its
local kernel mean at the rate \(\lambda_{\alpha,i}\) of \cref{prop:diagonal}. Any
normalization \(c_B\in(0,c_{\max}]\) preserves the zeros of the marginal field.
A constant normalization \(c_B\equiv c\) also preserves the potential of
\cref{thm:wbs}, with step \(\eta_tc\). A batch-dependent factor in general does
not, because it rescales the marginal gradient alone. An unconditional RMS
normalization moreover rescales a vanishing batch field to a fixed size.
\end{corollary}

\subsection{Design rules}

The results of the paper translate into the following choices for WBS and,
more generally, for any method of the family.
\begin{enumerate}[leftmargin=*]
\item \emph{Weights.} Use \(\rho_W(t)\). It is the largest share of the
variance that coupled regression can leave unexplained (\cref{cor:wiener}).
With a step \(\eta_t\) bounded below near \(t=1\), it makes the bias bound of
\cref{thm:wbs} vanish as \(t\to1\).
\item \emph{Evaluation.} Noise injection gives exact descent on \(J_t\)
(\cref{thm:wbs}). Raw evaluation is cheaper and keeps the folded first-order
signal (\cref{thm:trichotomy}). At \(\alpha=0\) the two are equivalent up to
bandwidth.
\item \emph{Exponent.} Choose \(\alpha\) small when \(B\eta\) is small, because
the estimator is then unbiased (\cref{prop:estimator}). Choose it close to one
when modes are separated and the batch is large, for its tail speed
(\cref{prop:tail}).
\item \emph{Bandwidth and batch.} Use \(\sigma^4\asymp d\) in the space where the
field is computed, or a Laplacian kernel at fixed temperature
(\cref{thm:price,thm:laplacian}). If the marginal term must learn
structure that is hidden at order \(k^\ast\), the batch must grow like
\(d^{\lfloor k^\ast/2\rfloor}\) (\cref{cor:family}). Otherwise the field should
be computed in features in which the remaining mismatch has low order.
\item \emph{Masks and normalization.} Mask both diagonals, and use a capped
positive normalization (\cref{cor:wbssafe}).
\item \emph{Sampling.} Prefer restart sampling when the effective step gain
contracts (\(L_k(1-t_k)<1\)), and avoid naive deterministic chaining of a
marginals-only map without intermediate-law training (\cref{thm:restart,prop:chain}).
\end{enumerate}

\subsection{Practical one-step instantiation in feature space}\label{sec:wbs_practical}

Our CIFAR-10 experiments (\cref{sec:experiments}) evaluate the one-step endpoint
(\(t=1\), \(\rho_W=1\), without the intermediate Wiener-weighted denoising
branch) inside six spatial feature maps of a frozen pretrained encoder
(unit-RMS normalized per batch) plus a \(0.1\)-weight raw-pixel anchor. The
practical implementation translates the theoretical findings into an augmented
field update with four concrete components:
\begin{enumerate}[leftmargin=*]
\item \emph{ESS-calibrated Laplacian temperatures.} Under the baseline drifting
scaling \(\tau\in\{0.25,0.5,1.0,2.0\}\sqrt{d}\) on unit-RMS feature maps,
pairwise distances concentrate around \(\sqrt{2d}\), driving the kernel
effective sample fraction \(\eta\) into \([0.83,0.999]\) across all semantic
layers (\cref{thm:laplacian}(3), \cref{fig:cifar_ess}(a)). We instead
calibrate four temperatures per map once on real feature batches so that the
positive Laplacian weights \(\exp(-|y_i-y_j|/\tau_s)\) hit target ESS levels
\(\eta_{\mathrm{target}}\in\{0.15,0.30,0.50,0.75\}\).
\item \emph{Stabilized symmetric-masked Stein--Bregman field.} For each scale
\(\tau_s\), we stabilize the Laplacian affinities by a single symmetric median
distance \(d_{\mathrm{ref}}=\tfrac12(\mathrm{median}(d^+)+\mathrm{median}(d^-))\)
inside \(k_{ij}=\exp(-\operatorname{clip}((d_{ij}-d_{\mathrm{ref}})/\tau_s,[-40,40]))\),
mask the diagonal (\(i=j\)) symmetrically on both positive and negative
matrices (\cref{cor:wbssafe}), form Laplacian gradient weights
\(w_{ij}=k_{ij}\tau_s/\max(d_{ij},10^{-4})\), and evaluate the separate-norm
Bregman update
\[
 v^{(1)}_{s,i}=\frac{\widehat f^+_{s,i}}{\widehat p_{s,i}^{\,\alpha}}
 -\frac{\widehat f^-_{s,i}}{\widehat q_{s,i}^{\,\alpha}},
 \qquad \alpha=\tfrac12,
\]
with \(\widehat f^+_{s,i}=\frac1{B-1}\sum_{j\ne i}w^+_{ij}(y^+_j-y_i)\) and
analogous \(\widehat f^-_{s,i},\widehat p_{s,i},\widehat q_{s,i}\).
\item \emph{Matrix-free full local covariance action with centering and cap.}
Using the row-normalized local posteriors \(p_{ij}\propto k^+_{ij}\) and
\(q_{ij}\propto k^-_{ij}\) with local means \(\widehat\mu^+_{s,i},\widehat\mu^-_{s,i}\),
we compute the full (non-diagonal) local covariance action in \(O(B^2 d)\)
without materializing \(d\times d\) matrices:
\[
 v^{(2)}_{s,i}=\frac1{\tau_s^2}\bigl(\widehat\Sigma^+_{s,i}-\widehat\Sigma^-_{s,i}\bigr)\,\bigl(y_i-\widehat\mu^-_{s,i}\bigr).
\]
We center \(v^{(2)}_s\) across the batch,
\(\tilde v^{(2)}_{s,i}=v^{(2)}_{s,i}-\frac1B\sum_j v^{(2)}_{s,j}\), apply a
trust-region RMS cap
\(c_s=\min\bigl(1,\mathrm{rms}(v^{(1)}_s)/\mathrm{rms}(\tilde v^{(2)}_s)\bigr)\),
and form \(v_s=v^{(1)}_s+\beta\,c_s\,\tilde v^{(2)}_s\) with
\(\beta=0.5\) (vanishing identically at \(P=Q\)). Each scale \(v_s\) is then
RMS-normalized to \(\mathrm{rms}(y^+)\) (\texttt{scale\_frac} \(=1.0\)) before
weighted averaging across scales.
\item \emph{Scheduled second-half global anchor (\texttt{v3}).} To test global
mean and moment alignment without diluting early mode discovery, the
\texttt{v3} variant appends a fifth coarse scale calibrated to
\(\eta_{\mathrm{global}}=0.95\) whose weight ramps linearly from \(0\) to \(1\)
over training progress \(0.5\to1.0\) (\cref{fig:unified}(c)), evaluated either
with \(\alpha=\tfrac12,\beta=0.5\) (\texttt{v3}) or as an unnormalized MMD
anchor \(\alpha=0,\beta=0\) (\texttt{v3m}).
\end{enumerate}

\begin{figure}[t]
\centering
\includegraphics[width=\linewidth]{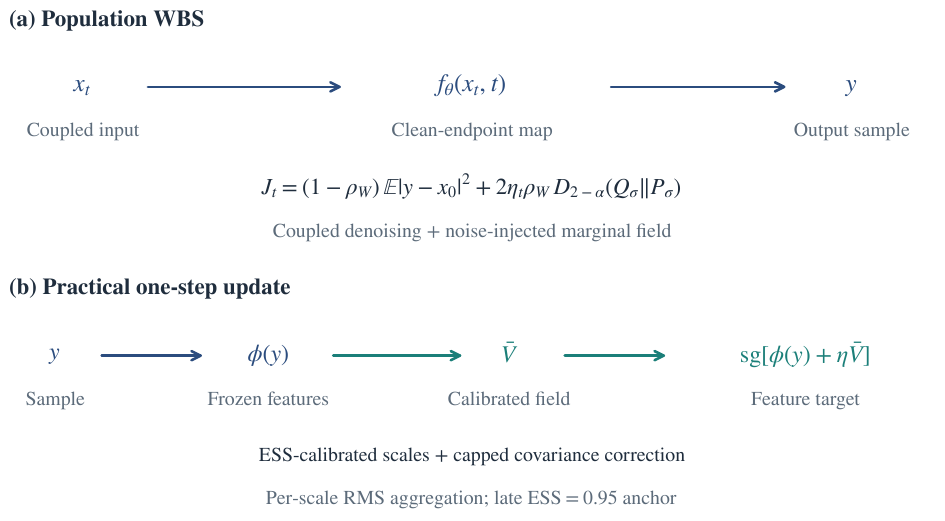}
\caption{WBS training at two levels. (a)~The population objective combines
coupled denoising and marginal distribution matching with Wiener weight
\(\rho_W(t)\); noise injection gives exact descent on \(J_t\)
(\cref{def:wbs,thm:wbs}). (b)~The practical one-step update forms a
stop-gradient target in frozen feature space using ESS-calibrated Laplacian
fields, capped covariance correction and per-scale RMS aggregation
(\cref{sec:wbs_practical}). The late anchor uses \(\mathrm{ESS}=0.95\).
This raw-sample update is outside the population gradient-flow guarantee.}
\label{fig:wbs_arch}
\end{figure}

We emphasize the distinction between theory and practice: because this
image-scale update uses raw-sample Laplacian affinities, per-scale RMS
normalization, and the batch-centered, trust-region-capped second-order term
\(v^{(2)}_s\), it is a practical engineering instantiation motivated by
\cref{sec:flows,sec:hidden,sec:wbs} rather than the exact noise-injected
Gaussian gradient flow analysed in \cref{thm:flow,thm:wbs}.
\Cref{fig:wbs_arch} contrasts the theoretical WBS objective with this practical
one-step feature-space pipeline side by side.

\section{Empirical verification and image-scale experiments}\label{sec:experiments}

We test the predictions of \cref{sec:reverse,sec:flows,sec:horizon,sec:hidden,sec:wbs}
in four stages: (i)~controlled synthetic checks (E1--E4, E9) verifying each
closed-form scaling law, flow property, and drift against the theorems
(\cref{sec:exp_synth}); (ii)~a unified matched-backbone empirical study
(U1--U3) comparing all five paradigms of \cref{fig:unified,tab:map} (diffusion
(DDIM), consistency/flow maps, two-time IMM (\(\alpha=0\)), drifting
(\(\alpha=1\)) / Bregman--Stein (\(\alpha=\tfrac12\)), and WBS) across 2D
multimodal transport, high-dimensional hidden-component learning with
encoder collapse, and real \(16\times 16\) handwritten-digit generation
(\cref{sec:exp_unified}); (iii)~an empirical kernel-locality diagnosis (E7) on
frozen vision features together with dual-dataset local schedule ablations
(\cref{sec:exp_local}); and (iv)~four pre-registered, matched-encoder one-step
CIFAR-10 campaigns on \(\mathrm{RTX}\,4090\) GPUs comprising 44 stored
5{,}000-kimg production runs: a 4-arm seed-0 screen and an 8-run paired
four-seed confirmation on seeds~1--4 in each of \texttt{v1}, \texttt{v2}, and
\texttt{v3} (36 runs), plus an 8-run matched-\(\alpha\) four-seed control
(\texttt{v3\_alpha\_control}, seeds~1--4) isolating \(\alpha=0.5\) versus
\(\alpha=1.0\) inside the identical calibrated field implementation
(\cref{sec:exp_cifar}). Closed-form numerical checks of the analytical
identities appear in \cref{app:verification}.

\subsection{Synthetic verification of the theory (E1--E4, E9)}\label{sec:exp_synth}

We instantiate the synthetic protocols on the hidden-component laws of
\cref{app:verification} (skewed latent with \(k^\ast=3\), \(c_3=0.3086\);
bimodal latent with \(k^\ast=4\), \(c_4=-1.3122\)), separated Gaussian mixtures,
coupled particle configurations, and one-dimensional Wiener--Bregman--Stein
mixtures where exact quadrature is available.

\begin{figure}[t]
\centering
\includegraphics[width=\linewidth]{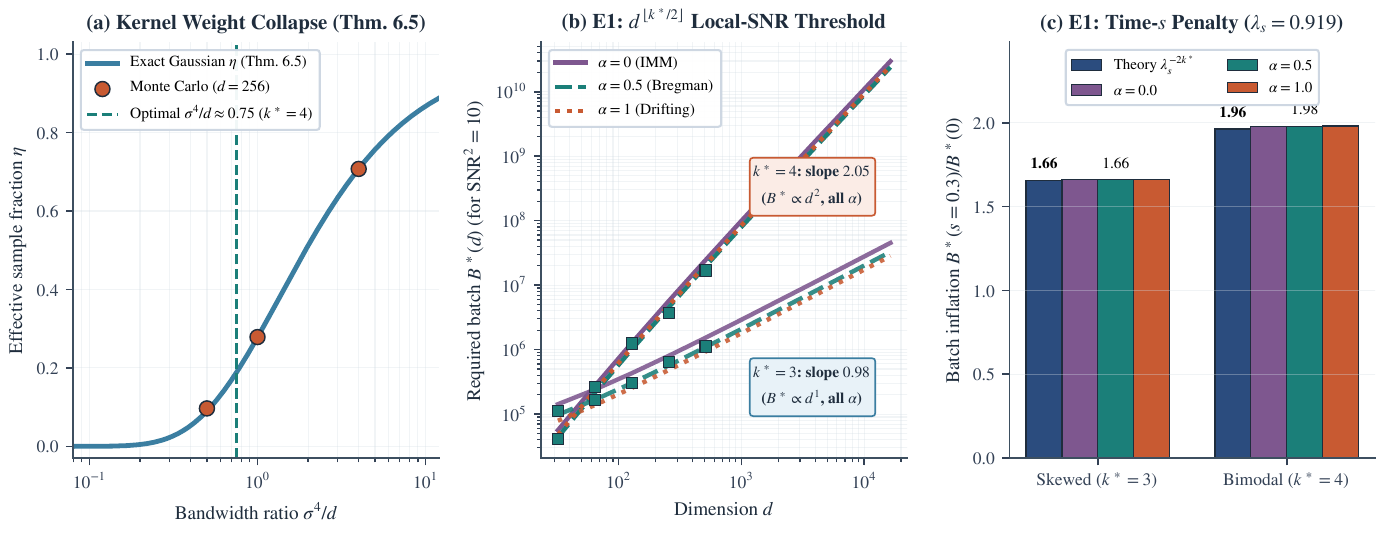}
\caption{Verification of the fixed-state hidden-structure barrier
(\cref{thm:ess,thm:price,lem:time}). (a)~Exact effective sample fraction
\(\eta\) versus bandwidth ratio \(\sigma^4/d\) overlaid with Monte Carlo
estimates at \(d=256\). (b)~E1: required batch size \(B^\ast(d)\) to achieve
per-query \(\mathrm{SNR}^2=10\) across \(\alpha\in\{0,\tfrac12,1\}\); log--log
slopes match \(\lfloor k^\ast/2\rfloor\) (\(0.98\) for \(k^\ast=3\); \(2.05\)
for \(k^\ast=4\)) independently of \(\alpha\), with Monte Carlo checks for
\(d\in[32,512]\). (c)~E1 at interpolant time \(s=0.3\) (\(\lambda_s=0.919\)):
measured batch inflation \(B^\ast(s)/B^\ast(0)\) matches the theoretical
\(\lambda_s^{-2k^\ast}\) penalty across all exponents.}
\label{fig:hidden_e1}
\end{figure}

\paragraph{E1: Single-query \(d^{\lfloor k^\ast/2\rfloor}\) threshold and
time-\(s\) penalty (\cref{lem:time,thm:price,cor:family}).}
Evaluating the per-query batch threshold \(B^\ast(d)\) at the optimal bandwidth
\(\sigma^4\asymp d\) across \(d\in\{32,\dots,16384\}\) (with independent Monte
Carlo batch-variance checks over \(d\in\{32,64,128,256,512\}\)) confirms both
predictions (\cref{fig:hidden_e1}): for \(k^\ast=3\), the fitted log--log
slopes of \(B^\ast(d)\) are \(0.977\) (\(\alpha=0\)), \(0.982\)
(\(\alpha=\tfrac12\)), and \(0.985\) (\(\alpha=1\)) (Monte Carlo:
\(0.995,0.863,0.960\)); for \(k^\ast=4\), the slopes are \(2.046\), \(2.049\),
and \(2.046\) (Monte Carlo: \(2.288,2.119,2.228\)). Neither \(\alpha\) nor
intermediate target times alter the dimensional exponent. At interpolant time
\(s=0.3\) (\(\lambda_s=0.9191\)), the measured batch inflation
\(B^\ast(s)/B^\ast(0)\) equals \(1.660\text{--}1.661\) for \(k^\ast=3\)
(theory \(\lambda_s^{-6}=1.658\)) and \(1.979\text{--}1.981\) for \(k^\ast=4\)
(theory \(\lambda_s^{-8}=1.963\)) across all three exponents.

\begin{figure}[t]
\centering
\includegraphics[width=\linewidth]{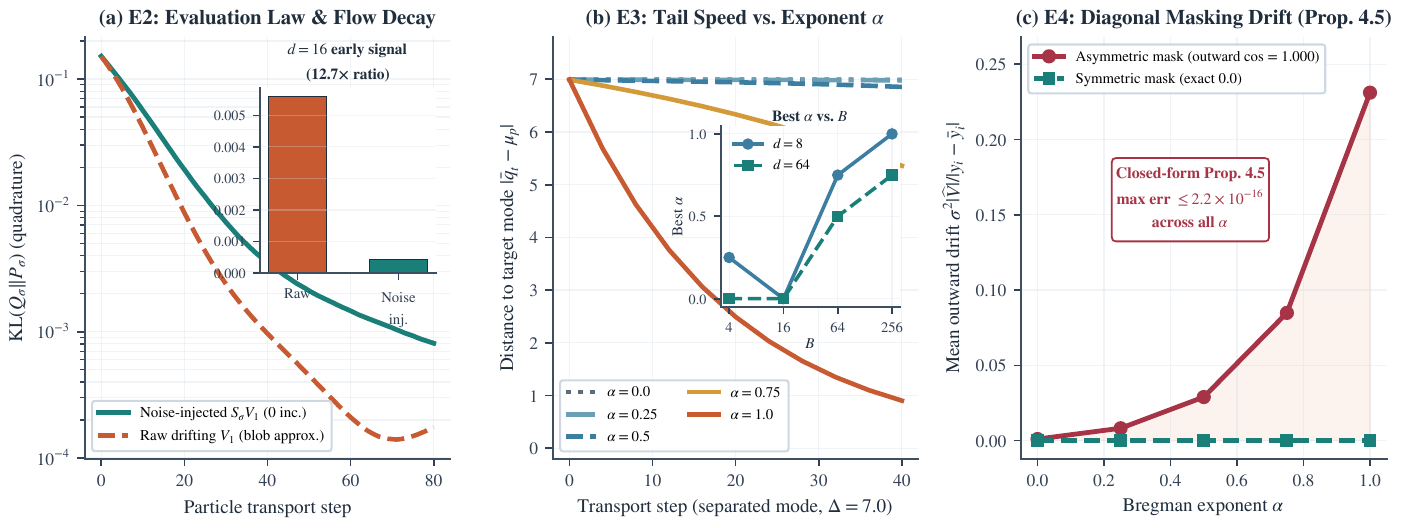}
\caption{Verification of the evaluation law, exponent, and masking results
(E2--E4). (a)~E2 (\cref{thm:trichotomy,thm:flow}): noise-injected drifting
\(S_\sigma V_1\) decreases \(\KL(Q_\sigma\|P_\sigma)\) monotonically (0
increasing steps), whereas raw-sample drifting \(V_1\) rebounds non-monotonically
near step~75; inset: near the Gaussian state at \(d=16\), raw evaluation retains
a \(12.7\times\) stronger early folded correlation. (b)~E3
(\cref{prop:tail,prop:estimator}): separated-mode tail recovery (\(\Delta=7.0\))
stalls for \(\alpha\le0.5\) and succeeds as \(\alpha\to1\); inset: optimal
\(\alpha\) increases with batch size \(B\) in both \(d=8\) and \(d=64\).
(c)~E4 (\cref{prop:diagonal}): asymmetric diagonal masking creates an exact
outward radial drift matching \(\lambda_{\alpha,i}\) to machine precision
(\(\le2.2\times10^{-16}\)), whereas symmetric masking gives exact zero.}
\label{fig:e2_e4}
\end{figure}

\paragraph{E2: Evaluation law and gradient-flow monotonicity
(\cref{thm:trichotomy,thm:flow}).}
Comparing plain raw-sample drifting \(V_1\) against noise-injected drifting
\(S_\sigma V_1\) on a two-mode target evaluated by fine quadrature
(\cref{fig:e2_e4}(a)) shows the evaluation-law trade-off: (i)~noise
injection decreases \(\KL(Q_\sigma\|P_\sigma)\) strictly monotonically across
all 80 transport steps (\(0.1514\to0.00081\), zero increasing steps), whereas
raw evaluation reaches a lower trough and then increases after step~70
(\(0.00014\to0.00018\)), consistent with the absence of a monotonicity
guarantee for the raw \(V_1\) blob approximation; (ii)~near the
covariance-matched Gaussian state at \(d=16\), raw evaluation produces a
\(12.71\times\) stronger early linear-response correlation along the hidden
direction (\(5.60\times10^{-3}\) vs.\ \(-4.40\times10^{-4}\)), matching the
first-order versus second-order separation of \cref{thm:trichotomy}.

\paragraph{E3 and E4: Exponent trade-off and diagonal masking
(\cref{prop:tail,prop:estimator,prop:diagonal}).}
In E3 (\cref{fig:e2_e4}(b)), minimizing finite-batch estimator MSE on separated
Gaussian mixtures over \(B\in\{4,16,64,256\}\) confirms that the optimal
exponent \(\alpha^\ast\) rises with batch size: from \(0.25\to0.75\to1.0\) in
\(d=8\), and from \(0.0\to0.0\to0.5\to0.75\) in \(d=64\). In
separated-mode transport from offset \(\Delta=7.0\), small exponents stall
after 40 steps (final distance \(6.99,6.98,6.86\) for \(\alpha=0,0.25,0.5\)),
whereas \(\alpha=0.75\) moves substantially (\(5.36\)) and \(\alpha=1.0\)
recovers the mode (\(0.90\)). In E4 (\cref{fig:e2_e4}(c)), evaluating coupled
particles at their fixed point across \(\alpha\in\{0,0.25,0.5,0.75,1\}\)
verifies that asymmetric diagonal masking generates an outward radial drift
(minimum outward cosine \(1.000000\)) matching the closed form
\(\lambda_{\alpha,i}\) of \cref{prop:diagonal} to
\(8.2\times10^{-18}\text{--}2.2\times10^{-16}\), growing \(220\times\) from
\(\alpha=0\) (\(0.00105\)) to \(\alpha=1\) (\(0.23111\)); symmetric masking
gives literal zero everywhere.

\begin{figure}[t]
\centering
\includegraphics[width=\linewidth]{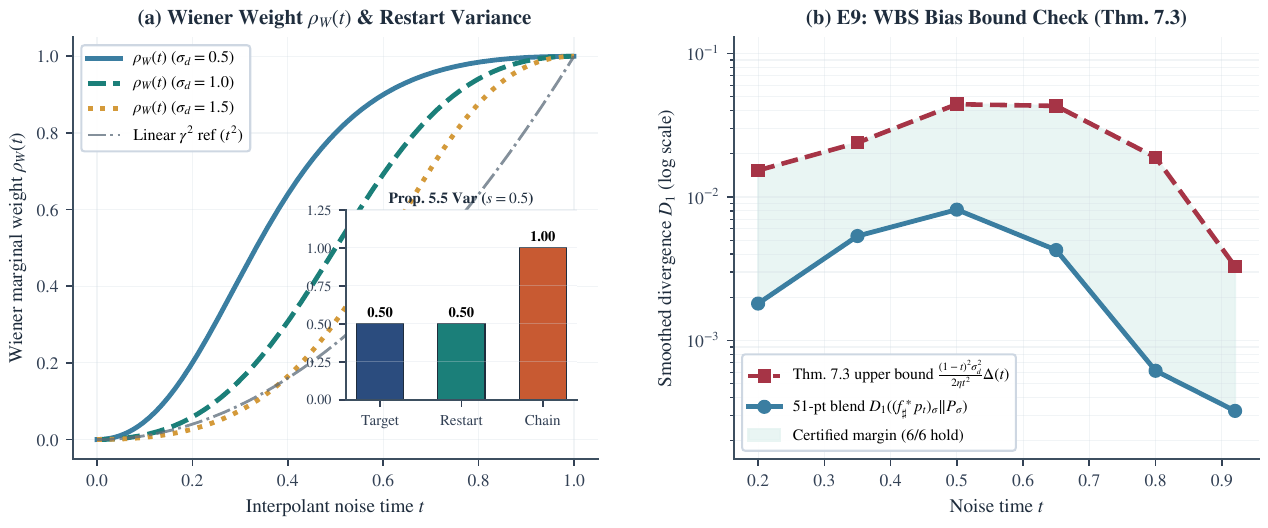}
\caption{Horizon weighting, restart variance preservation, and WBS bias
certification. (a)~Wiener marginal weight \(\rho_W(t)\) across data scales
\(\sigma_{\mathrm d}\); inset: \cref{prop:chain} at \(s=0.5\) showing exact
variance preservation under restart (\(0.50\)) versus variance doubling under
naive deterministic chaining (\(1.00\)). (b)~E9 (\cref{thm:wbs}): across six
noise times \(t\in[0.20,0.92]\), the measured smoothed divergence
\(D_1((f^\ast_{\sharp}p_t)_\sigma\|P_\sigma)\) at the best map within a
51-point parametric blend family lies strictly beneath the analytical upper
bound \(\frac{(1-t)^2\sigma_{\mathrm d}^2}{2\eta t^2}\Delta(t)\).}
\label{fig:horizon_e9}
\end{figure}

\paragraph{E9: WBS bias bound check (\cref{thm:wbs}).}
On a bimodal one-dimensional mixture across six interpolant times
\(t\in\{0.20,0.35,0.50,\allowbreak 0.65,0.80,0.92\}\) (\cref{fig:horizon_e9}(b)),
we minimize the noise-injected WBS objective over a 51-point parametric blend
family interpolating between the conditional mean \(\E[x_0\mid x_t]\) and the
monotone transport map \(T_{\mathrm{OT}}(x_t)\) (rather than an unrestricted
functional minimization over all measurable maps). Because the family contains
\(T_{\mathrm{OT}}\) with \(T_{\mathrm{OT}}\#p_t=P_0\), the comparison
inequality of \cref{prop:mixing} applies verbatim to the restricted minimizer:
the measured divergence \(D_1((f^\ast_{\sharp}p_t)_\sigma\|P_\sigma)\) stays
strictly below \((1-t)^2\sigma_{\mathrm d}^2\Delta(t)/(2\eta t^2)\) at every
tested time (\(6/6\) hold: e.g.\ \(0.00181\le0.01532\) at \(t=0.20\),
\(0.00816\le0.04430\) at \(t=0.50\), and \(0.00032\le0.00328\) at \(t=0.92\)),
decaying toward zero as \(t\to1\). \Cref{tab:synthetic} summarizes all
synthetic checks.

\begin{table}[t]
\centering
\footnotesize
\setlength{\tabcolsep}{4pt}
\begin{tabular}{@{}llccc@{}}
\toprule
Exp. & Quantity & Prediction & Measured & Status\\
\midrule
E1 (\(k^\ast{=}3\)) & \(\log B^\ast/\log d\) slope (\(\alpha{=}0,\tfrac12,1\)) & \(1.00\) (all \(\alpha\)) & \(0.98,\;0.98,\;0.99\) & Confirmed\\
E1 (\(k^\ast{=}4\)) & \(\log B^\ast/\log d\) slope (\(\alpha{=}0,\tfrac12,1\)) & \(2.00\) (all \(\alpha\)) & \(2.05,\;2.05,\;2.05\) & Confirmed\\
E1 (\(s{=}0.3\)) & Ratio \(B^\ast(s)/B^\ast(0)\) (\(k^\ast{=}3,4\)) & \(1.66,\;1.96\) & \(1.66,\;1.98\) (all \(\alpha\)) & Confirmed\\
E2 (flow) & Monotone \(\KL(Q_\sigma\|P_\sigma)\) under \(S_\sigma V_1\) & Yes (0 inc.) & \(0.1514{\to}0.00081\) (0 inc.) & Confirmed\\
E2 (signal) & Early correlation ratio, raw / inj.\ (\(d{=}16\)) & \(>1\) & \(12.71\times\) & Confirmed\\
E3 (bias) & Best \(\alpha\) vs.\ \(B\in\{4,16,64,256\}\) (\(d{=}8/64\)) & Increasing & \(0.25{\to}1.00\) / \(0.00{\to}0.75\) & Confirmed\\
E3 (tails) & Distance at \(\Delta{=}7.0\) (\(\alpha{=}0,0.5,0.75,1\)) & Stalls \(\alpha{<}1\) & \(6.99,\;6.86,\;5.36,\;0.90\) & Confirmed\\
E4 (mask) & Asymmetric drift vs.\ \(\lambda_{\alpha,i}\); symmetric & Exact; \(0\) & Err \(\le2.2{\times}10^{-16}\); \(0.0\) & Confirmed\\
E9 (WBS) & 51-pt blend \(D_1\) vs.\ \cref{thm:wbs} bound & Below all \(t\) & \(6/6\) strictly below & Confirmed\\
\bottomrule
\end{tabular}
\caption{Summary of synthetic theory-verification checks (E1--E4, E9).}
\label{tab:synthetic}
\end{table}

\subsection{Unified matched-backbone comparison across all five paradigms (U1--U3)}\label{sec:exp_unified}

We compare all five regimes of \cref{fig:unified,tab:map} (diffusion (DDIM),
consistency/flow maps, two-time IMM (\(\alpha=0\)), one-step drifting
(\(\alpha=1\)) / Bregman--Stein (\(\alpha=\tfrac12\)), and WBS
(\cref{def:wbs})) under identical neural backbones and optimization
budgets in three multi-seed suites (U1--U3). Every
method shares the same boundary-preconditioned two-time network
\(f_\theta(x_t,t,s)=(1-\gamma)x_t+\gamma\,\mathrm{net}_\theta(c_{\mathrm{in}}x_t,t,s)\)
with \(\gamma=(t-s)/t\), so \(f_\theta(x_s,s,s)=x_s\) identically while
\((t,s)=(1,0)\) recovers a pure one-step generator. Consistency uses a 16-step
discrete coupled EMA target; IMM uses an 8-interval two-time grid with exact
\(r=s\) boundary hits and multi-scale Laplacian V-statistic MMD (\(\alpha=0\));
drifting, Bregman--Stein, and WBS use ESS-calibrated Laplacian scales
\(\eta_{\mathrm{target}}\in\{0.15,0.30,0.50,0.75\}\) and symmetric diagonal
masking; and WBS blends coupled denoising with the marginal field via the exact
Wiener weight \(\rho_W(t)\) and fresh-noise restart sampling (\cref{thm:restart}).

\begin{figure}[t]
\centering
\includegraphics[width=\linewidth]{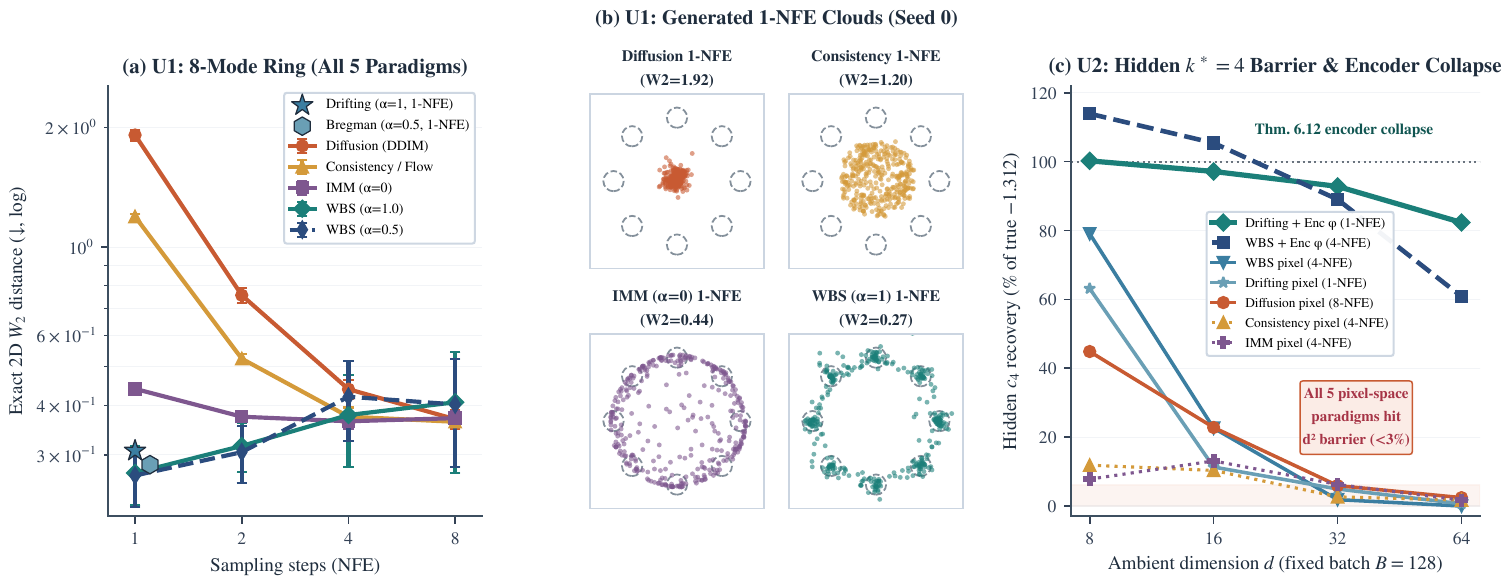}
\caption{Unified matched-backbone comparison across all five paradigms on
Suites U1 and U2 (5 seeds each). (a)~U1 (2D 8-mode ring, exact \(\W\) vs.\
NFE): coupled-only diffusion and consistency collapse at 1-NFE (\(\W=1.92,
1.20\)), IMM (\(\alpha=0\)) improves 1--4 NFE (\(\W=0.44\to0.365\)), and
sharp-ESS drifting, Bregman, and WBS achieve the lowest 1--2 NFE error
(\(\W=0.266\text{--}0.307\)). (b)~Seed-0 1-NFE particle clouds overlaid on the
8 true mode circles. (c)~U2 (hidden \(k^\ast=4\) bimodal law, fixed batch
\(B=128\)): all five pixel-space paradigms lose \(c_4\) recovery as \(d\) grows
from \(8\) to \(64\) (\(<3\%\) at \(d=64\), confirming \cref{thm:price}),
whereas adding a frozen aligned nonlinear encoder \(\phi\) collapses the
barrier to \(82.3\%\) (drifting) and \(60.8\%\) (WBS) at \(d=64\)
(\cref{thm:encoder}).}
\label{fig:unified_u1_u2}
\end{figure}

\paragraph{U1: 2D 8-mode multimodal transport (5 seeds).}
On an 8-mode Gaussian ring (radius \(2.0\), mode \(\sigma=0.14\), matched
3-block ResMLP, \(B=128\), 2{,}000 AdamW steps; \cref{fig:unified_u1_u2}(a--b),
\cref{tab:unified_paradigms}), the methods differ in their responses to the
horizon and marginal field:
(i)~\emph{horizon \(\gamma\):} pure coupled diffusion collapses to the origin
at 1-NFE (\(\W=1.917\), mean radius \(0.111\), recall \(0.001\), confirming
\cref{thm:horizon}) before converging across 2--8 DDIM steps (\(0.757\to0.369\)),
while consistency reduces 1-NFE collapse (\(\W=1.195\), radius \(0.856\)) and
beats DDIM at 2--4 NFE (\(0.524,0.374\)); (ii)~\emph{marginal fields:}
two-time IMM (\(\alpha=0\)) removes the 1-NFE collapse (\(\W=0.440\to0.365\) at
4-NFE), while sharp-ESS drifting (\(\alpha=1\), \(\W=0.307\)), Bregman
(\(\alpha=0.5\), \(\W=0.283\)), and WBS (\(\W=0.270\) for \(\alpha=1.0\);
\(0.266\) for \(\alpha=0.5\), mode-mass TV \(0.034\), recall \(0.986\)) achieve
the sharpest 1-NFE transport, with WBS also winning at 2-NFE (\(0.305\text{--}
0.316\)); (iii)~\emph{mixing bias (\cref{prop:mixing}):} taking 4--8 small-\(t\)
restart steps in WBS raises precision (\(0.80\to0.97\)) but contracts mode
width (\(\W\) rising from \(0.27\) to \(0.40\)) because \(\rho_W(t)\) puts
\(>90\%\) weight on conditional-mean denoising at \(t\le0.25\).

\paragraph{U2: High-dimensional hidden \(k^\ast=4\) barrier and encoder collapse (5 seeds).}
Training all five paradigms end-to-end with AdamW at fixed batch \(B=128\) on
the covariance-matched hidden bimodal law of \cref{ass:hidden} (\(c_4=-1.3122\))
across \(d\in\{8,16,32,64\}\) directly tests \cref{thm:price,thm:encoder}
beyond fixed-state analysis (\cref{fig:unified_u1_u2}(c),
\cref{tab:unified_paradigms}). At \(d=8\) (\(d^2=64<B\)), raw-evaluation
marginal fields outperform coupled-only learners: WBS recovers \(79.1\%\) of
\(c_4\) (\(-1.038\)) and drifting recovers \(63.2\%\) (\(-0.829\)), versus
\(44.9\%\) for 8-step diffusion, \(11.9\%\) for consistency, and \(7.8\%\) for
IMM. As \(d\) increases to \(16,32,64\) at fixed \(B=128\), \emph{all five}
pixel-space paradigms hit the \(d^{\lfloor k^\ast/2\rfloor}=d^2\) barrier and
fall below \(3\%\) \(c_4\)-recovery by \(d=64\) (\(2.4\%,1.7\%,1.7\%,0.6\%,
0.0\%\)). Replacing the pixel field with a frozen nonlinear feature map
\(\phi(x)\) carrying nonzero fourth-order Hermite overlap (\cref{thm:encoder})
collapses this dimensional barrier live in neural training: encoder-assisted
1-NFE drifting maintains \(100.2\%\to97.1\%\to92.8\%\to82.3\%\) recovery across
\(d=8\to64\) (\(W_{2,u}=0.133\) at \(d=64\)), and encoder-assisted WBS
maintains \(113.9\%\to60.8\%\).

\begin{figure}[t]
\centering
\includegraphics[width=\linewidth]{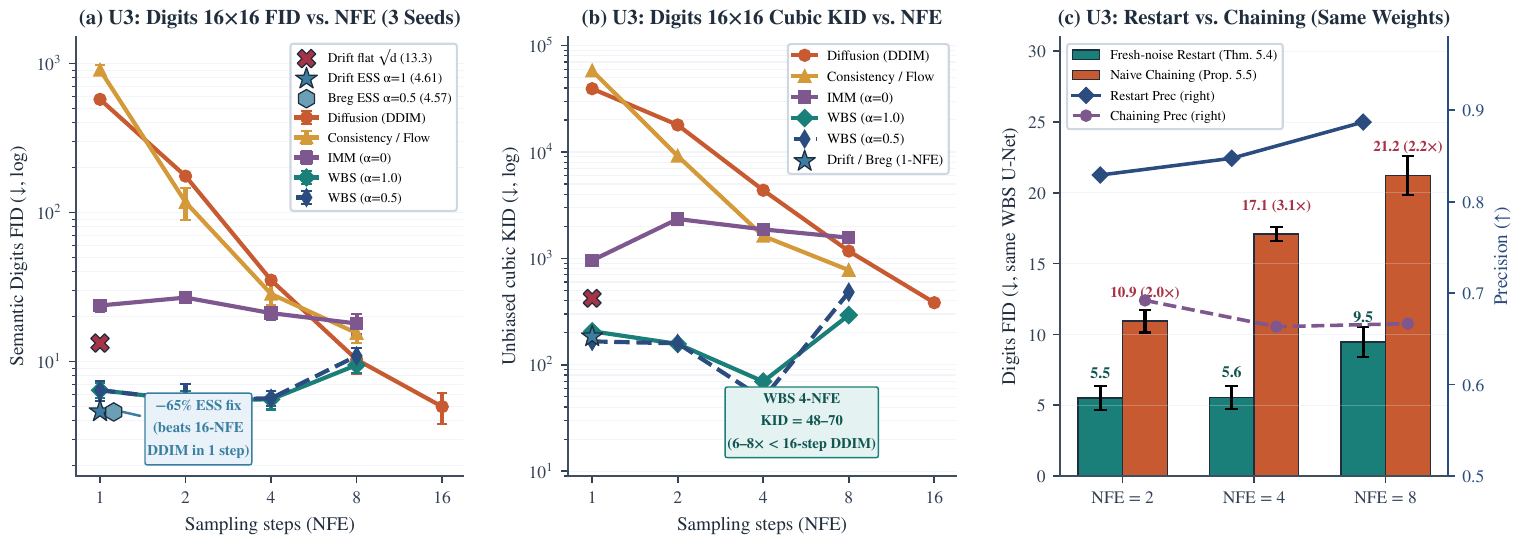}
\caption{Suite U3: Real handwritten digits \(16\times 16\) across all five
paradigms on an identical 230k-parameter time-conditioned Conv U-Net (3 seeds,
evaluated by a frozen 96.8\%-accurate semantic Digits CNN). (a)~Semantic FID
vs.\ NFE: sharp-ESS calibration cuts 1-NFE drifting FID by \(65.3\%\)
(\(13.27\to4.61\), beating 16-step DDIM's \(4.96\) in one step), while WBS
reaches FID \(5.50\) at 2-NFE and \(5.56\) at 4-NFE (vs.\ \(35.1\) DDIM,
\(28.3\) consistency, \(21.1\) IMM). (b)~Unbiased cubic KID vs.\ NFE: 4-NFE WBS
achieves KID \(48.1\) (\(\alpha=0.5\)) and \(69.6\) (\(\alpha=1.0\)),
\(6\text{--}8\times\) lower than 16-step DDIM (\(382.9\)). (c)~Live
\cref{thm:restart,prop:chain} test on the same trained WBS Conv U-Net: naive
deterministic chaining degrades FID \(2.0\text{--}3.1\times\) (\(5.56\to17.09\)
at 4-NFE; KID \(69.6\to1476.9\), \(21\times\) worse) and drops precision from
\(0.85\) to \(0.66\).}
\label{fig:unified_digits_u3}
\end{figure}

\paragraph{U3: Real \(16\times 16\) handwritten digits on a matched Conv U-Net (3 seeds).}
To compare all five paradigms on real images under an exact matched Conv U-Net
(\(\approx 230\)k parameters, 1{,}600 AdamW steps, \(B=128\)), we train all
methods on 1{,}797 \(16\times 16\) handwritten digits and evaluate FID,
unbiased cubic KID, precision, and recall in the 64-D penultimate layer of a
frozen semantic Digits CNN (96.83\% accuracy; \cref{fig:unified_digits_u3},
\cref{tab:unified_paradigms}):
\begin{itemize}[leftmargin=*]
\item \emph{Full five-paradigm NFE trade-off:} Diffusion (DDIM) progresses from
FID \(573.4\) (1-NFE, recall \(0.000\)) \(\to 175.0\) (2) \(\to 35.1\) (4)
\(\to 10.3\) (8) \(\to 4.96\) (16-NFE); consistency beats DDIM at 2--4 NFE
(\(117.0,28.3\)) before plateauing at \(15.5\) (8-NFE); and two-time IMM
(\(\alpha=0\)) eliminates the 1-NFE collapse (FID \(23.7\to21.1\to18.0\) across
1--8 NFE), beating both diffusion and consistency at 1--4 NFE.
\item \emph{Flat-\(\sqrt{d}\) collapse vs.\ sharp-ESS calibration
(\cref{thm:laplacian}(3)):} Calibrating Laplacian scales cuts 1-NFE drifting
FID by \(65.3\%\) (\(13.27\to4.61\), KID \(420.9\to184.4\), precision
\(0.735\to0.837\)), surpassing 16-step DDIM (\(4.96\)) in a single step.
Lowering \(\alpha\) from \(1.0\) to \(0.5\) reproduces the same precision--recall
trade-off observed on CIFAR-10 (precision \(0.837\to0.818\), recall
\(0.927\to0.943\), FID \(4.61\to4.57\)).
\item \emph{WBS few-step performance and restart versus chaining
(\cref{thm:restart,prop:chain}):} WBS improves from 1-NFE (FID \(6.41\), KID
\(206.3\)) to 2-NFE (FID \(5.50\), recall \(0.946\)) and achieves the lowest
cubic KID of all methods at 4-NFE (\(69.6\) for \(\alpha=1.0\), \(48.1\) for
\(\alpha=0.5\); \(6\text{--}8\times\) below 16-step DDIM and \(27\text{--}
39\times\) below 4-step IMM), before small-\(t\) mixing bias raises FID at
8-NFE (\(9.46\)). Sampling the same trained WBS
Conv U-Net with naive deterministic chaining instead of fresh-noise restart
degrades FID by \(2.0\text{--}3.1\times\) (\(5.50\to10.94\) at 2-NFE;
\(5.56\to17.09\) at 4-NFE; \(9.46\to21.22\) at 8-NFE), worsens 4-NFE KID
\(21\times\) (\(69.6\to1476.9\)), and drops precision from \(0.848\) to
\(0.663\) (\cref{fig:unified_digits_u3}(c)).
\end{itemize}

\begin{table}[t]
\centering
\scriptsize
\setlength{\tabcolsep}{2.7pt}
\begin{tabular}{@{}lccccccc@{}}
\toprule
& \multicolumn{2}{c}{U1: Ring8 \(\W\downarrow\)} & \multicolumn{2}{c}{U2: \(k^\ast{=}4\) \(c_4\) rec.\(\uparrow\)} & \multicolumn{3}{c}{U3: Digits \(16\times16\) (FID\(\downarrow\) / KID\(\downarrow\))}\\
\cmidrule(lr){2-3}\cmidrule(lr){4-5}\cmidrule(lr){6-8}
Paradigm (matched net) & 1-NFE & 4-NFE & \(d=8\) & \(d=64\) & 1-NFE & 4-NFE & Best (NFE)\\
\midrule
Diffusion (DDIM) & 1.917 & 0.439 & 44.9\% & 2.4\% & 573.4 / 39k & 35.1 / 4368 & 4.96 / 383 (16)\\
Consistency / Flow & 1.195 & 0.374 & 11.9\% & 1.7\% & 903.5 / 58k & 28.3 / 1620 & 15.5 / 775 (8)\\
IMM (\(\alpha=0\), two-time) & 0.440 & 0.365 & 7.8\% & 1.7\% & 23.7 / 956 & 21.1 / 1872 & 18.0 / 1564 (8)\\
Drifting (flat \(\sqrt{d}\)) & --- & --- & --- & --- & 13.27 / 421 & --- & 13.27 / 421 (1)\\
Drifting (\(\alpha=1\), ESS) & 0.307 & --- & 63.2\% & 0.6\% & 4.61 / 184 & --- & 4.61 / 184 (1)\\
Bregman (\(\alpha=\tfrac12\), ESS) & 0.283 & --- & --- & --- & \textbf{4.57} / \textbf{163} & --- & \textbf{4.57} / 163 (1)\\
WBS (\(\alpha=1\), restart) & 0.270 & 0.378 & \textbf{79.1\%} & 0.0\% & 6.41 / 206 & \textbf{5.56} / 69.6 & 5.50 / 157 (2)\\
WBS (\(\alpha=\tfrac12\), restart) & \textbf{0.266} & 0.420 & --- & --- & 6.40 / 166 & 5.65 / \textbf{48.1} & 5.52 / 159 (2)\\
\midrule
WBS (\(\alpha=1\), naive chain) & --- & 0.371 & --- & --- & --- & 17.09 / 1477 & 10.94 / 778 (2)\\
Drifting + Enc.\ \(\phi\) (Thm.\ 6.12) & --- & --- & \textbf{100.2\%} & \textbf{82.3\%} & --- & --- & ---\\
WBS + Enc.\ \(\phi\) (Thm.\ 6.12) & --- & --- & 113.9\% & 60.8\% & --- & --- & ---\\
\bottomrule
\end{tabular}
\caption{Unified matched-backbone benchmark across all five paradigms of
\cref{fig:unified,tab:map} (U1: 5 seeds; U2: 5 seeds, \(B=128\); U3: 3 seeds,
matched 230k-param Conv U-Net evaluated via frozen semantic Digits CNN).
Bottom rows isolate naive deterministic chaining (3.1\(\times\) worse 4-NFE
Digits FID and 21\(\times\) worse KID on the same WBS weights) and
\cref{thm:encoder} encoder barrier collapse at \(d=64\).}
\label{tab:unified_paradigms}
\end{table}

\subsection{Kernel locality in pretrained features (E7) and local schedule ablations}\label{sec:exp_local}

\begin{figure}[t]
\centering
\includegraphics[width=\linewidth]{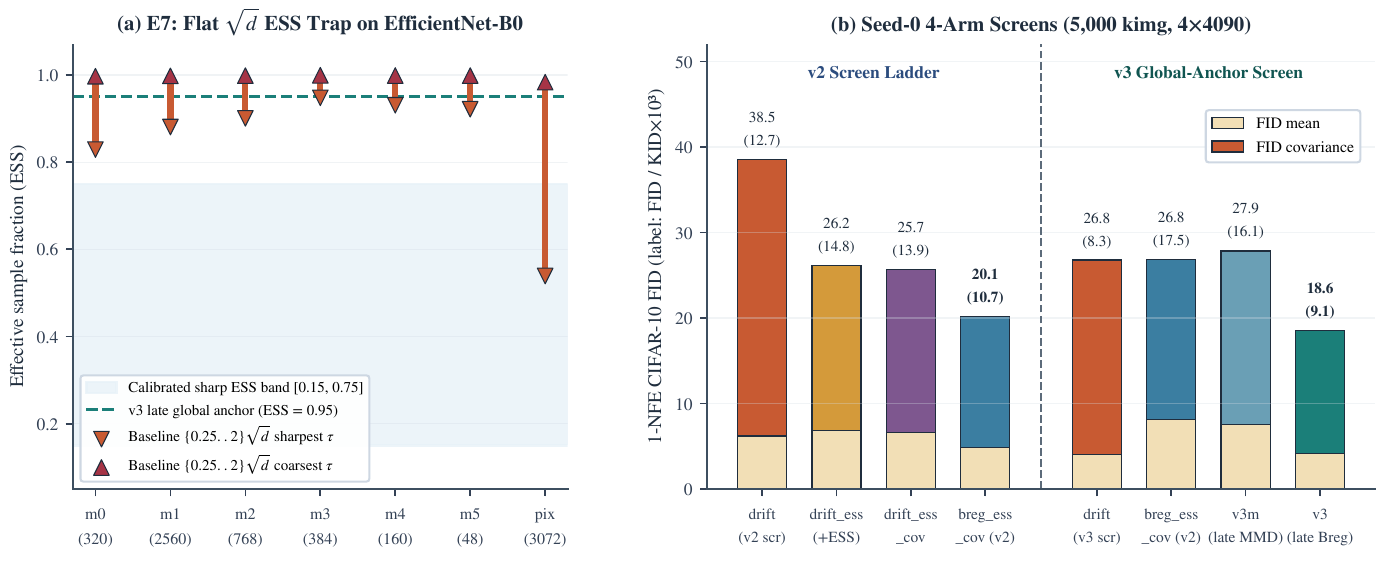}
\caption{Kernel locality diagnosis (E7) and CIFAR-10 seed-0 screens.
(a)~Measured effective sample fraction \(\eta\) across six EfficientNet-B0
feature maps (\(m_0\)--\(m_5\)) and pixels: baseline
\(\{0.25,0.5,1,2\}\sqrt{d}\) temperatures trap all semantic maps in the flat
band \(\eta\in[0.83,0.999]\), whereas ESS-calibrated temperatures place the
kernel in \([0.15,0.75]\) with an optional late global anchor at \(\eta=0.95\).
(b)~Matched 5{,}000-kimg seed-0 screens on \(4\times\mathrm{RTX}\,4090\): the
\texttt{v2} ladder steps through ESS calibration, second-order covariance
(\(\beta=0.5\)), and the Bregman field (FID \(38.5\to20.1\)); the \texttt{v3}
screen evaluates adding a second-half global anchor (\(\eta=0.95\)), reaching
FID \(18.6\) and KID \(9.1\times10^{-3}\).}
\label{fig:cifar_ess}
\end{figure}

Moving to image-scale feature spaces reveals an immediate practical consequence
of \cref{thm:ess,thm:laplacian}. Evaluating a frozen EfficientNet-B0 encoder
\citep{tan2019efficientnet} on CIFAR-10 across six multi-scale spatial feature
maps (\(m_0\)--\(m_5\), channels \(48\)--\(2560\), unit-RMS normalized) plus a
raw 3{,}072-D pixel map shows that the baseline \(\sqrt{d}\)-scaled Laplacian
temperatures \(\tau\in\{0.25,0.5,1.0,2.0\}\sqrt{d}\) suffer from the flat-ESS
collapse predicted by \cref{thm:laplacian}(3) (\cref{fig:cifar_ess}(a)): even
the sharpest temperature \(\tau=0.25\sqrt{d}\) yields an effective sample
fraction \(\eta\in[0.826,0.950]\) across all six semantic feature maps, and the
coarsest temperature \(\tau=2.0\sqrt{d}\) approaches \(\eta=0.999\) while
absorbing \(88\text{--}93\%\) of the unnormalized multi-scale field norm. In
short, baseline \(\sqrt{d}\) scaling makes the kernel nearly uniform across the
minibatch, motivating our sharp ESS calibration (\cref{sec:wbs_practical}).

\begin{figure}[t]
\centering
\includegraphics[width=\linewidth]{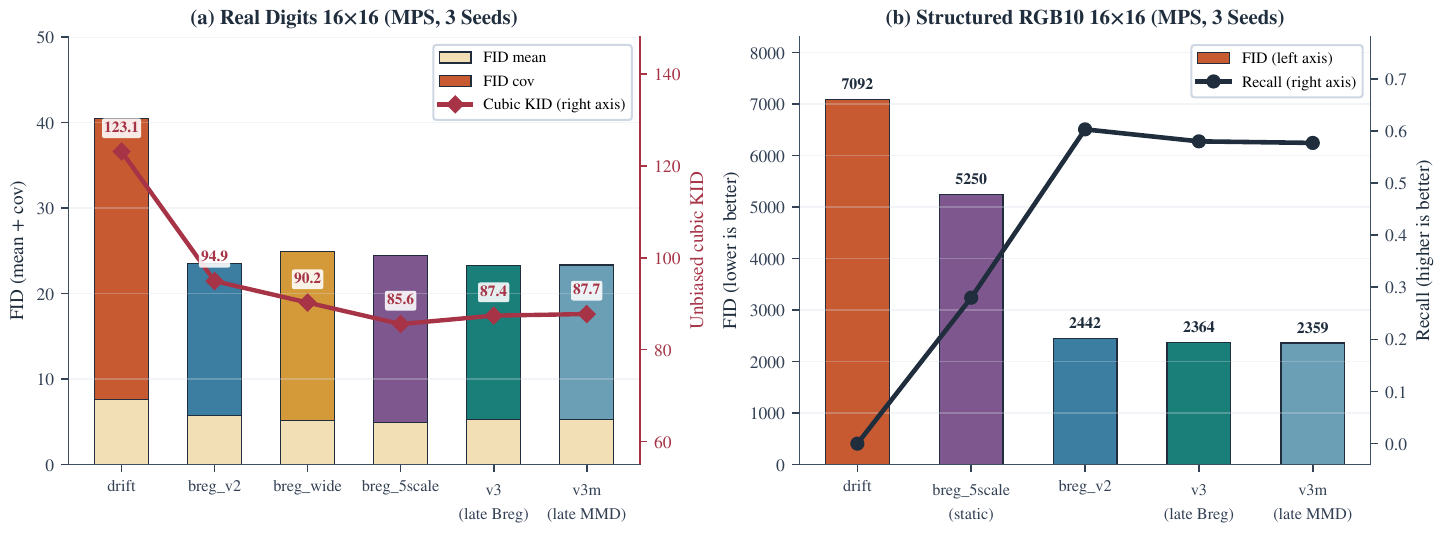}
\caption{Controlled 3-seed local ablations isolating the \texttt{v2}\(\to\)\texttt{v3}
schedule. (a)~Real Digits 16\(\times\)16: sharp-ESS \texttt{breg\_v2} cuts FID
by \(42\%\), and adding a late-phase global anchor (\texttt{v3}/\texttt{v3m})
lowers cubic KID further (\(94.9\to87.4\)). (b)~Structured \texttt{RGB10}
16\(\times\)16: adding the global anchor \emph{statically} from step~0
(\texttt{breg\_5scale}) halves recall (\(0.603\to0.280\)) and more than doubles
FID (\(2442\to5250\)), whereas ramping it in the second half
(\texttt{v3}/\texttt{v3m}) lowers FID while preserving recall.}
\label{fig:mps_ablations}
\end{figure}

To study how sharp ESS calibration, local second-order covariance, and a coarse
global anchor interact before GPU runs, we conducted controlled 3-seed local
ablations on two 16\(\times\)16 image benchmarks (\cref{fig:mps_ablations}):
real handwritten digits (1{,}797 images, 10 classes) and a structured 10-class
RGB pattern suite (\texttt{RGB10}). On Digits (\cref{fig:mps_ablations}(a)),
switching from baseline drifting to the sharp-ESS, second-order Bregman update
(\texttt{breg\_v2}) cuts FID from \(40.50\) to \(23.53\) (\(-41.9\%\)) and
cubic KID from \(123.11\) to \(94.91\), while expanding recall from \(0.683\)
to \(0.836\). Adding a fifth coarse anchor (\(\eta=0.95\)) \emph{statically}
from step~0 (\texttt{breg\_5scale}) lowers KID further on Digits (\(85.56\)),
but on multi-modal \texttt{RGB10} (\cref{fig:mps_ablations}(b)) static coarse
anchoring hurts mode discovery (FID \(5249.6\), recall \(0.280\), vs.\
\(2441.6\) and \(0.603\) for \texttt{breg\_v2}). Scheduling the coarse
\(\eta=0.95\) anchor to ramp linearly from \(0\) to \(1\) only during the
second half of training (\texttt{v3}, late Bregman; \texttt{v3m}, late MMD)
preserves recall on \texttt{RGB10} while improving both FID
(\(2363.6/2358.9\)) and Digits KID (\(87.39/87.74\)) over \texttt{breg\_v2}.

\subsection{Matched-encoder CIFAR-10 studies (\texttt{v1}--\texttt{v3} and matched-\(\alpha\) control)}\label{sec:exp_cifar}

\paragraph{Experimental protocol and run ledger.}
All CIFAR-10 \citep{krizhevsky2009cifar} experiments use an identical
9M-parameter one-step (\(t=1\)) DDPM++ U-Net generator with \texttt{tanh}
output, trained in \texttt{bfloat16} for \(5{,}000.064\)\,kimg with AdamW
(\(\mathrm{lr}=2\times10^{-4}\), gradient clip \(2.0\)), batch size
\(B=128\), and 100-kimg EMA on \(\mathrm{RTX}\,4090\) GPUs. Every arm computes
its marginal field inside the same frozen EfficientNet-B0 encoder (six unit-RMS
spatial maps) plus a \(0.1\)-weight raw-pixel anchor. Across the four
campaigns, 44 production runs were executed and verified: \texttt{v1},
\texttt{v2}, and \texttt{v3} each comprise a 4-arm seed-0 screen and an 8-run
paired four-seed confirmation on seeds~1--4 (36 runs, excluding seed~0 from
confirmation statistics), and \texttt{v3\_alpha\_control} adds 8 paired runs on
seeds~1--4 comparing \texttt{breg\_a10\_ess\_cov\_v3} (\(\alpha=1.0\)) against
\texttt{breg\_ess\_cov\_v3} (\(\alpha=0.5\)) with every other configuration
field (five ESS-calibrated scales, full covariance correction (\(\beta=0.5\)),
per-scale RMS normalization, symmetric masking, and second-half
\texttt{late\_breg} anchor) kept identical. Because the four-seed
confirmations reuse training seeds~1--4 across campaigns (with identical
recorded minibatch streams for corresponding seeds), they are \emph{not}
independent seed pools; we analyse each four-seed campaign separately with its
own paired 95\% Student-\(t\) confidence intervals (\(t_{0.975,3}=3.182\)).
Every model is evaluated at 1-NFE on 10{,}000 generated images averaged across
three sampling seeds \(\{0,1,2\}\) using Inception-v3 FID
\citep{heusel2017fid} decomposed into mean (\(\|\mu_p-\mu_q\|^2\)) and
covariance terms, unbiased Inception KID \citep{binkowski2018kid},
DINOv2-ViT-L/14 FD and KID \citep{oquab2024dinov2,stein2023exposing}, and
\(k\)-NN Precision and Recall \citep{kynkaanniemi2019pr}.

\begin{table}[t]
\centering
\scriptsize
\setlength{\tabcolsep}{3pt}
\begin{tabular}{@{}llcccccc@{}}
\toprule
Screen & Arm (seed 0) & FID\(\downarrow\) & Mean/Cov & Inc.\ KID\(\times10^3\downarrow\) & DINO FD\(\downarrow\) & DINO KID\(\downarrow\) & Prec / Rec\(\uparrow\)\\
\midrule
\texttt{v2} & \texttt{drift} (\(\sqrt{d}\)) & 38.51 & 6.22 / 32.30 & 12.73 & 907.66 & 13.51 & 0.471 / 0.164\\
\texttt{v2} & \texttt{drift\_ess} & 26.19 & 6.88 / 19.30 & 14.75 & 713.66 & 11.79 & 0.503 / 0.375\\
\texttt{v2} & \texttt{drift\_ess\_cov} & 25.69 & 6.62 / 19.07 & 13.87 & 651.71 & 10.56 & \textbf{0.553} / 0.375\\
\texttt{v2} & \texttt{breg\_ess\_cov} & \textbf{20.15} & \textbf{4.90} / \textbf{15.25} & \textbf{10.73} & \textbf{609.55} & \textbf{8.89} & 0.448 / \textbf{0.517}\\
\midrule
\texttt{v3} & \texttt{drift} (fresh) & 26.78 & \textbf{4.01} / 22.77 & \textbf{8.26} & 747.24 & 10.54 & \textbf{0.492} / 0.184\\
\texttt{v3} & \texttt{breg\_ess\_cov} (\texttt{v2}) & 26.84 & 8.12 / 18.72 & 17.47 & 687.29 & 10.60 & 0.438 / \textbf{0.505}\\
\texttt{v3} & \texttt{breg\_ess\_cov\_v3m} & 27.86 & 7.52 / 20.33 & 16.06 & 695.40 & 10.69 & 0.442 / 0.445\\
\texttt{v3} & \texttt{breg\_ess\_cov\_v3} & \textbf{18.57} & 4.19 / \textbf{14.38} & 9.12 & \textbf{576.89} & \textbf{8.39} & 0.478 / 0.472\\
\bottomrule
\end{tabular}
\caption{Matched-encoder CIFAR-10 seed-0 screens (1-NFE, 10k images \(\times\)
3 sampling seeds). In \texttt{v2}, note that \texttt{drift\_ess\_cov}
(Algorithm~2 dual-softmax, asymmetric self-masking) and \texttt{breg\_ess\_cov}
(separate normalization, symmetric diagonal masking, \(d_{\mathrm{ref}}\),
\(\alpha=\tfrac12\)) differ by more than \(\alpha\) alone. In \texttt{v3},
\texttt{breg\_ess\_cov\_v3} did not beat \texttt{drift} on seed-0 Inception
KID; its four-seed confirmation was launched via a manual gate override.}
\label{tab:cifar_screens}
\end{table}

\paragraph{Screen results and \texttt{v3} override disclosure.}
In \texttt{v1}, switching only the field implementation to legacy unnormalized
Bregman (\(\alpha=\tfrac12\), \(\sqrt{d}\) temperatures) failed four-seed
confirmation (FID \(31.00\) vs.\ \(29.80\), \(\Delta=+1.19\), 95\% CI
\([-5.23,+7.62]\); \cref{tab:cifar_confirm}), motivating the sharp-ESS and
per-scale normalization fixes of \cref{sec:wbs_practical}.
In the \texttt{v2} seed-0 screen (\cref{tab:cifar_screens},
\cref{fig:cifar_ess}(b)), calibrating sharp ESS levels
\(\{0.15,0.30,0.50,0.75\}\) drops drifting FID from \(38.51\) to \(26.19\) and
lifts recall (\(0.164\to0.375\)); adding the second-order covariance action
(\(\beta=0.5\)) improves DINOv2 FD (\(713.66\to651.71\)) and precision
(\(0.503\to0.553\)); and moving to \texttt{breg\_ess\_cov} reaches FID
\(20.15\), DINOv2 FD \(609.55\), DINOv2 KID \(8.89\), and recall \(0.517\).
\texttt{drift\_ess\_cov} uses Algorithm~2 dual-axis softmax with
asymmetric self-masking, whereas \texttt{breg\_ess\_cov} uses separate
normalization, symmetric diagonal masking, and \(d_{\mathrm{ref}}\) shift
stabilization in addition to \(\alpha=\tfrac12\); thus the final step of the
seed-0 screen changes more than \(\alpha\) alone.
In the \texttt{v3} seed-0 screen, \texttt{breg\_ess\_cov\_v3} achieves FID
\(18.57\) (vs.\ \(26.78\) for fresh \texttt{drift} and \(26.84\) for the
\texttt{v2} control), DINOv2 FD \(576.89\), and DINOv2 KID \(8.39\), while
\texttt{breg\_ess\_cov\_v3m} (late MMD anchor) degrades to FID \(27.86\).
Because seed-0 Inception KID for \texttt{breg\_ess\_cov\_v3} (\(9.12\times10^{-3}\))
remained slightly above \texttt{drift} (\(8.26\times10^{-3}\)), the automatic
joint screen gate did not trigger; the \texttt{v3} four-seed confirmation was
launched via an explicit manual override to evaluate \texttt{breg\_ess\_cov\_v3}
on seeds~1--4.

\begin{figure}[t]
\centering
\includegraphics[width=\linewidth]{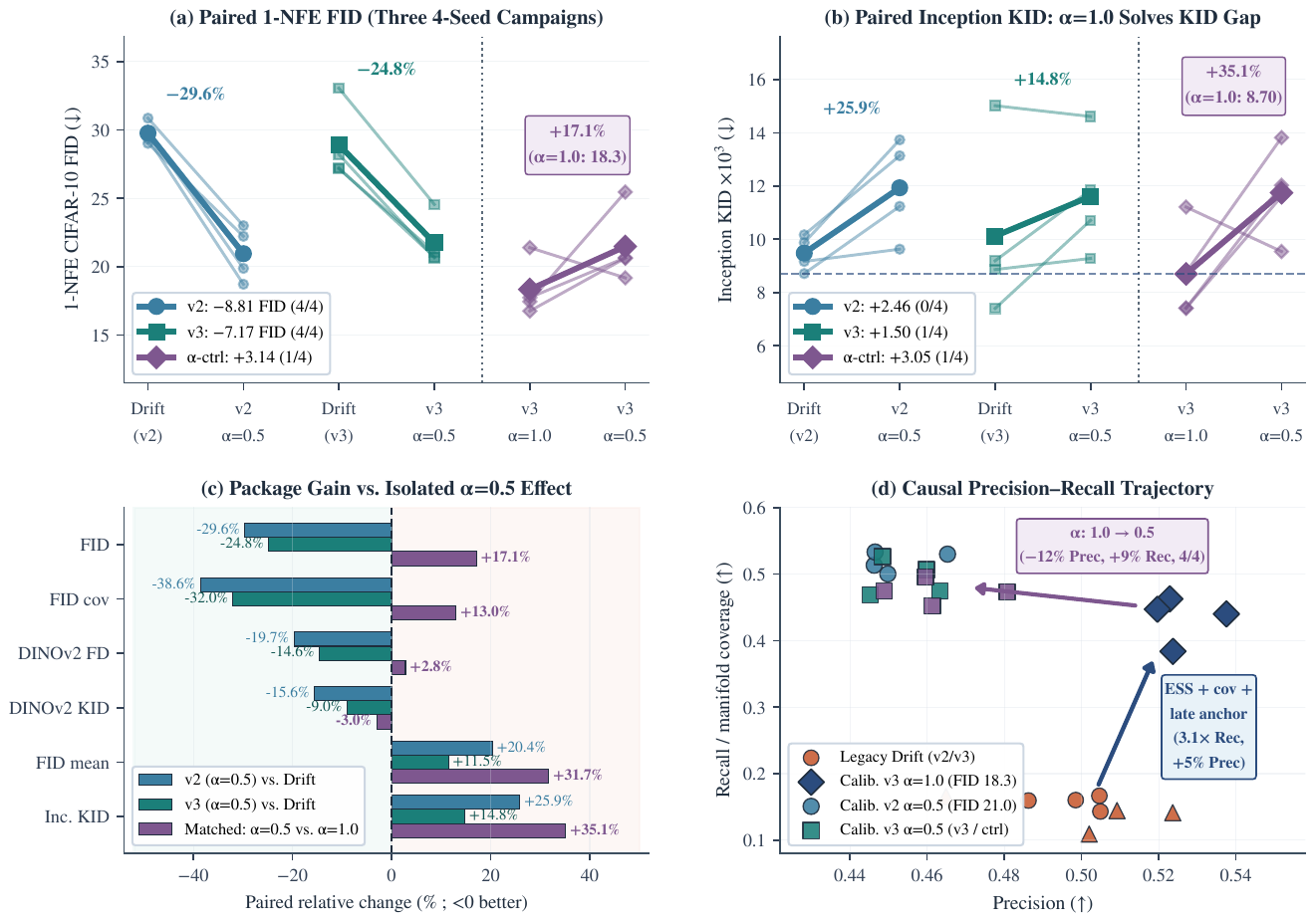}
\caption{Three four-seed CIFAR-10 confirmation campaigns (\texttt{v2},
\texttt{v3}, and the matched-\(\alpha\) control \texttt{v3\_alpha\_control},
each on training seeds~1--4 with separate paired inference; screen seed~0
excluded). (a)~Paired 1-NFE FID: the calibrated package wins 4/4 seeds against
legacy drifting in \texttt{v2} (\(-29.6\%\)) and \texttt{v3} (\(-24.8\%\)),
while in the matched-\(\alpha\) control calibrated \(\alpha=1.0\) achieves the
lowest FID (\(18.34\) vs.\ \(21.48\) for \(\alpha=0.5\)). (b)~Paired Inception
KID (\(\times10^3\)): \(\alpha=0.5\) raises KID in all three campaigns, whereas
calibrated \(\alpha=1.0\) lowers KID to \(8.70\times10^{-3}\) (below both
legacy drifting baselines). (c)~Paired relative change across six metrics,
contrasting the large package gain against the isolated \(\alpha=0.5\) effect.
(d)~Causal Precision--Recall trajectory: ESS calibration, covariance
correction, and late anchoring at \(\alpha=1.0\) move strictly up-and-right
(\(3.09\times\) recall, \(+5.2\%\) precision vs.\ legacy drifting), after which
lowering \(\alpha:1.0\to0.5\) moves along the precision--recall frontier
(\(-12.0\%\) precision, \(+9.3\%\) recall on 4/4 seeds).}
\label{fig:cifar_confirm}
\end{figure}

\paragraph{Package confirmations (\texttt{v2}, \texttt{v3}) and matched-\(\alpha\) causal control.}
\Cref{tab:cifar_confirm} and \cref{fig:cifar_confirm} report separate paired
inference across seeds~1--4 for each campaign:
\begin{itemize}[leftmargin=*]
\item \emph{\texttt{v2} confirmation (\texttt{breg\_ess\_cov} vs.\ legacy
\texttt{drift}, seeds~1--4):} FID improves by \(-8.81\) (\(-29.6\%\),
\(29.77\to20.95\), 95\% CI \([-11.67,-5.96]\), 4/4 seeds), driven by FID
covariance (\(-38.6\%\), \(25.24\to15.50\)); DINOv2 FD improves by \(-148.88\)
(\(-19.7\%\), CI \([-200.97,-96.78]\), 4/4); DINOv2 KID improves by \(-1.64\)
(\(-15.6\%\), CI \([-2.51,-0.76]\), 4/4); and recall expands \(3.30\times\)
(\(0.157\to0.519\), 4/4). However, FID mean increases (\(4.53\to5.46\)),
precision decreases (\(0.499\to0.452\)), and Inception KID worsens by
\(+2.46\times10^{-3}\) (95\% CI \([+0.16,+4.75]\times10^{-3}\), width
\(4.59\times10^{-3}\), 0/4 seeds), failing the pre-registered joint FID+KID
gate.
\item \emph{\texttt{v3} confirmation (\texttt{breg\_ess\_cov\_v3} vs.\ fresh
legacy \texttt{drift}, seeds~1--4):} FID improves by \(-7.17\) (\(-24.8\%\),
\(28.91\to21.74\), 95\% CI \([-8.88,-5.45]\), 4/4 seeds), FID covariance drops
by \(-32.0\%\) (4/4), DINOv2 FD improves by \(-106.45\) (\(-14.6\%\), CI
\([-120.49,-92.42]\), 4/4), DINOv2 KID improves by \(-0.91\) (\(-9.0\%\), CI
\([-1.15,-0.68]\), 4/4), and recall expands \(3.53\times\) (\(0.140\to0.494\),
4/4). Paired Inception KID difference is \(+1.50\times10^{-3}\) (95\% CI
\([-1.32,+4.32]\times10^{-3}\), width \(5.64\times10^{-3}\), winning 1/4 seeds).
Because the \texttt{v3} KID interval is wider than \texttt{v2}'s and spans zero
while comparing against a separate baseline run, these data establish neither a
controlled KID improvement from the anchor nor statistical equivalence on KID,
and \texttt{v3} likewise fails the pre-registered joint gate on mean KID.
\item \emph{Matched-\(\alpha\) control (\texttt{breg\_ess\_cov\_v3}
[\(\alpha=0.5\)] vs.\ \texttt{breg\_a10\_ess\_cov\_v3} [\(\alpha=1.0\)],
seeds~1--4):} Holding every other pipeline component identical isolates the
exponent \(\alpha\) alone (\cref{tab:cifar_confirm}, bottom block). Under the
pre-registered joint gate, \(\alpha=0.5\) \emph{fails} to beat \(\alpha=1.0\):
paired differences (\(\alpha=0.5\) minus \(\alpha=1.0\)) are
\(\Delta\mathrm{FID}=+3.14\) (\(+17.1\%\), \(18.34\to21.48\), 95\% CI
\([-3.53,+9.82]\); \(\alpha=1.0\) better on 3/4 seeds: \(16.76, 21.40, 17.45,
17.74\) vs.\ \(20.63, 19.19, 25.45, 20.66\)),
\(\Delta\mathrm{KID}=+3.05\times10^{-3}\) (\(+35.1\%\), \(8.70\to11.75\times
10^{-3}\), CI \([-1.99,+8.09]\times10^{-3}\), 1/4 seeds),
\(\Delta\mathrm{DINOv2\,FD}=+17.10\) (\(+2.8\%\), \(601.98\to619.08\), CI
\([-116.68,+150.88]\), 1/4 seeds), and \(\Delta\mathrm{DINOv2\,KID}=-0.29\)
(\(-3.0\%\), CI \([-3.14,+2.56]\), 2/4 seeds). Precision drops on
all four seeds (\(\Delta=-0.0633\), \(-12.0\%\), \(0.526\to0.463\), 95\% CI
\([-0.0935,-0.0331]\) strictly below zero; 0/4 seeds), while recall increases
on all four seeds (\(\Delta=+0.0404\), \(+9.3\%\), \(0.433\to0.474\), CI
\([-0.0161,+0.0970]\); 4/4 seeds). \texttt{breg\_ess\_cov\_v3}
reproduces closely across campaigns (FID \(21.74\) in \texttt{v3} vs.\ \(21.48\)
here; KID \(11.61\) vs.\ \(11.75\times10^{-3}\)), and the calibrated
\(\alpha=1.0\) control achieves \(18.34\) FID (seed~1: \(16.76\)),
\(8.70\times10^{-3}\) Inception KID, \(601.98\) DINOv2 FD, \(9.54\) DINOv2 KID,
\(0.526\) precision, and \(0.433\) recall. The cross-campaign
legacy \texttt{drift} averages are \(28.91\) FID, \(10.12\times10^{-3}\) KID,
\(731.03\) DINOv2 FD, \(10.20\) DINOv2 KID, \(0.500\) precision, \(0.140\)
recall. The calibrated control has lower average distance metrics and higher
precision and recall; this comparison is separate from the paired exponent test.
\end{itemize}

\begin{table}[t]
\centering
\scriptsize
\setlength{\tabcolsep}{2.8pt}
\begin{tabular}{@{}llccccc@{}}
\toprule
Camp. & Metric & Baseline & Candidate & Paired \(\Delta\) [95\% CI] & Rel.\ \(\Delta\) & Won\\
\midrule
\texttt{v1} & FID \(\downarrow\) & 29.80 & 31.00 & \(+1.19\) [\(-5.23,+7.62\)] & \(+4.0\%\) & 1/4\\
\midrule
\texttt{v2} & FID \(\downarrow\) & 29.77 & \textbf{20.95} & \(-8.81\) [\(-11.67,-5.96\)] & \(-29.6\%\) & 4/4\\
\texttt{v2} & FID mean / cov \(\downarrow\) & 4.53 / 25.24 & 5.46 / \textbf{15.50} & \(+0.93\) / \(-9.74\) & \(+20.4\%\) / \(-38.6\%\) & 1/4, 4/4\\
\texttt{v2} & Inc.\ KID \(\times 10^3\downarrow\) & \textbf{9.48} & 11.93 & \(+2.46\) [\(+0.16,+4.75\)] & \(+25.9\%\) & 0/4\\
\texttt{v2} & DINOv2 FD \(\downarrow\) & 754.32 & \textbf{605.45} & \(-148.88\) [\(-200.97,-96.78\)] & \(-19.7\%\) & 4/4\\
\texttt{v2} & DINOv2 KID \(\downarrow\) & 10.52 & \textbf{8.89} & \(-1.64\) [\(-2.51,-0.76\)] & \(-15.6\%\) & 4/4\\
\texttt{v2} & Prec / Rec \(\uparrow\) & \textbf{0.499} / 0.157 & 0.452 / \textbf{0.519} & \(-0.047\) / \(+0.362\) & \(-9.4\%\) / \(3.30\times\) & 0/4, 4/4\\
\midrule
\texttt{v3} & FID \(\downarrow\) & 28.91 & \textbf{21.74} & \(-7.17\) [\(-8.88,-5.45\)] & \(-24.8\%\) & 4/4\\
\texttt{v3} & FID mean / cov \(\downarrow\) & 4.79 / 24.12 & 5.34 / \textbf{16.40} & \(+0.55\) / \(-7.72\) & \(+11.5\%\) / \(-32.0\%\) & 1/4, 4/4\\
\texttt{v3} & Inc.\ KID \(\times 10^3\downarrow\) & \textbf{10.12} & 11.61 & \(+1.50\) [\(-1.32,+4.32\)] & \(+14.8\%\) & 1/4\\
\texttt{v3} & DINOv2 FD \(\downarrow\) & 731.03 & \textbf{624.58} & \(-106.45\) [\(-120.49,-92.42\)] & \(-14.6\%\) & 4/4\\
\texttt{v3} & DINOv2 KID \(\downarrow\) & 10.20 & \textbf{9.29} & \(-0.91\) [\(-1.15,-0.68\)] & \(-9.0\%\) & 4/4\\
\texttt{v3} & Prec / Rec \(\uparrow\) & \textbf{0.500} / 0.140 & 0.454 / \textbf{0.494} & \(-0.046\) / \(+0.354\) & \(-9.2\%\) / \(3.53\times\) & 0/4, 4/4\\
\midrule
\(\alpha\)-ctrl & FID \(\downarrow\) & \textbf{18.34} & 21.48 & \(+3.14\) [\(-3.53,+9.82\)] & \(+17.1\%\) & 1/4\\
\(\alpha\)-ctrl & FID mean / cov \(\downarrow\) & \textbf{4.10} / \textbf{14.24} & 5.40 / 16.09 & \(+1.30\) / \(+1.85\) & \(+31.7\%\) / \(+13.0\%\) & 1/4, 1/4\\
\(\alpha\)-ctrl & Inc.\ KID \(\times 10^3\downarrow\) & \textbf{8.70} & 11.75 & \(+3.05\) [\(-1.99,+8.09\)] & \(+35.1\%\) & 1/4\\
\(\alpha\)-ctrl & DINOv2 FD \(\downarrow\) & \textbf{601.98} & 619.08 & \(+17.10\) [\(-116.68,+150.88\)] & \(+2.8\%\) & 1/4\\
\(\alpha\)-ctrl & DINOv2 KID \(\downarrow\) & 9.54 & \textbf{9.25} & \(-0.29\) [\(-3.14,+2.56\)] & \(-3.0\%\) & 2/4\\
\(\alpha\)-ctrl & Prec / Rec \(\uparrow\) & \textbf{0.526} / 0.433 & 0.463 / \textbf{0.474} & \(-0.063\) / \(+0.040\) & \(-12.0\%\) / \(+9.3\%\) & 0/4, 4/4\\
\bottomrule
\end{tabular}
\caption{Separate four-seed CIFAR-10 confirmations (training seeds~1--4; screen
seed~0 excluded; 10k images \(\times\) 3 sampling seeds per model). Top three
blocks compare legacy \texttt{drift} (Baseline) against \texttt{breg\_a05}
(\texttt{v1}), \texttt{breg\_ess\_cov} (\texttt{v2}), and
\texttt{breg\_ess\_cov\_v3} (\texttt{v3}). Bottom block (\(\alpha\)-ctrl)
compares matched calibrated \texttt{breg\_a10\_ess\_cov\_v3} (\(\alpha=1.0\),
Baseline) against \texttt{breg\_ess\_cov\_v3} (\(\alpha=0.5\), Candidate) with
all other components identical. Calibrated \(\alpha=1.0\) achieves the best
overall FID (\(18.34\)), Inception KID (\(8.70\times10^{-3}\)), DINOv2 FD
(\(601.98\)), and precision (\(0.526\)), whereas lowering \(\alpha\) to \(0.5\)
consistently trades precision (0/4) for recall (4/4).}
\label{tab:cifar_confirm}
\end{table}

\paragraph{Interpretation.}
The four campaigns support two observations (\cref{fig:cifar_confirm}(d)):
\begin{enumerate}[leftmargin=*]
\item \emph{The calibrated recipe improves the reported averages at \(\alpha=1\).}
The recipe combines sharp ESS calibration (\cref{thm:laplacian}), matrix-free
local covariance correction (\(\beta=0.5\)), symmetric masking and second-half
anchoring. Compared across campaigns with legacy drifting, it has lower
average FID (\(28.91\to18.34\)), Inception KID
(\(10.12\to8.70\times10^{-3}\)) and DINOv2 FD (\(731.03\to601.98\)), and higher
precision (\(0.500\to0.526\)) and recall (\(0.140\to0.433\), \(3.09\times\)).
The matched exponent control shows that these gains do not require
\(\alpha=0.5\), but does not separate the effects of the calibration components.
\item \emph{Lowering the exponent changes precision and recall.}
Holding all other choices fixed, decreasing \(\alpha\) from \(1.0\) to \(0.5\)
raises recall on 4/4 seeds (\(0.433\to0.474\)) and lowers precision on 4/4
seeds (\(0.526\to0.463\), 95\% CI excluding zero). The recall interval includes
zero. This pattern is consistent with the exponent-dependent weighting
\(q_\sigma^{-\alpha}\) studied in \cref{sec:flows}.
At \(\alpha=0.5\), average FID, Inception KID and DINOv2 FD are higher, but
their paired intervals include zero; four seeds do not establish superiority
or equivalence on these metrics. Whether generator capacity changes this
trade-off remains to be tested.
\end{enumerate}
\section{Discussion and limitations}\label{sec:discussion}

Diffusion, IMM and drifting correlate a Stein field with the model's parameter
derivatives, but differ in the coupled target's horizon, the marginal-field
exponent, and the evaluation law. Raw-sample evaluation folds a high-order
moment mismatch into a low-degree field. At the covariance-matched Gaussian
state, estimating this field requires a bandwidth satisfying
\(\sigma^4\gtrsim\tr(\Sigma^2)\), while its signal decays as
\(\sigma^{-2\lfloor k^\ast/2\rfloor}\). Together these effects give the local-SNR
sample cost \(d^{\lfloor k^\ast/2\rfloor}\)
(\cref{thm:price,thm:total_samples,thm:subspace}). The unbiased \(\alpha=0\)
estimator can average over small batches; self-normalized \(\alpha>0\)
estimators retain a batch-bias floor. Frozen nonlinear features can reduce
the mismatch order when they contain an aligned low-order Hermite projection
and use bandwidths calibrated to anisotropic ESS
(\cref{thm:laplacian,thm:encoder}). Noise injection gives the family an exact
gradient-flow interpretation and makes WBS descend an explicit objective;
raw evaluation has this property at \(\alpha=0\).

The matched CIFAR-10 control helps interpret the practical update. Calibrated
\(\alpha=1\) has lower average FID, Inception KID and DINOv2 FD than
\(\alpha=0.5\), although the paired confidence intervals for these differences
include zero. Lowering the exponent reduces precision by \(12.0\%\) and
increases recall by \(9.3\%\), with both directions observed on all four seeds.
The comparison with legacy drifting is cross-campaign on the same training
seeds; it supports the calibrated recipe as a whole, but does not isolate the
contributions of ESS calibration, covariance correction, masking and late
anchoring.

\paragraph{Limitations.}
Our theoretical guarantees concern population fields and fixed-state
estimator SNR, leaving adaptive neural-network training and the full practical
update outside their scope.
The CIFAR-10 experiments cover one-step generation with a frozen encoder, so
larger multi-step studies are needed to assess generality.

\acks{No external funding was received for this work.}

\clearpage
\appendix
\crefalias{section}{appendix}
\section{Proofs for Section~\ref{sec:reverse}}\label{app:stein}

\begin{lemma}[Integration by parts]\label{lem:ibp}
Let \(r=R_0*\varphi_\sigma\), where \(R_0\) has finite moments of every order and
\(|\nabla r(x)|\le c\,r(x)(1+|x|^q)\). Let \(\psi\) be \(C^1\) with
\(|\psi|+\norm{D\psi}\le c(1+|x|^q)\). Then
\(\int\inner{\nabla r}{\psi}\,dx=-\int r\,\dvg\psi\,dx\), that is,
\(\E_{R_\sigma}\Stein_{R_\sigma}\psi=0\).
\end{lemma}

\begin{proof}
Let \(\chi\in C_c^\infty\) equal \(1\) on the unit ball, and put
\(\chi_n(x)=\chi(x/n)\). Then
\(\int\inner{\nabla r}{\chi_n\psi}=-\int r\chi_n\dvg\psi-\int r\inner{\nabla\chi_n}{\psi}\).
The last term is at most \(n^{-1}\norm{\nabla\chi}_\infty\E_{R_\sigma}|\psi|\to0\). The other
two terms converge by dominated convergence, because \(r(1+|x|^{2q})\) is
integrable.
\end{proof}

\begin{proof}[Proof of \cref{prop:tweedie}]
Given \(Y=y\), the variable \(Y+\sigma\xi\) has density
\(\varphi_\sigma(x-y)\propto k_\sigma(x,y)\). By Bayes' rule, the conditional law of
\(Y\) given \(Y+\sigma\xi=x\) is \(k_\sigma(x,y)R_0(dy)/\int k_\sigma(x,y')R_0(dy')\).
Hence the self-normalized kernel mean equals \(m^R_\sigma(x)\), and
\(V^\sigma=(m^P_\sigma-x)-(m^Q_\sigma-x)\). Differentiating under the integral, which
is allowed because \(|\nabla_x\varphi_\sigma(x-y)|\le C(|x|+|y|)\) and \(R_0\) has a
first moment, gives
\(\nabla r_\sigma(x)=\int\varphi_\sigma(x-y)(y-x)\sigma^{-2}R_0(dy)=r_\sigma(x)(m^R_\sigma(x)-x)/\sigma^2\).
\end{proof}

\begin{proof}[Proof of \cref{thm:duality}]
The growth assumption on the denoisers gives
\(|\nabla p_\sigma|\le c\,p_\sigma(1+|x|^q)\), and similarly for \(q_\sigma\), so
\cref{lem:ibp} applies to both. For \eqref{eq:forward}, the tower property gives
\(\E\inner{Y-m^Q_\sigma(X)}{\varphi(X)}=\E\inner{m^P_\sigma(X)-m^Q_\sigma(X)}{\varphi(X)}=\E_{P_\sigma}\inner{V^\sigma}{\varphi}\).
By \cref{prop:tweedie} and \cref{lem:ibp},
\[
 \E_{P_\sigma}\inner{V^\sigma}{\varphi}
 =\sigma^2\bigl(\E_{P_\sigma}\inner{\nabla\log p_\sigma}{\varphi}-\E_{P_\sigma}\inner{\nabla\log q_\sigma}{\varphi}\bigr)
 =-\sigma^2\E_{P_\sigma}\bigl[\dvg\varphi+\inner{\nabla\log q_\sigma}{\varphi}\bigr].
\]
For \eqref{eq:reverse}, the tower property under \(Q_0\) gives
\(\E\inner{Y'-m^P_\sigma(X')}{\varphi(X')}=\E_{Q_\sigma}\inner{m^Q_\sigma-m^P_\sigma}{\varphi}\).
Moreover
\(\E_{Q_\sigma}\inner{V^\sigma}{\varphi}=\sigma^2(\E_{Q_\sigma}\inner{\nabla\log p_\sigma}{\varphi}+\E_{Q_\sigma}\dvg\varphi)
=\sigma^2\E_{Q_\sigma}\Stein_{P_\sigma}\varphi\).
\end{proof}

\begin{proof}[Proof of \cref{thm:trichotomy}]
\emph{Part~1.} The law \(Q_\sigma=N(\bar m,C+\sigma^2\Id)\) is Gaussian, and
\(\Stein_{Q_\sigma}\varphi=\dvg\varphi-\inner{(C+\sigma^2\Id)^{-1}(x-\bar m)}{\varphi}\) is
a polynomial of degree at most \(k-1\). Expanding \((Y+\sigma\xi)^{\otimes j}\) shows
that the moments of \(P_\sigma\) of order \(j\) depend only on the moments of
\(P_0\) of order at most \(j\). So \(P_\sigma\) and \(Q_\sigma\) agree on every
polynomial of degree at most \(k-1\), and
\(\E_{P_\sigma}\Stein_{Q_\sigma}\varphi=\E_{Q_\sigma}\Stein_{Q_\sigma}\varphi=0\) by
\cref{lem:ibp}. Now apply \eqref{eq:forward}.

\emph{Part~2.} Write \(\Stein_{P_\sigma}\varphi=\Stein_{Q_\sigma}\varphi+\inner{\nabla\log h}{\varphi}\).
Since \(\E_{P_\sigma}\Stein_{P_\sigma}\varphi=0\) by \cref{lem:ibp},
\[
 \E_{Q_\sigma}\Stein_{P_\sigma}\varphi
 =(\E_{Q_\sigma}-\E_{P_\sigma})\Stein_{Q_\sigma}\varphi+(\E_{Q_\sigma}-\E_{P_\sigma})\inner{\nabla\log h}{\varphi}.
\]
The first difference vanishes as in part~1. The second equals
\(\E_{Q_\sigma}[(1-h)\inner{\nabla\log h}{\varphi}]\), because \(dP_\sigma=h\,dQ_\sigma\).
Every term is integrable, since \(\nabla\log h=(m^P_\sigma-m^Q_\sigma)/\sigma^2\) has
polynomial growth. Multiplying by \(\sigma^2\) and using \eqref{eq:reverse}
gives the identity. The first bound follows from the Cauchy--Schwarz
inequality and \(\E_{Q_\sigma}(h-1)^2=\chi^2(P_\sigma\|Q_\sigma)\). For \(h=1+\varepsilon f\),
\((h-1)\inner{\nabla\log h}{\varphi}=\varepsilon^2f\inner{\nabla f}{\varphi}/h\), and the
Cauchy--Schwarz inequality with \(h\ge h_{\min}\) gives the second bound.

\emph{Part~3.} By \cref{thm:folding}(1), \(\inner{V^\sigma(x)}{\varphi(x)}\) equals
\(v_\sigma(t)\,t\) for even \(k^\ast\) and \(v_\sigma(t)\) for odd \(k^\ast\), with
\(t=u^\top x\sim N(0,1)\) under \(Q_0\). Both test fields have degree at most
one, which is at most \(k^\ast-2\). By \cref{thm:folding}(2),
\(\sigma^\ell v_\sigma\to\pi_{k^\ast}\) in \(L^2(N(0,1))\). Hence
\(\sigma^\ell\E[v_\sigma(\xi)\psi(\xi)]\to\E[\pi_{k^\ast}(\xi)\psi(\xi)]\) for
\(\psi\in\{1,\xi\}\). For even \(k^\ast\), \(\E[\pi_{k^\ast}(\xi)\xi]\) is the
coefficient of \(t\) in \(\pi_{k^\ast}\). For odd \(k^\ast\), \(\E\pi_{k^\ast}(\xi)\)
is the constant \(\pi_{k^\ast}\).
\end{proof}

\begin{proof}[Proof of \cref{prop:damped}]
The measure \(\nu_R(dy)=e^{-|y|^2/2\sigma^2}R_0(dy)\) has Gaussian tails, so its
Laplace transform \(L_R(\theta)=\int e^{\inner\theta y}\nu_R(dy)\) is entire on
\(\mathbb C^d\) and positive on \(\R^d\). Hence \(K_{R,\sigma}=\log L_R-\log L_R(0)\)
is real-analytic. Differentiating under the integral,
\(\nabla K_{R,\sigma}(\theta)=\int y\,e^{\inner\theta y}\nu_R(dy)/L_R(\theta)\). At
\(\theta=x/\sigma^2\),
\(\inner{x}{y}/\sigma^2-|y|^2/2\sigma^2=-|x-y|^2/2\sigma^2+|x|^2/2\sigma^2\), and the
factor \(e^{|x|^2/2\sigma^2}\) cancels in the ratio. What remains is the
self-normalized kernel mean, which is \(m^R_\sigma(x)\) by
\cref{prop:tweedie}. The series is the Taylor expansion of \(\nabla K_{R,\sigma}\)
at \(0\). Its coefficients are the cumulant tensors of \(\widetilde R_\sigma\), and it
converges on a neighbourhood of \(0\) by analyticity.
\end{proof}

\begin{proof}[Proof of \cref{cor:partialtrace}]
For \(R\in\{P,Q\}\) let \(\Lambda_R(\theta,\varepsilon)=\E_{R_0}\exp(\inner\theta Y-\varepsilon|Y|^2/2)\)
for \((\theta,\varepsilon)\in\mathbb C^d\times\mathbb C\). Because
\(|\theta||Y|\le c|Y|^2/4+|\theta|^2/c\), the integrand is dominated by
\(\exp(c|Y|^2/4+|\theta|^2/c+|\varepsilon||Y|^2/2)\). This is integrable for
\(|\varepsilon|<c/2\), so \(\Lambda_R\) is holomorphic there. Since
\(\Lambda_R(0,0)=1\), the function \(\mathcal G_R=\log\Lambda_R\) is holomorphic on a
polydisc \(U\) around \(0\). By \cref{prop:damped},
\(V^\sigma(x)=\nabla_\theta(\mathcal G_P-\mathcal G_Q)(x/\sigma^2,\sigma^{-2})\) once
\((x/\sigma^2,\sigma^{-2})\in U\). A Taylor monomial
\(\theta^{\otimes a}\varepsilon^b\) of \(\nabla_\theta\mathcal G\) contributes
\(O(|x|^a\sigma^{-2(a+b)})\), uniformly for \(x\) in compact sets by Cauchy's
estimates. It remains to compute the coefficients with \(a+b\le2\). Write
\(w=e^{-\varepsilon|Y|^2/2}\) and \(\E_\varepsilon[\cdot]=\E[\cdot\,w]/\E w\). Then
\(\nabla_\theta\mathcal G(0,\varepsilon)=\E_\varepsilon Y\) and
\(\nabla^2_\theta\mathcal G(0,\varepsilon)=\Cov_\varepsilon(Y)\). Both laws are
centred.

\((a,b)=(0,0)\) and \((1,0)\): these coefficients are \(\E Y=0\) and \(\Cov Y\);
their differences vanish because \(\Delta M_2=0\).

\((0,1)\): \(\partial_\varepsilon\E_\varepsilon Y|_0=-\frac12\E[Y|Y|^2]+\frac12\E Y\,\E|Y|^2=-\frac12M_3[\cdot\,,\Id]\).
Its difference is \(-\frac12\Delta M_3[\cdot\,,\Id]\). This proves part~1, since all
remaining monomials have \(a+b\ge2\).

For part~2, \(\Delta M_3=0\) removes the \((0,1)\) term, and we need the order
\(a+b=2\).

\((2,0)\): the third cumulant; its difference is \(\Delta M_3=0\).

\((1,1)\): \(\partial_\varepsilon\Cov_\varepsilon(Y)|_0=-\frac12(\E[YY^\top|Y|^2]-\E[YY^\top]\,\E|Y|^2)\),
because \(\partial_\varepsilon(\E_\varepsilon Y)(\E_\varepsilon Y)^\top|_0=0\) when
\(\E Y=0\). Its difference is \(-\frac12\Delta M_4[\cdot\,,\cdot\,,\Id]\), since
\(\Delta M_2=0\) and \(\Delta\E|Y|^2=\tr\Delta M_2=0\). Applied to
\(\theta=x/\sigma^2\) with weight \(\varepsilon=\sigma^{-2}\), this gives
\(-\frac1{2\sigma^4}\Delta M_4[x,\cdot\,,\Id]\).

\((0,2)\): write \(N(\varepsilon)=\E[Yw]\) and \(D(\varepsilon)=\E w\). Since
\(N(0)=0\), \((N/D)''(0)=N''(0)-2N'(0)D'(0)=\frac14M_5[\cdot\,,\Id,\Id]-\frac12M_3[\cdot\,,\Id]\,\E|Y|^2\).
Its difference is \(\frac14\Delta M_5[\cdot\,,\Id,\Id]\). The Taylor coefficient is
half of this, \(\frac18\Delta M_5[\cdot\,,\Id,\Id]\), with weight \(\sigma^{-4}\).

All remaining monomials have \(a+b\ge3\) and contribute \(O(\sigma^{-6})\).
\end{proof}
\section{Proofs for Section~\ref{sec:flows}}\label{app:flows}

\begin{lemma}[Regularity under bounded support]\label{lem:regular}
Under \cref{ass:bounded}, \(p_\sigma\) and \(q_\sigma\) are positive and extend to
entire functions on \(\mathbb C^d\). Moreover \(|\nabla\log p_\sigma(x)|\le(|x|+R)/\sigma^2\),
and \(V^\sigma_\alpha\) is real-analytic with \(|V^\sigma_\alpha(x)|\le C(1+|x|)\) for
\(\alpha\in[0,1]\). Finally, \(S_\sigma V^\sigma_\alpha\) is real-analytic.
\end{lemma}

\begin{proof}
The integrand \(x\mapsto\varphi_\sigma(x-y)\) is entire, and \(y\) ranges over a
compact set, so \(p_\sigma\) is entire. By \cref{prop:tweedie},
\(\nabla\log p_\sigma=(m^P_\sigma-x)/\sigma^2\) with \(|m^P_\sigma|\le R\). Hence
\(|p_\sigma^{-\alpha}\nabla p_\sigma|=p_\sigma^{1-\alpha}|\nabla\log p_\sigma|\le(2\pi\sigma^2)^{-d(1-\alpha)/2}(|x|+R)/\sigma^2\).
Real-analyticity of \(V^\sigma_\alpha\) follows because \(z\mapsto z^{-\alpha}\) is
analytic on \((0,\infty)\). For \(S_\sigma f(x)=\int f(y)\varphi_\sigma(x-y)\,dy\) with
continuous \(f\) of linear growth, the integral converges for complex \(x\) and
defines an entire function.
\end{proof}

\begin{proof}[Proof of \cref{thm:flow}]
\emph{Part~1.} Let \(\Psi(q,p)=q^\beta/(\beta(\beta-1))+p^\beta/\beta-qp^{\beta-1}/(\beta-1)\)
for \(\beta\in(1,2]\), and \(\Psi(q,p)=q\log(q/p)-q+p\) for \(\beta=1\); the added
terms integrate to zero. Then \(\mathcal F_\alpha=\int\Psi(q_\sigma,p_\sigma)\,dy\) and
\(\partial_q\Psi(q,p)=\Phi_\alpha(q)-\Phi_\alpha(p)\) with \(\beta-1=1-\alpha\). Let
\(X_\tau\) be the flow of \(v\). It exists and keeps bounded sets bounded for
bounded \(\tau\), because \(v\) is locally Lipschitz with linear growth. Then
\(Q_0^\tau=(X_\tau)_\#Q_0\) and
\(q^\tau_\sigma(y)=\E_{Q_0}\varphi_\sigma(y-X_\tau(X))\), so
\[
 \partial_\tau q^\tau_\sigma(y)\big|_{\tau=0}=\int\inner{\nabla_x\varphi_\sigma(y-x)}{v(x)}\,Q_0(dx).
\]
Since \(\partial_q\Psi(q_\sigma(y),p_\sigma(y))\) grows at most quadratically in
\(y\), differentiation under the integral is justified. Using
\(\nabla_x\varphi_\sigma(y-x)=-\nabla_y\varphi_\sigma(y-x)\) and integrating by parts in
\(y\),
\[
 \frac{d}{d\tau}\mathcal F_\alpha\Big|_{0}
 =\int\!\!\int\inner{\nabla_y\partial_q\Psi(q_\sigma,p_\sigma)(y)}{v(x)}\varphi_\sigma(y-x)\,dy\,Q_0(dx)
 =-\E_{Q_0}\inner{S_\sigma V^\sigma_\alpha}{v},
\]
because \(\nabla_y\partial_q\Psi(q_\sigma,p_\sigma)=-V^\sigma_\alpha\). With
\(v=S_\sigma V^\sigma_\alpha\), the rate is \(-\E_{Q_0}|S_\sigma V^\sigma_\alpha|^2\).

\emph{Part~2.} Here
\(\frac12\MMD^2=\frac12\iint\varphi_\sigma(x-y)\,(Q_0-P_0)(dx)\,(Q_0-P_0)(dy)\). Its
derivative along the flow is
\(\int\inner{\nabla_x\int\varphi_\sigma(x-y)(Q_0-P_0)(dy)}{v(x)}\,Q_0(dx)=\E_{Q_0}\inner{\nabla(q_\sigma-p_\sigma)}{v}\),
which equals \(-\E_{Q_0}\inner{V^\sigma_0}{v}\).

\emph{Part~3.} The first variation of \(R\mapsto D_{2-\alpha}(R\|P_\sigma)\) at a law
with density \(r\) is \(\partial_q\Psi(r,p_\sigma)\). Its Wasserstein gradient
\(\nabla\partial_q\Psi(r,p_\sigma)\) at \(r=q_\sigma\) is \(-V^\sigma_\alpha\), so
\(V^\sigma_\alpha\) is the gradient-descent velocity. The rate
along \(v=V^\sigma_\alpha\) follows from part~1. \Cref{app:verification} gives a
one-dimensional example in which this rate differs from
\(-\E_{Q_0}|V^\sigma_\alpha|^2\).

\emph{Part~4.} Let \(f\) be the density of the absolutely continuous part of
\(Q_0\), so \(\{f>0\}\) has positive Lebesgue measure. If \(S_\sigma V^\sigma_\alpha=0\)
\(Q_0\)-almost everywhere, it vanishes Lebesgue-almost everywhere on \(\{f>0\}\).
By \cref{lem:regular} it is real-analytic, and a real-analytic function that
vanishes on a set of positive measure vanishes identically, so
\(S_\sigma V^\sigma_\alpha\equiv0\). Since \(V^\sigma_\alpha\) is continuous with linear
growth, it is a tempered distribution, and
\(\widehat{S_\sigma V^\sigma_\alpha}(\omega)=e^{-\sigma^2|\omega|^2/2}\widehat{V^\sigma_\alpha}(\omega)=0\).
For every \(\psi\in C_c^\infty\), the function \(\psi e^{\sigma^2|\omega|^2/2}\) is
also in \(C_c^\infty\). Hence
\(\langle\widehat{V^\sigma_\alpha},\psi\rangle=\langle e^{-\sigma^2|\omega|^2/2}\widehat{V^\sigma_\alpha},\psi e^{\sigma^2|\omega|^2/2}\rangle=0\),
and \(V^\sigma_\alpha=0\) by density of \(C_c^\infty\) in the Schwartz space. If instead
\(V^\sigma_\alpha=0\) almost everywhere on \(\{f>0\}\), analyticity gives
\(V^\sigma_\alpha\equiv0\) directly. In either case
\(\Phi_\alpha(p_\sigma)-\Phi_\alpha(q_\sigma)\) is a constant \(c\). For \(\alpha<1\),
both densities tend to \(0\) at infinity, so \(c=0\) and \(p_\sigma=q_\sigma\). For
\(\alpha=1\), \(p_\sigma=e^cq_\sigma\), and integrating gives \(c=0\). Finally,
\(\widehat{P_0}(\omega)e^{-\sigma^2|\omega|^2/2}=\widehat{Q_0}(\omega)e^{-\sigma^2|\omega|^2/2}\)
for all \(\omega\), so \(P_0=Q_0\).

\emph{Part~5.} For \(Q_0=\delta_c\), \(q_\sigma=\varphi_\sigma(\cdot-c)\) and
\(\nabla q_\sigma(c)=0\), which gives \(V^\sigma_\alpha(c)\). Next,
\(q_\sigma^{-\alpha}\nabla q_\sigma(c+\sigma\xi)=-\varphi_\sigma(\sigma\xi)^{1-\alpha}\xi/\sigma\) is odd in
\(\xi\), so its expectation vanishes. The remaining term is
\(\E\nabla\Phi_\alpha(p_\sigma)(c+\sigma\xi)=\nabla S_\sigma[\Phi_\alpha(p_\sigma)](c)\). A
point mass is an equilibrium of a particle flow exactly when the velocity
vanishes at its location.
\end{proof}

\begin{proof}[Proof of \cref{prop:tail}]
By \cref{prop:tweedie},
\(p_\sigma^{-\alpha}\nabla p_\sigma=p_\sigma^{1-\alpha}(m^P_\sigma-x)/\sigma^2\) with
\(|m^P_\sigma(x)|\le R\). Hence \(\inner{m^P_\sigma-x}{-x/|x|}\ge|x|-R\) and
\(|m^P_\sigma-x|\le|x|+R\). The density bounds follow from
\(|x|-R\le|x-y|\le|x|+R\) for \(|y|\le R\).
\end{proof}

\begin{proof}[Proof of \cref{prop:estimator}]
Part~1 is immediate. For part~2, write \(\widehat N=\widehat{\nabla p}\),
\(\widehat D=\widehat p\) and \(f(n,\delta)=n\delta^{-\alpha}\). Since \(|Y|\le R\), we have
\(\widehat D\ge w_{\min}=\min_{|y|\le R}\varphi_\sigma(x-y)>0\) and \(|\widehat N|\le C\)
deterministically. So \(f\) and its derivatives up to order three are bounded
on the range of \((\widehat N,\widehat D)\). A Taylor expansion to second order with
a third-order remainder, combined with \(\E|\widehat N-N|^3+\E|\widehat D-D|^3=O(B^{-3/2})\),
gives
\(\E f(\widehat N,\widehat D)=f(N,D)+\frac12f_{\delta\delta}\Var\widehat D+f_{n\delta}\Cov(\widehat N,\widehat D)+O(B^{-3/2})\).
Here \(f_{\delta\delta}=\alpha(\alpha+1)ND^{-\alpha-2}\), \(f_{n\delta}=-\alpha D^{-\alpha-1}\),
\(\Var\widehat D=\Var W/B\) and \(\Cov(\widehat N,\widehat D)=\Cov(WA,W)/B\). This is the
stated bias. The central limit theorem follows from the delta method with
gradient \((D^{-\alpha}\Id,-\alpha ND^{-\alpha-1})\), whose linearization is the average of
\(D^{-\alpha}W(A-\alpha g)\).
\end{proof}

\begin{proof}[Proof of \cref{prop:diagonal}]
Part~1: when \(y_j=y_j^+\) and \(A_i^+=A_i^-\), the positive and negative terms are
the same expression. For part~2, use the unnormalized kernel; replacing it by
\(\varphi_\sigma=c\,k_\sigma\) multiplies numerators by \(c\) and denominators by
\(c^\alpha\). The diagonal term of the positives has
\(k_{ii}=1\) and \(y_i-y_i=0\), so it adds \(1\) to the positive normalizer and
nothing to its numerator. With \(S_i=\sum_{j\ne i}k_{ij}(y_j-y_i)=K_i(\bar y_i-y_i)\),
\begin{align*}
 \widehat V_\alpha(y_i)&=\frac{S_i}{\sigma^2}\Bigl[\frac{B^{-1}}{(B^{-1}(1+K_i))^{\alpha}}-\frac{(B-1)^{-1}}{((B-1)^{-1}K_i)^{\alpha}}\Bigr]\\
 &=\frac{K_i}{\sigma^2}\Bigl[(B-1)^{\alpha-1}K_i^{-\alpha}-B^{\alpha-1}(1+K_i)^{-\alpha}\Bigr](y_i-\bar y_i).
\end{align*}
For \(\alpha\in[0,1]\), \((B-1)^{\alpha-1}\ge B^{\alpha-1}\) and \(K_i^{-\alpha}\ge(1+K_i)^{-\alpha}\).
The first inequality is strict for \(\alpha<1\) and the second for \(\alpha>0\), so
\(\lambda_{\alpha,i}>0\). The values at \(\alpha\in\{0,1\}\) follow by substitution.
\end{proof}
\section{Proofs for Section~\ref{sec:horizon}}\label{app:horizon}

\begin{proof}[Proof of \cref{lem:horizon}]
With \(\gamma=(t-s)/t\), we have \((1-\gamma)t=s\) and
\((1-\gamma)(1-t)+\gamma=1-s\). Hence \((1-\gamma)x_t+\gamma x_0=(1-s)x_0+s\epsilon=x_s\).
Taking conditional expectations gives the DDIM form with \(1-\gamma=s/t\).
Moreover \(x_s-\E[x_s\mid x_t]=\gamma(x_0-\E[x_0\mid x_t])\).
\end{proof}

\begin{proof}[Proof of \cref{thm:horizon}]
By the law of total variance and \cref{lem:horizon},
\(V_s=\E|\E[x_s\mid x_t]-\E x_s|^2+\gamma^2\mmse(t)\). For the upper bound, the pair
\((\E[x_s\mid x_t],x_s)\) is a coupling of \(\mu_{\mathrm{reg}}\) and \(p_s\), and
\(\E|x_s-\E[x_s\mid x_t]|^2=\gamma^2\mmse(t)\). For the lower bound, let \((U,U')\) be any
coupling. The two laws have the same mean \(m\), and Minkowski's inequality in
\(L^2\) gives
\(\E|U-U'|^2\ge(\sqrt{\E|U-m|^2}-\sqrt{\E|U'-m|^2})^2\). Moreover
\(\sqrt a-\sqrt{a-b}=b/(\sqrt a+\sqrt{a-b})\ge b/(2\sqrt a)\).

For attainment at \((t,s)=(1,0)\), note that \(x_1=\epsilon\) is independent of
\(x_0\). So \(\mu_{\mathrm{reg}}=\delta_{\E x_0}\) and
\(\W^2(\delta_{\E x_0},P_0)=V_0=\mmse(1)\), with \(\gamma=1\). For isotropic Gaussian
\(x_0\), the conditional mean is affine in \(x_t\). Then \(\mu_{\mathrm{reg}}\) and
\(p_s\) are isotropic Gaussians with the same mean. Between them
\(\W^2=d(\sqrt a-\sqrt b)^2\), with \(da\) and \(db\) the two total variances.
\end{proof}

\begin{proof}[Proof of \cref{cor:wiener}]
Let \(L\) be the best affine estimator of \(x_0\) from \(x_t\). Since
\(L(x_t)-\E[x_0\mid x_t]\) is a function of \(x_t\), orthogonality gives
\(\E|x_0-L(x_t)|^2=\mmse(t)+\E|L(x_t)-\E[x_0\mid x_t]|^2\). This proves the
inequality and the equality case. The affine error covariance is
\(\Sigma-(1-t)^2\Sigma((1-t)^2\Sigma+t^2\Id)^{-1}\Sigma\). Its trace is the stated sum
in the eigenbasis of \(\Sigma\).
\end{proof}

\begin{proof}[Proof of \cref{thm:restart}]
Let \(\mathsf K_t\) be the Markov kernel \(x\mapsto\Law((1-t)x+t\epsilon)\), so that
\(p_t=\mathsf K_tP_0\) and \(\Law(x_{t_{k+1}})=\mathsf K_{t_{k+1}}\Law(\widehat x_k)\).
The \(f\)-divergence statement is the data-processing inequality
\citep{polyanskiy2025information}. For \(\W\), take an optimal coupling \((X,X')\)
of \(\Law(\widehat x_{k-1})\) and \(P_0\), and use the same \(\epsilon\) for both.
This gives \(\W(\Law(x_{t_k}),p_{t_k})\le(1-t_k)e_{k-1}\). Then
\[
 e_k\le\W(f_{t_k}\#\Law(x_{t_k}),f_{t_k}\#p_{t_k})+\W(f_{t_k}\#p_{t_k},P_0)
 \le L_k(1-t_k)e_{k-1}+\delta_k ,
\]
because a Lipschitz map pushes couplings forward with distances scaled by at most
\(L_k\). At \(k=1\), \(x_{t_1}=\epsilon_1\) has law \(p_1\), so \(e_1=\delta_1\). Unrolling
the recursion gives the sum.
\end{proof}

\begin{proof}[Proof of \cref{prop:chain}]
With \(t=1\) and \(f_1=\mathrm{id}\), the chained state is
\(s\epsilon+(1-s)\epsilon=\epsilon\). The restart state is a sum of independent
centred Gaussians with variances \((1-s)^2\) and \(s^2\).
\end{proof}
\section{Proofs for Section~\ref{sec:hidden}}\label{app:hidden}

Throughout, \(s^2=1+\sigma^2\), \(t=u^\top x\), \(\ell=\ell(k^\ast)\), and \(K\) denotes the
constant in Cram\'er's inequality \(|\He_j(y)|\le K\sqrt{j!}\,e^{y^2/4}\)
\citep[22.14.17, rescaled to probabilists' Hermite polynomials]{abramowitz1964handbook}.

\begin{lemma}[Mehler expansion of the smoothed likelihood ratio]\label{lem:mehler}
For \(s>1\) and all \(z,t\in\R\),
\(\varphi_\sigma(t-z)/\varphi_s(t)=\sum_{j\ge0}s^{-j}\He_j(z)\He_j(t/s)/j!\), where
\(\varphi_\sigma\) and \(\varphi_s\) are the one-dimensional centred Gaussian
densities. If \(\E e^{Z^2/4}<\infty\), then the density ratio of \(Z+\sigma\xi\) to
\(N(0,s^2)\) is \(h_\sigma(t)=\sum_jc_js^{-j}\He_j(t/s)/j!\). The series and its
termwise derivative converge absolutely and locally uniformly in \(t\).
\end{lemma}

\begin{proof}
Mehler's formula with correlation \(\rho=1/s\) reads
\[
 \sum_j\rho^j\frac{\He_j(z)\He_j(y)}{j!}=(1-\rho^2)^{-1/2}\exp\Bigl(-\frac{\rho^2(z^2+y^2)-2\rho zy}{2(1-\rho^2)}\Bigr).
\]
Put \(y=t/s\) and use \(1-\rho^2=\sigma^2/s^2\). The exponent becomes
\(-(t-z)^2/2\sigma^2+t^2/2s^2\) and the prefactor becomes \(s/\sigma\), which is
\(\varphi_\sigma(t-z)/\varphi_s(t)\). Cram\'er's inequality bounds the \(j\)-th term by
\(K^2s^{-j}e^{z^2/4}e^{t^2/4s^2}\). This bound is summable in \(j\), and its sum is
integrable in \(z\) under the law of \(Z\). Taking expectations termwise and
using \(\E\He_j(Z)=c_j\) gives \(h_\sigma\). The derivative series uses
\(\He_j'=j\He_{j-1}\) and is bounded in the same way.
\end{proof}

\begin{proof}[Proof of \cref{thm:folding}, part~1]
In the decomposition \(\R^d=\mathrm{span}(u)\oplus u^\perp\), both \(P_0\) and
\(Q_0\) are products with the same factor \(N(0,\Id_{u^\perp})\) on \(u^\perp\). Their
\(u\)-factors are \(\Law(Z)\) and \(N(0,1)\). Posterior means of product laws
factor, so the \(u^\perp\)-components of \(m^P_\sigma\) and \(m^Q_\sigma\) coincide. Their
\(u\)-components are \(\E[Z\mid Z+\sigma\xi=t]\) and \(t/(1+\sigma^2)\). By the
one-dimensional Tweedie formula, \(v_\sigma=\sigma^2(\log p_{Z,\sigma}-\log\varphi_s)'=\sigma^2(\log h_\sigma)'\),
and \cref{lem:mehler} gives the series.
\end{proof}

\begin{proof}[Proof of \cref{thm:folding}, part~3]
Let \(\Lambda_W(\theta,\varepsilon)=\E\exp(\theta W-\varepsilon W^2/2)\) for
\(W\in\{Z,G\}\), with \(G\sim N(0,1)\). Fix \(\delta>0\) with \(\delta<c_0\). Then
\(|\theta W|\le\delta W^2/2+|\theta|^2/(2\delta)\), so \(\Lambda_Z\) and \(\Lambda_G\) are
holomorphic on \(\mathbb C\times\{|\varepsilon|<2c_0-\delta\}\). Both equal \(1\) at
the origin, so there is a polydisc
\[
 U=\{(\theta,\varepsilon):|\theta|<\rho_1,\ |\varepsilon|<\rho_2\}
\]
on which \(M_W=\partial_\theta\log\Lambda_W\) is holomorphic and bounded by some \(M\). A direct computation, as in the proof
of \cref{prop:damped}, gives
\[
 \E[Z\mid Z+\sigma\xi=t]=M_Z(t/\sigma^2,\sigma^{-2}),\qquad \frac{t}{1+\sigma^2}=M_G(t/\sigma^2,\sigma^{-2}),
\]
so \(v_\sigma(t)=D(t/\sigma^2,\sigma^{-2})\) with \(D=M_Z-M_G\). Write
\(D=\sum_{a,b}d_{ab}\theta^a\varepsilon^b\). The coefficient \(d_{ab}\) is a polynomial in
the derivatives \(\partial_\theta^{a'}\partial_\varepsilon^{b'}\Lambda_W(0,0)=\E[W^{a'}(-W^2/2)^{b'}]\)
with \(a'\le a+1\) and \(b'\le b\). It therefore involves only moments of order at
most \(a+1+2b\). These agree for \(Z\) and \(G\) when \(a+1+2b\le k^\ast-1\).
Hence \(d_{ab}=0\) unless \(a+2b\ge k^\ast-1\). For admissible \((a,b)\), the
integer \(a+b\) is at least \(\lceil(k^\ast-1)/2\rceil=\lfloor k^\ast/2\rfloor\), so
\(2(a+b)\ge\ell\). By Cauchy's estimates, \(|d_{ab}|\le M\rho_1^{-a}\rho_2^{-b}\).

Take \(\sigma\ge\sigma_0=\max(1,(2/\rho_2)^{1/2})\) and \(|t|\le r_0\sigma^2\) with
\(r_0=\rho_1/2\). Fix \(a\) and let
\(b_0(a)=\max\bigl(0,\lceil(k^\ast-1-a)/2\rceil\bigr)\).
Since \(\rho_2\sigma^2\ge2\), summing over \(b\ge b_0(a)\) gives at most
\[
 2M\rho_1^{-a}\rho_2^{-b_0}|t|^a\sigma^{-2(a+b_0)},\qquad 2(a+b_0)\ge\ell .
\]
For
\(a\le k^\ast\), this is at most \(C|t|^a\sigma^{-\ell}\). For \(a>k^\ast\) we have
\(b_0=0\), and the term equals
\[
 2M\Bigl(\frac{|t|}{\rho_1\sigma^2}\Bigr)^a\le2M\,2^{-(a-k^\ast)}\rho_1^{-k^\ast}|t|^{k^\ast}\sigma^{-2k^\ast}.
\]
Summing over \(a>k^\ast\) gives at most \(4M\rho_1^{-k^\ast}|t|^{k^\ast}\sigma^{-\ell}\).
Adding everything, \(|v_\sigma(t)|\le C(1+|t|)^{k^\ast}\sigma^{-\ell}\).
\end{proof}

\begin{proof}[Proof of \cref{thm:folding}, part~2]
Fix \(T\) and \(|t|\le T\), and put \(y=t/s\). By \cref{lem:mehler} and Cram\'er's
inequality, \(h_\sigma(t)=1+O(s^{-k^\ast})\) and
\(h_\sigma'(t)=\sum_{j\ge k^\ast}c_js^{-j-1}\He_{j-1}(y)/(j-1)!\), uniformly in
\(|t|\le T\). The terms with \(j\ge k^\ast+3\) contribute \(O(s^{-k^\ast-4})\) to
\(h'_\sigma\), hence \(O(\sigma^{-k^\ast-2})\) to \(v_\sigma=\sigma^2h_\sigma'/h_\sigma\). For
\(j\in\{k^\ast,k^\ast+1,k^\ast+2\}\), expand \(\He_{j-1}\) at \(0\). Recall that
\(\He_m(0)=0\) for odd \(m\), \(\He_m(0)=(-1)^{m/2}(m-1)!!\) for even \(m\), and
\(\He_m'(0)=m\He_{m-1}(0)\). An even polynomial is \(\He_{j-1}(0)+O(y^2)\), and an
odd one is \(\He_{j-1}'(0)y+O(y^3)\).

If \(k^\ast\) is odd, the term \(j=k^\ast\) contributes
\[
 \sigma^2c_{k^\ast}s^{-k^\ast-1}(-1)^{(k^\ast-1)/2}\frac{(k^\ast-2)!!}{(k^\ast-1)!}+O(\sigma^{-k^\ast-1}).
\]
Since \((k^\ast-1)!=(k^\ast-1)!!\,(k^\ast-2)!!\), this is
\(\sigma^{-(k^\ast-1)}(\pi_{k^\ast}+O(\sigma^{-2}))\). The terms \(j=k^\ast+1\) and
\(j=k^\ast+2\) are \(O(\sigma^{-k^\ast-1})=O(\sigma^{-\ell-2})\).

If \(k^\ast\) is even, the term \(j=k^\ast\) has odd \(\He_{k^\ast-1}\) and contributes
\[
 \sigma^2c_{k^\ast}s^{-k^\ast-2}(k^\ast-1)\He_{k^\ast-2}(0)\,\frac{t}{(k^\ast-1)!}+O(\sigma^{-k^\ast-2}).
\]
Since \((k^\ast-2)!=(k^\ast-2)!!\,(k^\ast-3)!!\), this is
\(\sigma^{-k^\ast}(-1)^{k^\ast/2-1}c_{k^\ast}t/(k^\ast-2)!!+O(\sigma^{-k^\ast-2})\). The term
\(j=k^\ast+1\) has even \(\He_{k^\ast}\) and contributes
\(\sigma^{-k^\ast}(-1)^{k^\ast/2}c_{k^\ast+1}/k^\ast!!+O(\sigma^{-k^\ast-2})\). The term
\(j=k^\ast+2\) has odd \(\He_{k^\ast+1}\) and is \(O(\sigma^{-k^\ast-2})\).

In both cases, dividing by \(h_\sigma=1+O(\sigma^{-k^\ast})\) changes the result by
\(O(\sigma^{-\ell-k^\ast})\). This proves
\(\sigma^\ell v_\sigma=\pi_{k^\ast}+O(\sigma^{-2})\) uniformly on \(|t|\le T\).

For \(L^2(N(0,1))\) convergence, split the real line at \(|t|=r_0\sigma^2\). On
\(|t|\le r_0\sigma^2\), part~3 gives the dominating function
\(C(1+|t|)^{k^\ast}\in L^2(N(0,1))\), and the pointwise limit gives convergence.
On \(|t|>r_0\sigma^2\), \cref{ass:hidden} gives
\(|v_\sigma(t)|\le(C_Z+1)(1+|t|)\). So the contribution is at most
\(\sigma^{2\ell}(C_Z+1)^2\int_{|t|>r_0\sigma^2}(1+|t|)^2\varphi(t)\,dt\to0\). The
statement about \(\norm{V^\sigma}_{L^2(Q_0)}\) follows because \(|V^\sigma(x)|=|v_\sigma(u^\top x)|\)
and \(u^\top x\sim N(0,1)\).
\end{proof}

\begin{proof}[Proof of \cref{cor:linear}]
We have \(V^\sigma(x)x^\top=v_\sigma(t)\,u\,(tu+x_\perp)^\top\), where \(x_\perp\) is
independent of \(t\) and centred. Hence \(\E[V^\sigma x^\top]=\E[v_\sigma(\xi)\xi]\,uu^\top\)
and \(\E V^\sigma=\E[v_\sigma(\xi)]\,u\). Now apply \(L^2\) convergence. The limits
are nonzero because \(c_{k^\ast}\ne0\).
\end{proof}

\begin{proof}[Proof of \cref{thm:ess}]
For \(Y\sim N(0,\Id_d)\) and \(a>0\),
\(\E e^{-|x-Y|^2/2a}=(a/(1+a))^{d/2}e^{-|x|^2/2(1+a)}\). Taking \(a=\sigma^2\) gives
\(\E W\), and \(a=\sigma^2/2\) gives \(\E W^2\). Their ratio is the stated \(\eta\),
because \(\sigma^2(2+\sigma^2)/(1+\sigma^2)^2=1-(1+\sigma^2)^{-2}\). The bound uses
\(1-z\le e^{-z}\). For part~2, the delta method for the ratio of the averages of
\(WY\) and \(W\) gives the asymptotic covariance
\(\E[W^2(Y-m)(Y-m)^\top]/(\E W)^2\), with \(m=m^Q_\sigma(x)=x/(1+\sigma^2)\). The
probability law proportional to \(W^2\,N(0,\Id)\) is
\(N(2x/(2+\sigma^2),\,\sigma^2/(2+\sigma^2)\,\Id)\), and its mean differs from \(m\) by
\(x\sigma^2/((\sigma^2+1)(\sigma^2+2))\). Hence
\(\E[W^2(Y-m)(Y-m)^\top]=\E W^2\,[\frac{\sigma^2}{\sigma^2+2}\Id+\frac{\sigma^4xx^\top}{(\sigma^2+1)^2(\sigma^2+2)^2}]\).
Dividing by \((\E W)^2=\eta\,\E W^2\) gives \(\Gamma^Q\). Part~3 is the
Gaussian formula \(\KL(N(\mu,v\Id)\|N(0,\Id))=\frac12(dv+|\mu|^2-d-d\log v)\). The
asymptotics follow from \(\log(1+z)=z-z^2/2+O(z^3)\).
\end{proof}

\paragraph{The positive-side covariance.} For \(Y\sim P_0\), the delta method gives
\(\Gamma^P=\E[W^2(Y-m^P_\sigma(x))(Y-m^P_\sigma(x))^\top]/(\E W)^2\). Under
\cref{ass:hidden}, \(|x-Y|^2=(t-Z)^2+|x_\perp-G_\perp|^2\) with independent summands.
The \(u\)-component therefore factorizes:
\begin{equation}\label{eq:gammaP}
 \Gamma^P_{uu}=\frac{A_Z(\sigma,t)}{\eta_\perp(\sigma,x_\perp)},\qquad
 A_Z=\frac{\E[e^{-(t-Z)^2/\sigma^2}(Z-m_u)^2]}{(\E e^{-(t-Z)^2/2\sigma^2})^2},\quad m_u=\E[Z\mid Z+\sigma\xi=t].
\end{equation}
Here \(\eta_\perp\) is the effective sample fraction of \cref{thm:ess} in dimension
\(d-1\), evaluated at \(x_\perp\).

\begin{proof}[Proof of \cref{thm:price} for \(\alpha=1\)]
At \(\alpha=1\), \(u^\top V^\sigma_1=v_\sigma/\sigma^2\) and \(\Gamma^R_1=\Gamma^R/\sigma^4\), where
\(\Gamma^R\) is the delta-method covariance of \(\widehat m^R\). So
\(\SNR_{1,B}^2=B\,v_\sigma(t)^2/(\Gamma^P_{uu}+\Gamma^Q_{uu}) =: \SNR_B^2\).

\emph{Part~1.} Since \(\Gamma^P_{uu}\ge0\) and
\(\Gamma^Q_{uu}\ge\eta^{-1}\sigma^2/(\sigma^2+2)\),
\(\SNR_B^2\le B\,v_\sigma(t)^2\,\eta\,(\sigma^2+2)/\sigma^2\). Let \(\sigma_0,r_0,C_1\) be as
in \cref{thm:folding}(3), and set \(\sigma_1=\max(\sigma_0,1,(T/r_0)^{1/2})\).

Suppose \(\sigma\ge\sigma_1\). Then \(|t|\le T\le r_0\sigma^2\), so
\(v_\sigma(t)^2\le C_1^2(1+T)^{2k^\ast}\sigma^{-2\ell}\). Also \(1+\sigma^2\le2\sigma^2\), so
\(\eta\le e^{-d/(8\sigma^4)}\), and \((\sigma^2+2)/\sigma^2\le3\). Maximizing
\(y\mapsto y^{-\ell/2}e^{-d/(8y)}\) over \(y=\sigma^4>0\) gives the value
\((4\ell/(e\,d))^{\ell/2}\). Hence
\(\SNR_B^2\le3C_1^2(1+T)^{2k^\ast}(4\ell/e)^{\ell/2}\,B\,d^{-\ell/2}\).

Suppose \(\sigma<\sigma_1\). By \cref{ass:hidden},
\(|v_\sigma(t)|\le(C_Z+1)(1+T)\). Let \(z=1-(1+\sigma^2)^{-2}=\sigma^2(2+\sigma^2)/(1+\sigma^2)^2\).
Then \(z\le\sigma^2(2+\sigma^2)\) and \(z\le q_1=1-(1+\sigma_1^2)^{-2}<1\), so for \(d\ge2\)
\(\eta(\sigma^2+2)/\sigma^2\le z\,q_1^{d/2-1}(\sigma^2+2)/\sigma^2\le(2+\sigma_1^2)^2q_1^{d/2-1}\).
This is exponentially small in \(d\), hence at most \(C'd^{-\ell/2}\).

Since \(\ell/2=\lfloor k^\ast/2\rfloor\), both cases give the claim.

\emph{Part~2.} Let \(\sigma=d^{1/4}\), so \(\sigma\ge\sigma_1\) for large \(d\). By
\cref{thm:folding}(2), \(v_\sigma(t)^2=d^{-\ell/2}(\pi_{k^\ast}(t)^2+o(1))\) uniformly
in \(|t|\le T\). For the noise, \(\log(1-w)\ge-2w\) for \(w\le1/2\) gives
\(\frac d2\log(1-(1+\sigma^2)^{-2})\ge-d/\sigma^4=-1\). Also
\(|x|^2/((1+\sigma^2)(2+\sigma^2))\le2d/\sigma^4=2\). So \(\eta\ge e^{-3}\), and similarly
\(\eta_\perp\ge e^{-3}\). Then \(\Gamma^Q_{uu}\le e^3(1+T^2)\). In
\eqref{eq:gammaP}, \(\E(Z-m_u)^2\le2\E Z^2+2C_Z^2(1+T)^2\), and the denominator is
at least \((\E e^{-(T+|Z|)^2/2})^2>0\) for \(\sigma\ge1\). So \(\Gamma^P_{uu}\) is bounded
by a constant depending only on \(T\) and \(Z\). Dividing gives part~2.
\end{proof}

\begin{proof}[Proof of \cref{lem:time}]
Along \(u\), \((1-s)Z+s\epsilon_u=\sqrt{v_s}\,(\lambda_sZ+\sqrt{1-\lambda_s^2}\,\epsilon_u)\).
Orthogonally to \(u\), \((1-s)G_\perp+s\epsilon_\perp\sim N(0,v_s\Id_{u^\perp})\). Hence
\(x_s\) has the law of \(\sqrt{v_s}X^{(s)}\). The Hermite addition formula
\(\He_j(ay+bz)=\sum_i\binom ji a^ib^{j-i}\He_i(y)\He_{j-i}(z)\) for \(a^2+b^2=1\), together
with \(\E\He_m(\xi')=0\) for \(m\ge1\), gives \(c_j(Z_s)=\lambda_s^jc_j(Z)\)
\citep{wang2026denoising}. If a law has density \(p(y)=c^{-d}\tilde p(y/c)\), then
\(p_\sigma(y)=c^{-d}\tilde p_{\sigma/c}(y/c)\) and
\(\nabla p_\sigma(y)=c^{-d-1}(\nabla\tilde p_{\sigma/c})(y/c)\). So
\(p_\sigma^{-\alpha}\nabla p_\sigma(y)=c^{-d(1-\alpha)-1}(\tilde p_{\sigma/c}^{-\alpha}\nabla\tilde p_{\sigma/c})(y/c)\).
The same holds for \(Q_s=\Law(\sqrt{v_s}\,G)\). Take \(c=\sqrt{v_s}\).
\end{proof}

\begin{proof}[Proof of \cref{thm:sbfolding}]
\emph{Part~1.} Both laws have the factor \(N(0,\Id_{u^\perp})\) orthogonally to \(u\),
so \(p_\sigma(x)=q_\sigma(x)h(t)\) with \(q_\sigma\) the density of \(N(0,s^2\Id)\). For
\(\alpha<1\), \(\Phi_\alpha(p_\sigma)-\Phi_\alpha(q_\sigma)=q_\sigma^{1-\alpha}(h^{1-\alpha}-1)/(1-\alpha)\).
Its gradient is
\(q_\sigma^{1-\alpha}[(h^{1-\alpha}-1)\nabla\log q_\sigma+h^{-\alpha}h'u]\), with
\(\nabla\log q_\sigma=-x/s^2=-(tu+x_\perp)/s^2\). For \(\alpha=1\) the field is
\(\nabla\log h=(h'/h)u\), and \(h'/h=v_\sigma/\sigma^2\) by \cref{thm:folding}(1).

\emph{Part~2.} Fix \(|t|\le T\) and \(y=t/s\). By \cref{lem:mehler},
\(h-1=\sum_{j\ge k^\ast}c_js^{-j}\He_j(y)/j!\). For even \(k^\ast\), the leading term is
\(c_{k^\ast}s^{-k^\ast}\He_{k^\ast}(0)/k^\ast!=c_{k^\ast}s^{-k^\ast}(-1)^{k^\ast/2}/k^\ast!!\), and the
remaining terms are \(O(s^{-k^\ast-2})\): the even polynomial \(\He_{k^\ast}\) has an
\(O(y^2)\) correction, \(\He_{k^\ast+1}\) is odd and contributes \(O(s^{-k^\ast-2})\), and the
tail is \(O(s^{-k^\ast-2})\). For odd \(k^\ast\), \(\He_{k^\ast}\) is odd, so
\(h-1=O(s^{-k^\ast-1})=O(\sigma^{-\ell-2})\). This proves the limit of
\(\sigma^\ell(h-1)\). Next, \(h'=h\,v_\sigma/\sigma^2=\sigma^{-\ell-2}(\pi_{k^\ast}+O(\sigma^{-2}))\)
by \cref{thm:folding}(2) and \(h=1+O(\sigma^{-\ell})\) with \(\ell\ge2\); the factor
\(h^{-\alpha}\) does not change this. Finally,
\(h^{1-\alpha}-1=(1-\alpha)(h-1)+O((h-1)^2)=(1-\alpha)\sigma^{-\ell}(\zeta_{k^\ast}+O(\sigma^{-2}))\),
and \(t/s^2=t\sigma^{-2}(1+O(\sigma^{-2}))\). Substituting into \(w_\alpha\) gives
\(\sigma^{\ell+2}w_\alpha=\pi_{k^\ast}-(1-\alpha)\zeta_{k^\ast}t+O(\sigma^{-2})\). This equals
\(\pi^{(\alpha)}_{k^\ast}+O(\sigma^{-2})\).
\end{proof}

\begin{proof}[Proof of \cref{thm:price} for general \(\alpha\) and \(\sigma\ge\sigma_1\)]
Write \(t=u^\top x\) with \(|t|\le T\).

\emph{Negative side.} Let \(W=\varphi_\sigma(x-Y)\) with \(Y\sim N(0,\Id)\), \(D=\E W=q_\sigma(x)\),
\(A=(Y-x)/\sigma^2\) and \(g=\E[WA]/D\). Then \(\E[W(A-\alpha g)]=D(1-\alpha)g\). Under the
probability law proportional to \(W^2N(0,\Id)\), the coordinate \(Y_u\) is
\(N(2t/(2+\sigma^2),\sigma^2/(2+\sigma^2))\). So \(A_u\) has mean \(-ta\) and variance
\(\sigma^{-2}a\), where \(a=1/(2+\sigma^2)\). Also \(g_u=-tb\) with \(b=1/(1+\sigma^2)\). Hence
\[
 u^\top\Gamma^Q_\alpha u=D^{-2\alpha}\Bigl(\E W^2\bigl[\sigma^{-2}a+t^2(a-\alpha b)^2\bigr]-D^2(1-\alpha)^2t^2b^2\Bigr).
\]

\emph{Part~1.} Since \(D^2\le\E W^2\),
\(u^\top\Gamma^Q_\alpha u\ge D^{-2\alpha}\E W^2[\sigma^{-2}a+t^2((a-\alpha b)^2-(1-\alpha)^2b^2)]\).
Moreover \((a-\alpha b)^2-(1-\alpha)^2b^2=(b-a)(2\alpha b-a-b)\ge-(b-a)(a+b)\ge-2\sigma^{-6}\).
For \(\sigma\ge1\) and \(\sigma^2\ge12T^2\), the bracket is therefore at least
\(\sigma^{-4}/3-2T^2\sigma^{-6}\ge\sigma^{-4}/6\). By \cref{thm:sbfolding}(1), the signal is
\(u^\top V^\sigma_\alpha=D^{1-\alpha}w_\alpha(t)\). Hence
\[
 \SNR_{\alpha,B}^2\le\frac{B\,D^{2-2\alpha}w_\alpha(t)^2}{D^{-2\alpha}\E W^2\sigma^{-4}/6}=6B\,\eta\,\sigma^4w_\alpha(t)^2 .
\]
By \cref{thm:sbfolding}(2), there are \(\sigma_2\) and \(C_2\) with
\(|w_\alpha(t)|\le C_2\sigma^{-\ell-2}\) for \(\sigma\ge\sigma_2\) and \(|t|\le T\). Put
\(\sigma_1=\max(1,\sqrt{12}\,T,\sigma_2)\). For \(\sigma\ge\sigma_1\), then,
\(\SNR_{\alpha,B}^2\le6C_2^2B\,\eta\,\sigma^{-2\ell}\), and the maximization over
\(\sigma\) in the proof for \(\alpha=1\) gives \(C\,B\,d^{-\ell/2}\).

\emph{Part~2.} Let \(\sigma=d^{1/4}\), \(|x|^2\le2d\), so that \(\eta,\eta_\perp\ge e^{-3}\)
as in the case \(\alpha=1\). On the negative side, \(\E_2(A_u-\alpha g_u)^2\le(1+4T^2)\sigma^{-4}\).
So \(u^\top\Gamma^Q_\alpha u\le D^{-2\alpha}\E W^2(1+4T^2)\sigma^{-4}\le e^3(1+4T^2)D^{2-2\alpha}\sigma^{-4}\).
On the positive side, \(W_P\) factorizes as in \eqref{eq:gammaP}, with
\(A_u=(Z-t)/\sigma^2\) and \(g_{P,u}=(m_u-t)/\sigma^2\). This gives
\[
 u^\top\Gamma^P_\alpha u\le D_P^{-2\alpha}\E[W_P^2(A_u-\alpha g_{P,u})^2]
 =D_P^{2-2\alpha}\,\frac{\E[e^{-(t-Z)^2/\sigma^2}(Z-t-\alpha(m_u-t))^2]}{(\E e^{-(t-Z)^2/2\sigma^2})^2}\,\frac{\sigma^{-4}}{\eta_\perp}.
\]
Here the middle factor is bounded by a constant depending on \(T\) and \(Z\), as in
the case \(\alpha=1\). Since \(D_P=p_\sigma(x)=D\,h(t)\) and \(h\to1\) uniformly on
\(|t|\le T\), we have \(D_P^{2-2\alpha}\le2D^{2-2\alpha}\) for large \(d\). So the total noise
is at most \(C''D^{2-2\alpha}\sigma^{-4}\), and
\(\SNR_{\alpha,B}^2\ge B\sigma^4w_\alpha(t)^2/C''=B\,d^{-\ell/2}(\pi^{(\alpha)}_{k^\ast}(t)^2+o(1))/C''\).
\end{proof}

\begin{proof}[Proof of \cref{thm:laplacian}]
\emph{Part~1.} Diagonalize \(\Sigma=U\operatorname{diag}(\lambda_1,\dots,\lambda_m)U^\top\)
and write \(\tilde x=U^\top x\). The coordinates of \(U^\top Y\) are independent
\(N(0,\lambda_j)\), so \(W=\prod_{j=1}^m\exp(-(\tilde x_j-\tilde Y_j)^2/(2\sigma^2))\)
factorizes. For a single Gaussian \(N(0,\lambda)\),
\[
 \E\exp\!\Bigl(-\frac{(\tilde x-\tilde Y)^2}{2\sigma^2}\Bigr)
 =\Bigl(\frac{\sigma^2}{\lambda+\sigma^2}\Bigr)^{1/2}
 \exp\!\Bigl(-\frac{\tilde x^2}{2(\lambda+\sigma^2)}\Bigr).
\]
Replacing \(\sigma^2\) by \(\sigma^2/2\) yields \(\E W_j^2\), and taking
\((\E W_j)^2/\E W_j^2\) gives
\begin{align*}
 &\Bigl(\frac{\sigma^2(2\lambda+\sigma^2)}{(\lambda+\sigma^2)^2}\Bigr)^{1/2}
 \exp\!\Bigl(-\frac{\lambda\tilde x^2}{(\lambda+\sigma^2)(2\lambda+\sigma^2)}\Bigr)\\
 &\qquad=\Bigl(1-\frac{\lambda^2}{(\lambda+\sigma^2)^2}\Bigr)^{1/2}
 \exp\!\Bigl(-\frac{\lambda\tilde x^2}{(\lambda+\sigma^2)(2\lambda+\sigma^2)}\Bigr).
\end{align*}
Multiplying over \(j=1,\dots,m\) gives the displayed determinant--exponential
identity. Taking \(-\log\eta(\sigma,X;\Sigma)\) and integrating over
\(\tilde X_j\sim N(0,\lambda_j)\) yields
\begin{align*}
 \E\log\frac1{\eta(\sigma,X;\Sigma)}
 &=\sum_{j=1}^m\Bigl[-\frac12\log\Bigl(1-\frac{\lambda_j^2}{(\lambda_j+\sigma^2)^2}\Bigr)
 +\frac{\lambda_j^2}{(\lambda_j+\sigma^2)(2\lambda_j+\sigma^2)}\Bigr]\\
 &=\frac{3\tr(\Sigma^2)}{2\sigma^4}\bigl(1+O(\norm{\Sigma}_{\mathrm{op}}/\sigma^2)\bigr).
\end{align*}

\emph{Part~2.} Write \(Y=\Sigma_m^{1/2}G\) with \(G\sim N(0,\Id_m)\),
\(D_m=|x_m-Y|\), \(\mu_m=\sqrt{|x_m|^2+\tr(\Sigma_m)}=\sqrt{2\tr(\Sigma_m)}(1+o(1))\),
and \(R_m=D_m-\mu_m\). Because the constant factor \(e^{-\mu_m/\tau}\) cancels
identically from \((\E W_{\mathrm{Lap}})^2/\E W_{\mathrm{Lap}}^2\), we have
\(\eta_{\mathrm{Lap}}(\tau,x_m;\Sigma_m)=(\E e^{-R_m/\tau})^2/\E e^{-2R_m/\tau}\).
In the eigenbasis of \(\Sigma_m\),
\[
 D_m^2-\mu_m^2=D_m^2-\E D_m^2=\sum_{j=1}^m\bigl[\lambda_j(G_j^2-1)-2\tilde x_j\sqrt{\lambda_j}\,G_j\bigr]
\]
is a sum of independent mean-zero variables with variance
\(v_m^2=2\tr(\Sigma_m^2)+4x_m^\top\Sigma_mx_m=6\tr(\Sigma_m^2)(1+o(1))\). By
\(D_m+\mu_m\ge\mu_m\),
\[
 \E R_m^2\le\frac{\E(D_m^2-\mu_m^2)^2}{\mu_m^2}
 =\frac{6\tr(\Sigma_m^2)(1+o(1))}{2\tr(\Sigma_m)(1+o(1))}\le4\Lambda,
\]
and since \(\E D_m\le\sqrt{\E D_m^2}=\mu_m\) while
\(\mu_m^2-(\E D_m)^2=\Var(D_m)\le\E R_m^2\le4\Lambda\), we obtain
\(0\le\mu_m-\E D_m\le4\Lambda/\mu_m\to0\). Moreover,
\(g\mapsto D_m(g)=|x_m-\Sigma_m^{1/2}g|\) is
\(\norm{\Sigma_m^{1/2}}_{\mathrm{op}}\le\sqrt\Lambda\)-Lipschitz on \(\R^m\).
By Gaussian Lipschitz concentration,
\(\E\exp(\theta(D_m-\E D_m))\le\exp(\theta^2\Lambda/2)\) for all \(\theta\in\R\),
so \(\sup_m\E\exp(-4R_m/\tau)<\infty\), which establishes uniform integrability
of both \(\{e^{-R_m/\tau}\}\) and \(\{e^{-2R_m/\tau}\}\).

To identify the limit along any subsequence, let
\(\rho_m:=\tr(\Sigma_m^2)/\tr(\Sigma_m)\in(0,\Lambda]\) and pass to a
subsequence with \(\rho_m\to\rho\in[0,\Lambda]\). If \(\rho=0\), then
\(\E R_m^2\le3\rho_m(1+o(1))\to0\), so \(R_m\xrightarrow{p}0\). If \(\rho>0\),
then \(\tr(\Sigma_m^2)=\rho_m\tr(\Sigma_m)\to\infty\), and the fourth-moment
Lyapunov sum satisfies
\[
 \sum_{j=1}^m\E\bigl[\lambda_j(G_j^2-1)-2\tilde x_j\sqrt{\lambda_j}\,G_j\bigr]^4
 \le C\Bigl(\Lambda^2\tr(\Sigma_m^2)+\bigl(\max_j\tilde x_j^2\lambda_j\bigr)x_m^\top\Sigma_mx_m\Bigr)
 =o(v_m^4),
\]
so \((D_m^2-\mu_m^2)/(2\mu_m)\Rightarrow N(0,\frac34\rho)\). Since
\(D_m/\mu_m\xrightarrow{p}1\), Slutsky's theorem yields
\(R_m=(D_m^2-\mu_m^2)/(D_m+\mu_m)\Rightarrow N(0,\frac34\rho)\). In both cases,
uniform integrability gives
\(\E e^{-R_m/\tau}\to e^{3\rho/(8\tau^2)}\) and
\(\E e^{-2R_m/\tau}\to e^{3\rho/(2\tau^2)}\), so
\(\eta_{\mathrm{Lap}}(\tau,x_m;\Sigma_m)/e^{-3\rho_m/(4\tau^2)}\to1\). Because
the limit is independent of the subsequence, the full sequence converges.

For the probabilistic remark with \(X_m\sim N(0,\Sigma_m)\), write
\(\tilde X_m=U_m^\top X_m\) with independent \(\tilde X_{m,j}\sim N(0,\lambda_j)\):
\(\Var(|X_m|^2/\tr\Sigma_m)=2\tr(\Sigma_m^2)/(\tr\Sigma_m)^2=2/d_{\mathrm{eff}}(\Sigma_m)\to0\),
\(\Var(X_m^\top\Sigma_m X_m/\tr\Sigma_m^2)=2\tr(\Sigma_m^4)/(\tr\Sigma_m^2)^2\le2\Lambda^2/\tr(\Sigma_m^2)\to0\),
and by Gaussian maxima \(\max_j\lambda_j\tilde X_{m,j}^2=O_p(\Lambda^2\log m)=o_p(\tr\Sigma_m^2)\).

\emph{Part~3.} When \(\tr(\Sigma_m)=m\) and \(\tau_m=c\sqrt m\), we have
\(\E[(R_m/\tau_m)^2]\le\frac{3\tr(\Sigma_m^2)(1+o(1))}{c^2m^2}=\frac{3(1+o(1))}{c^2d_{\mathrm{eff}}(\Sigma_m)}\to0\),
so \(R_m/\tau_m\xrightarrow{p}0\). Uniform integrability of
\(\{e^{-R_m/\tau_m}\}\) and \(\{e^{-2R_m/\tau_m}\}\) follows from
\(\E\exp(-4R_m/\tau_m)\le C\exp(8\Lambda/(c^2m))\le C'\), giving
\(\E e^{-R_m/\tau_m}\to1\), \(\E e^{-2R_m/\tau_m}\to1\), and hence
\(\eta_{\mathrm{Lap}}(\tau_m,x_m;\Sigma_m)\to1\).
\end{proof}

\begin{proof}[Proof of \cref{thm:total_samples}]
Write \(\psi(x,y)=\inner{\varphi_\sigma(x-y)(y-x)/\sigma^2}{\varphi(x)}\).
Then \(\widehat{\mathcal C}_{T,M,B}(\sigma)=\frac1T\sum_{t=1}^T(\widehat U^+_t-\widehat U^-_t)\),
where \(\widehat U^\pm_t=\frac1{MB}\sum_{i=1}^M\sum_{j=1}^B\psi(X_{t,i},Y^\pm_{t,j})\).
By independence across steps, \(\Var(\widehat{\mathcal C}_{T,M,B})=\frac1T\Var(\widehat U^+_1-\widehat U^-_1)\).
Define the Hájek projection onto a single sample \(y\):
\[
 h_1(y):=\E_{X\sim Q_0}[\psi(X,y)].
\]
Conditioning on the \(2B\) samples \(\{Y^+_{1,j},Y^-_{1,j}\}\) and applying the
law of total variance (and independence of \(Y^+\) and \(Y^-\)) gives the exact
decomposition
\begin{align}
 \Var(\widehat U^+_1-\widehat U^-_1)
 &=\frac1B\bigl(\Var_{P_0}(h_1)+\Var_{Q_0}(h_1)\bigr)
 +\frac1M\Var_{Q_0}\bigl(\inner{V^\sigma_0(X)}{\varphi(X)}\bigr)\nonumber\\
 &\quad+\frac1{MB}\bigl(\Var_{Q_0\otimes P_0}(\tilde\psi)+\Var_{Q_0\otimes Q_0}(\tilde\psi)\bigr),
 \label{eq:ustat_decomp}
\end{align}
where \(\tilde\psi(x,y)=\psi(x,y)-h_1(y)-\E_Y[\psi(x,Y)]+\E[\psi]\).

\emph{Exact form of \(h_1\) and the signal.} Let
\(q_\sigma(y)=(2\pi(1+\sigma^2))^{-d/2}\exp(-|y|^2/(2(1+\sigma^2)))\) be the
density of \(N(0,(1+\sigma^2)\Id_d)\). Under \(X\sim N(0,\Id_d)\) tilted by
\(\varphi_\sigma(X-y)\), the conditional law of \(X\) is
\(N(y/(1+\sigma^2),\,\frac{\sigma^2}{1+\sigma^2}\Id_d)\) with normalizing
constant \(q_\sigma(y)\). Writing \(y_1=u^\top y\), we obtain for every
\(\sigma>0\):
\begin{align*}
 h_1^{\mathrm{odd}}(y)&=q_\sigma(y)\,\frac{y_1}{1+\sigma^2},\\
 h_1^{\mathrm{even}}(y)&=q_\sigma(y)\Bigl(\frac{y_1^2}{(1+\sigma^2)^2}-\frac1{1+\sigma^2}\Bigr).
\end{align*}
In both cases \(h_1(y)=q_\sigma^\perp(y_\perp)\,h_1^{(1)}(y_1)\), where
\(h_1^{(1)}(z)=-(q_\sigma^{(1)})'(z)\) for odd \(k^\ast\) and
\(h_1^{(1)}(z)=(q_\sigma^{(1)})''(z)\) for even \(k^\ast\). Integrating out
\(Y_\perp\sim N(0,\Id_{d-1})\) gives
\(\E\widehat{\mathcal C}_{T,M,B}=(2\pi(2+\sigma^2))^{-(d-1)/2}(\E_{Z}[h_1^{(1)}(Z)]-\E_{G}[h_1^{(1)}(G)])\).
Expanding \(h_1^{(1)}(z)\) in Hermite polynomials under \(N(0,1)\) via the
identity \(\E_G[q_\sigma^{(1)}(G)\He_j(G)]=(2\pi(2+\sigma^2))^{-1/2}\mathbb 1[j\text{ even}](-1)^{j/2}(j-1)!!(2+\sigma^2)^{-j/2}\)
and integration by parts yields, for every \(\sigma>0\),
\begin{align*}
 \frac{\E\widehat{\mathcal C}_{T,M,B}}{(2\pi(2+\sigma^2))^{-d/2}}
 &=\begin{cases}
 \displaystyle\sum_{\substack{m\ge k^\ast\\ m\text{ odd}}}\frac{c_m}{m!}(-1)^{(m-1)/2}m!!\,(2+\sigma^2)^{-(m+1)/2}, & k^\ast\text{ odd},\\[12pt]
 \displaystyle\sum_{\substack{m\ge k^\ast\\ m\text{ even}}}\frac{c_m}{m!}(-1)^{m/2-1}(m+1)!!\,(2+\sigma^2)^{-(m+2)/2}, & k^\ast\text{ even}.
 \end{cases}
\end{align*}
Because \(2+\sigma^2\ge2>1\) and \(\E e^{cZ^2}<\infty\), the series converges
absolutely for every \(\sigma>0\), giving
\begin{equation}\label{eq:tot_sig}
 \frac{|\E\widehat{\mathcal C}_{T,M,B}(\sigma)|}{(2\pi(2+\sigma^2))^{-d/2}}
 \le C_1\,(2+\sigma^2)^{-(\ell+2)/2}
\end{equation}
for all \(\sigma>0\), with leading term matching \(\pi^{(0)}_{k^\ast}\) as
\(\sigma\to\infty\).

\emph{Part~1.} Dropping all nonnegative terms in \eqref{eq:ustat_decomp} except
\(\frac1{TB}\Var_{Q_0}(h_1)\) gives
\(\Var(\widehat{\mathcal C}_{T,M,B})\ge\frac1{TB}\Var_{Q_0}(h_1)\). Let
\(R(\sigma):=\bigl(\frac{(2+\sigma^2)^2}{(1+\sigma^2)(3+\sigma^2)}\bigr)^{d/2}
=\bigl(1+\frac1{(1+\sigma^2)(3+\sigma^2)}\bigr)^{d/2}\). Direct Gaussian
integration yields
\begin{align*}
 \frac{\Var_{Q_0}(h_1^{\mathrm{odd}})}{(2\pi(2+\sigma^2))^{-d}}
 &=\frac{R(\sigma)}{(1+\sigma^2)(3+\sigma^2)},\\
 \frac{\Var_{Q_0}(h_1^{\mathrm{even}})}{(2\pi(2+\sigma^2))^{-d}}
 &=R(\sigma)\Bigl(\frac{3}{(3+\sigma^2)^2(1+\sigma^2)^2}-\frac2{(3+\sigma^2)(1+\sigma^2)^2}\\
 &\qquad+\frac1{(1+\sigma^2)^2}\Bigr)-\frac1{(2+\sigma^2)^2}.
\end{align*}
For odd \(k^\ast\), \eqref{eq:tot_sig} gives
\[
 \frac{\SNR^2_{\mathrm{tot}}}{TB}\le C_1^2\,\frac{(1+\sigma^2)(3+\sigma^2)}{(2+\sigma^2)^{\ell+2}\,R(\sigma)}
 \le C_1^2\,(2+\sigma^2)^{-\ell}\exp\!\Bigl(-\frac{d}{4(2+\sigma^2)^2}\Bigr),
\]
using \(\log(1+u)\ge u/2\) for \(u\in[0,\frac13]\). Maximizing
\(x^{-\ell/2}e^{-dx^{-1}/4}\) over \(x=(2+\sigma^2)^2>0\) gives
\((2\ell/(ed))^{\ell/2}=O(d^{-\ell/2})=O(d^{-\lfloor k^\ast/2\rfloor})\).

For even \(k^\ast\), simplify the bracket in \(\Var_{Q_0}(h_1^{\mathrm{even}})\):
writing \(a=1+\sigma^2\),
\[
 \frac{3}{a^2(a+2)^2}-\frac{2}{a^2(a+2)}+\frac{1}{a^2}
 =\frac{a^2+2a+3}{a^2(a+2)^2}
 =\frac1{(a+1)^2}+\frac{2a+2}{a^2(a+1)^2(a+2)^2}\ge\frac1{(2+\sigma^2)^2}.
\]
Hence \(\Var_{Q_0}(h_1^{\mathrm{even}})/(2\pi(2+\sigma^2))^{-d}\ge\frac{R(\sigma)-1}{(2+\sigma^2)^2}\).
Using \(e^u-1\ge u\) for \(u=\frac{d}{4(2+\sigma^2)^2}\) when
\((2+\sigma^2)^2\ge d\), we get
\((R(\sigma)-1)\ge\frac{d}{4(2+\sigma^2)^2}\), so
\[
 \frac{\SNR^2_{\mathrm{tot}}}{TB}
 \le\frac{C_1^2(2+\sigma^2)^{-k^\ast-2}}{d/(4(2+\sigma^2)^4)}
 =\frac{4C_1^2}{d\,(2+\sigma^2)^{k^\ast-2}}
 \le 4C_1^2\,d^{-k^\ast/2}
\]
for every \((2+\sigma^2)^2\ge d\) (including \(k^\ast=2\)). When
\((2+\sigma^2)^2<d\), \(R(\sigma)-1\ge(1-e^{-1/4})R(\sigma)\), so
\(\frac{\SNR^2_{\mathrm{tot}}}{TB}\le C_2\,(2+\sigma^2)^{-k^\ast}R(\sigma)^{-1}\le C_3\,d^{-k^\ast/2}\)
by the same maximization as in the odd case. This proves part~1 uniformly over
all \(\sigma>0\) and all \(M\ge1\).

\emph{Part~2.} Set \(\sigma=d^{1/4}\). Then \(R(\sigma)\to e^{1/2}\),
\(\Var_{Q_0}(h_1)/(2\pi(2+\sigma^2))^{-d}=\Theta(\sigma^{-4})\), and since
\(h_1\) factorizes into \(q_\sigma^\perp\) and a bounded 1-D function of
\(y_1\), \(\Var_{P_0}(h_1)/(2\pi(2+\sigma^2))^{-d}=\Theta(\sigma^{-4})\) as
well. For the pair term, \(\E_{Q_0\otimes Q_0}[\psi^2]/(2\pi(2+\sigma^2))^{-d}
\le C_4\bigl(\frac{(2+\sigma^2)^2}{\sigma^2(4+\sigma^2)}\bigr)^{d/2}\sigma^{-4}
=\Theta(e^2\sigma^{-4})\), and the same bound holds on \(Q_0\otimes P_0\) by
factorization. Finally, the query variance satisfies
\(\Var_{Q_0}(\inner{V^\sigma_0}{\varphi})\le\E_{Q_0}[\inner{V^\sigma_0}{\varphi}^2]
=O\bigl((2\pi(2+\sigma^2))^{-d}\sigma^{-2\ell-4}\bigr)\) by
\cref{thm:sbfolding}(2) and \cref{thm:folding}(3). Substituting all three
bounds and \(|\E\widehat{\mathcal C}_{T,M,B}|/(2\pi(2+\sigma^2))^{-d/2}=\Theta(\sigma^{-\ell-2})\)
into \eqref{eq:ustat_decomp} yields
\[
 \SNR^2_{\mathrm{tot}}(T,M,B;d^{1/4})
 \ge\frac{c_1\,\sigma^{-2\ell-4}}{\frac{c_2}{TB}\sigma^{-4}+\frac{c_3}{TMB}\sigma^{-4}+\frac{c_4}{TM}\sigma^{-2\ell-4}}
 \ge c\,\min\!\bigl(TM,\;TB\,d^{-\lfloor k^\ast/2\rfloor}\bigr).
\]

\emph{Part~3.} Averaging \(T\) independent realizations of a biased estimator
with bias \(b_B\) and variance \(v_B\) leaves the bias \(b_B\) invariant while
reducing variance to \(v_B/T\). By \cref{thm:ess}(3), for \(|x|^2=d\) we have
\(\log(1/\eta(\sigma,x))=\frac{3d}{2\sigma^4}(1+o(1))\), so
\(B\,\eta(\sigma,x)\ge\kappa\) implies
\(\sigma^4\ge\frac{3d}{2\log(B/\kappa)}(1+o(1))\), and \cref{thm:sbfolding}(2)
caps the folded signal at \(O(\sigma^{-\ell})=O((\log(B/\kappa)/d)^{\ell/4})\).
\end{proof}

\begin{proof}[Proof of \cref{thm:subspace}]
\emph{Part~1.} Rotate coordinates so that \(U=[e_1,\dots,e_r]\). Write
\(x=(t,x_\perp)\in\R^r\times\R^{d-r}\). Both \(P_0\) and \(Q_0\) are product
measures whose \((d-r)\)-dimensional orthogonal marginals equal
\(N(0,\Id_{d-r})\). Consequently \(p_\sigma(x)=p_\sigma^{(r)}(t)\,q_\sigma^\perp(x_\perp)\)
and \(q_\sigma(x)=q_\sigma^{(r)}(t)\,q_\sigma^\perp(x_\perp)\), so
\(\log(p_\sigma/q_\sigma)(x)=\log(p_\sigma^{(r)}/q_\sigma^{(r)})(t)\) depends
only on \(t=U^\top x\). Differentiating via \cref{prop:tweedie} gives
\(V^\sigma(x)=\sigma^2\nabla\log(p_\sigma/q_\sigma)(x)=U\,v_\sigma(U^\top x)\).

\emph{Part~2.} Because \(\E e^{c|Z|^2}<\infty\), the \(r\)-dimensional density
ratio \(h_\sigma(t)=p_\sigma^{(r)}(t)/q_\sigma^{(r)}(t)\) admits the
multivariate Hermite expansion
\(h_\sigma(t)=1+\sum_{|m|\ge k^\ast}\frac{c_m}{m!\,s^{|m|}}\He_m(t/s)\),
where \(s^2=1+\sigma^2\) and \(\He_m(y)=\prod_{a=1}^r\He_{m_a}(y_a)\),
converging uniformly with all derivatives on compact subsets of \(\R^r\).
Expanding \(\He_m(t/s)\) in powers of \(s^{-1}\) just as in the proof of
\cref{thm:folding}(2) shows that the leading terms of \(\sigma^2\nabla\log h_\sigma(t)\)
have degree at most one and order \(\sigma^{-\ell(k^\ast)}\), with
\(O(\sigma^{-2})\) relative error uniformly on compact sets. Applying
\cref{cor:partialtrace} on \(\R^r\) identifies \(\pi_3(t)\equiv-\frac12\Delta M_3[\cdot,\Id_r]\)
and \(\pi_4(t)=-\frac12\Delta M_4[t,\cdot,\Id_r]+\frac18\Delta M_5[\cdot,\Id_r,\Id_r]\).

\emph{Part~3.} For fixed \(r\) and \(|U^\top x|\le T\), the orthogonal
effective sample fraction satisfies
\(\eta_\perp(\sigma,x_\perp)\le\exp(-(d-r)/(2(1+\sigma^2)^2))\) by
\cref{thm:ess}(1) in dimension \(d-r\). Because \(r\) is fixed,
\(d-r\ge d/2\) for \(d\ge2r\) (and absorbing small \(d<2r\) into \(C\)).
Following the exact argument of the proof of \cref{thm:price} along the unit
vector \(v\in\operatorname{span}(U)\) with the \(r\)-dimensional bounded
factors in place of the 1-D factors gives the upper bound
\(C\,B\,d^{-\lfloor k^\ast/2\rfloor}\); when additionally \(|x|^2\le2d\) and
\(\sigma=d^{1/4}\), we have \(\eta,\eta_\perp\ge e^{-3}\) identically as in
\cref{thm:price}(2), yielding the stated lower bound.
\end{proof}

\begin{proof}[Proof of \cref{thm:encoder}]
\emph{Part~1.} Write \(\mu_t=\phi_\#Q_t\) and \(\nu=\phi_\#P_0\) on \(\R^m\).
Because \(\phi\) is \(C^2\) with bounded derivatives and \(Q_0,P_0\) are
compactly supported, \(\mu_t\) and \(\nu\) remain supported in a fixed ball on
\(\R^m\) for small \(t\), and for every smooth test function \(\psi\colon\R^m\to\R\),
\[
 \frac{d}{dt}\Big|_{t=0}\int_{\R^m}\psi(z)\,d\mu_t(z)
 =\frac{d}{dt}\Big|_{t=0}\int_{\R^D}\psi(\phi(x))\,dQ_t(x)
 =\int_{\R^D}\inner{\nabla_z\psi(\phi(x))}{J_\phi(x)v(x)}\,dQ_0(x).
\]
By the first-variation calculation of \cref{thm:flow}(1) applied on \(\R^m\) to
the density-power functional \(\mathcal F(\mu)=D_{2-\alpha}(\mu_\sigma\|\nu_\sigma)\),
its first variation is \(\psi(z)=-(S_\sigma\Psi_\alpha)(z)\) with
\(\nabla_z\psi(z)=-(S_\sigma V^\sigma_\alpha[\nu,\mu_0])(z)\). Substituting
this \(\psi\) into the pushforward identity and moving \(J_\phi(x)\) to the
left via its transpose yields
\begin{align*}
 &\frac{d}{dt}\Big|_{t=0}D_{2-\alpha}\bigl((\phi_\#Q_t)_\sigma\,\big\|\,(\phi_\#P_0)_\sigma\bigr)\\
 &\qquad=-\int_{\R^D}\inner{J_\phi(x)^\top(S_\sigma V^\sigma_\alpha[\phi_\#P_0,\phi_\#Q_0])(\phi(x))}{v(x)}\,dQ_0(x).
\end{align*}
If \(v_\phi(x)=0\) \(Q_0\)-a.e.\ and \(J_\phi(x)\) has full row rank \(m\) on
\(\operatorname{supp}(Q_0)\), then \(J_\phi(x)^\top\) is injective on \(\R^m\),
so \((S_\sigma V^\sigma_\alpha[\nu,\mu_0])(\phi(x))=0\) for \(Q_0\)-a.e.\
\(x\), i.e.\ \(S_\sigma V^\sigma_\alpha[\nu,\mu_0]=0\) \(\mu_0\)-a.e. If
\(\mu_0=\phi_\#Q_0\) has a nonzero absolutely continuous part, \cref{thm:flow}(2)
forces \(\mu_0=\nu\), i.e.\ \(\phi_\#Q_0=\phi_\#P_0\).

\emph{Part~2.} Under \cref{ass:hidden}, let
\(\bar\phi(t):=\E_{G_\perp}[\phi(tu+G_\perp)]\in L^2(N(0,1);\R^m)\). Because
\(\{\He_j/\sqrt{j!}\}_{j\ge0}\) is an orthonormal basis of \(L^2(N(0,1))\),
\[
 \bar\phi(t)=\sum_{j\ge0}\frac1{j!}\,\E_{Q_0}\bigl[\phi(X)\,\He_j(u^\top X)\bigr]\He_j(t).
\]
Since \(Z\) has the same moments as \(N(0,1)\) through order \(k^\ast-1\), we
have \(\E[\He_j(Z)]=0\) for \(1\le j<k^\ast\) and \(\E[\He_j(Z)]=c_j\) for
\(j\ge k^\ast\). Integrating against \(Z\) gives the Hermite expansion for
\(\Delta\mu_\phi=\E[\bar\phi(Z)]-\E[\bar\phi(G)]\).

Finally, when \(\phi_\#Q_0=N(\mu_\phi,\Sigma_\phi)\) and
\(\phi_\#P_0=N(\mu_\phi+\Delta\mu_\phi,\Sigma_\phi)\), exact Gaussian posterior
means give
\(m^Q_\sigma(z)=\mu_\phi+\Sigma_\phi(\Sigma_\phi+\sigma^2\Id_m)^{-1}(z-\mu_\phi)\)
and
\(m^P_\sigma(z)=\mu_\phi+\Delta\mu_\phi+\Sigma_\phi(\Sigma_\phi+\sigma^2\Id_m)^{-1}(z-\mu_\phi-\Delta\mu_\phi)\),
so
\[
 V^\sigma(z)=m^P_\sigma(z)-m^Q_\sigma(z)=\sigma^2(\Sigma_\phi+\sigma^2\Id_m)^{-1}\Delta\mu_\phi.
\]
Thus \(e_\phi^\top V^{\sigma_\phi}(z)=|\Delta\mu_\phi|+O(\norm{\Sigma_\phi}_{\mathrm{op}}|\Delta\mu_\phi|/\sigma_\phi^2)\).
At \(\sigma_\phi^4=\tr(\Sigma_\phi^2)\) with \(\sigma_\phi^2\ge2\norm{\Sigma_\phi}_{\mathrm{op}}\),
\cref{thm:laplacian}(1) gives
\(\det(\Id_m-\Sigma_\phi^2(\Sigma_\phi+\sigma_\phi^2\Id_m)^{-2})^{1/2}\ge\exp(-\tr(\Sigma_\phi^2)/\sigma_\phi^4)=e^{-1}\),
and the assumed quadratic norm bound ensures the negative-side exponential
factor is at least \(e^{-C_0}\) while \(|\Delta\mu_\phi|^2\le C_0\sigma_\phi^2\)
gives \((z-\mu_\phi-\Delta\mu_\phi)^\top M(z-\mu_\phi-\Delta\mu_\phi)\le 2C_0+2\norm{\Sigma_\phi}_{\mathrm{op}}|\Delta\mu_\phi|^2/\sigma_\phi^4\le 3C_0\),
so both \(\eta_Q\) and \(\eta_P\) lie in \([e^{-(1+3C_0)},1]\). The
anisotropic analogue of \cref{thm:ess}(2) then gives batch variance
\(e_\phi^\top(\Gamma^P+\Gamma^Q)e_\phi=\Theta\bigl(\eta^{-1}\,e_\phi^\top\Sigma_\phi e_\phi\bigr)=\Theta(e_\phi^\top\Sigma_\phi e_\phi)\)
with constants depending only on \(C_0\). Dividing
\(B(e_\phi^\top V^{\sigma_\phi})^2\) by this variance yields
\(\SNR^2_{1,B}(\sigma_\phi,z)=\Theta(B|\Delta\mu_\phi|^2/(e_\phi^\top\Sigma_\phi e_\phi))\).
\end{proof}
\section{Proofs for Section~\ref{sec:wbs}}\label{app:wbs}
\begin{proof}[Proof of \cref{prop:mixing}]
For \(t>0\) the law \(p_t\) is absolutely continuous with finite second moment.
So a transport map \(T\) with \(T\#p_t=P_0\) exists, for example Brenier's map
\citep{villani2009optimal}, and it satisfies \(\E|T(x_t)|^2=\E|x_0|^2<\infty\). By
orthogonality, \(\E|f(x_t)-x_0|^2=\mmse(t)+\E|f(x_t)-m(x_t)|^2\) for every
square-integrable \(f\), where \(m(x_t)=\E[x_0\mid x_t]\). The hypothesis
\(J_\rho(f^\ast)\le J_\rho(T)\) reads
\((1-\rho)\E|f^\ast-m|^2+\rho D(f^\ast\#p_t,P_0)\le(1-\rho)\E|T-m|^2\). Taking the
infimum over \(T\) gives both bounds. The pair \((T(x_t),m(x_t))\) couples \(P_0\)
with \(\Law(m(x_t))\), so \(\Delta(t)\ge\W^2(\Law(m(x_t)),P_0)\). The last
inequality is the lower bound of \cref{thm:horizon} with \(s=0\).
\end{proof}

\begin{proof}[Proof of \cref{thm:wbs}]
\emph{Part~1.} Let \(\psi\) be bounded and measurable, and put \(f_\varepsilon=f+\varepsilon\psi\)
and \(Q^\varepsilon=f_\varepsilon\#p_t\). All these laws are supported in a common
ball for \(|\varepsilon|\le1\). Then
\(q^\varepsilon_\sigma(y)=\E\varphi_\sigma(y-f(x_t)-\varepsilon\psi(x_t))\), and
\[
 \partial_\varepsilon q^\varepsilon_\sigma(y)\big|_0=\E\inner{\nabla_z\varphi_\sigma(y-z)|_{z=f(x_t)}}{\psi(x_t)} .
\]
This is the identity used in the proof of \cref{thm:flow}(1), with \(\psi(x_t)\)
in place of \(v(X)\). The same integration by parts gives
\(\frac{d}{d\varepsilon}D_{2-\alpha}(Q^\varepsilon_\sigma\|P_\sigma)|_0=-\E\inner{S_\sigma V^\sigma_\alpha(f(x_t))}{\psi(x_t)}\),
where \(V^\sigma_\alpha=V^\sigma_\alpha[P_0,f\#p_t]\). Also
\(\frac{d}{d\varepsilon}\E|f_\varepsilon(x_t)-x_0|^2|_0=2\E\inner{f(x_t)-x_0}{\psi(x_t)}\). Hence
\[
 \frac{d}{d\varepsilon}J_t(f_\varepsilon)\Big|_0
 =2\,\E\bigl\langle(1-\rho)(f(x_t)-x_0)-\rho\,\eta_t\,S_\sigma V^\sigma_\alpha(f(x_t)),\,\psi(x_t)\bigr\rangle .
\]
The population WBS loss with the stop-gradient has derivative
\(2(1-\rho)\E\inner{f-x_0}{\psi}+2\rho\,\E\inner{f-(f+\eta_t\widetilde V)}{\psi}\) in the same
direction, and this is the same expression when
\(\widetilde V=S_\sigma V^\sigma_\alpha\). For parametric models, take
\(\psi=\partial_\theta f\). For \(\alpha=0\) with raw evaluation, use
\cref{thm:flow}(2) in place of \cref{thm:flow}(1).

\emph{Part~2.} The functional \(D=2\eta_tD_{2-\alpha}((\cdot)_\sigma\|P_\sigma)\) is
nonnegative. It vanishes exactly when \(Q_\sigma=P_\sigma\), that is, when
\(Q=P_0\), because Gaussian smoothing is injective on laws. So \(J_t=J_\rho\) with
this \(D\), and \cref{prop:mixing} applies. For the bound, use
\((1-\rho_W)/\rho_W=(1-t)^2\sigma_{\mathrm d}^2/t^2\). For the behaviour as \(t\to0\), let
\(T\) be the optimal map from \(p_t\) to \(P_0\). Then
\(\E|T(x_t)-m(x_t)|^2\le2\E|T(x_t)-x_t|^2+2\E|x_t-m(x_t)|^2\le2\W^2(p_t,P_0)+2\E|x_t-x_0|^2\),
by Jensen's inequality for the last term.

\emph{Part~3.} At \(\rho=0\), \(J_t(f)=\mmse(t)+\E|f(x_t)-\E[x_0\mid x_t]|^2\). At
\(\rho=1\), stationarity in every bounded direction \(\psi\) forces
\(S_\sigma V^\sigma_\alpha(f(x_t))=0\) almost surely, that is,
\(S_\sigma V^\sigma_\alpha=0\) almost everywhere under \(f\#p_t\). Then
\cref{thm:flow}(4) gives \(f\#p_t=P_0\).
\end{proof}

\begin{proof}[Proof of \cref{cor:wbssafe}]
If \(y_i=x_0^{(i)}\) for all \(i\), the coupled term vanishes. With both
diagonals masked, the positives \(\{x_0^{(j)}\}_{j\ne i}\) and the negatives
\(\{y_j\}_{j\ne i}\) coincide, so the batch field is zero by
\cref{prop:diagonal}(1). With only the negative diagonal masked, the
positives also contain \(x_0^{(i)}=y_i\), and \cref{prop:diagonal}(2) applies.
Multiplying the field by \(c_B\in(0,c_{\max}]\) preserves its zeros. A constant
\(c_B\equiv c\) changes the step of part~1 of \cref{thm:wbs} from \(\eta_t\) to \(\eta_tc\).
A batch-dependent \(c_B\) multiplies only the marginal part of the update, so the
mixed update need not be the gradient of a fixed objective. RMS normalization
sets \(c_B=1/\mathrm{rms}(\widetilde V)\), which is unbounded as \(\widetilde V\to0\).
\end{proof}
\section{Numerical verification of the closed forms}\label{app:verification}

Each statement below is checked against an independent numerical quadrature and
Monte Carlo verification suite. Two latent laws are used, both
with mean \(0\) and variance \(1\):
\begin{itemize}[leftmargin=*]
\item \emph{bimodal} (\(k^\ast=4\)): \(\frac12N(-0.9,0.19)+\frac12N(0.9,0.19)\), with
\(c_4=-2(0.9)^4=-1.3122\) and \(c_5=0\);
\item \emph{skewed} (\(k^\ast=3\)): \(0.3\,N(a_1,0.5)+0.7\,N(a_2,0.5)\), where
\(a_1=\sqrt{0.5\cdot0.7/0.3}\) and \(a_2=-0.3a_1/0.7\), so that \(c_3=0.3086\).
\end{itemize}
For both laws the posterior mean, the smoothed density and the field
\(v_\sigma\) are available in closed form. Expectations under Gaussians use
\(200\)-point Gauss--Hermite quadrature.

\begin{table}[ht]
\centering
\scriptsize
\renewcommand{\arraystretch}{1.04}
\begin{tabular}{@{}>{\raggedright\arraybackslash}p{0.26\linewidth}>{\raggedright\arraybackslash}p{0.34\linewidth}>{\raggedright\arraybackslash}p{0.34\linewidth}@{}}
\toprule
Statement & prediction & computed\\
\midrule
\Cref{thm:folding}(2), bimodal & \(\sup_{|t|\le2}|\sigma^4v_\sigma-\pi_4|\to0\) at rate \(\sigma^{-2}\); \(L^2\) ratio \(\to1\) &
at \(\sigma=32\): \(\VFoldErrFour\); rate exponent \(\VFoldRateFour\); ratio \(\VFoldLtwoFour\)\\
\Cref{thm:folding}(2), skewed & \(\sup_{|t|\le2}|\sigma^2v_\sigma-\pi_3|\to0\) at rate \(\sigma^{-2}\) &
at \(\sigma=32\): \(\VFoldErrThree\); rate exponent \(\VFoldRateThree\); ratio \(\VFoldLtwoThree\)\\
\Cref{thm:sbfolding}(2), bimodal & \(\sigma^{6}w_\alpha\to\pi^{(\alpha)}_4\) at rate \(\sigma^{-2}\); linear coefficients \(0.8201,0.7381,0.6561\) at \(\alpha=0,\frac12,1\); \(\sigma^4(h-1)\to\zeta_4=c_4/8\) &
at \(\sigma=32\): error \(\VAlphaErrZero\) (\(\alpha=0\)), \(\VAlphaErrHalf\) (\(\alpha=\frac12\)); rates \(\VAlphaRateZero\), \(\VAlphaRateHalf\); coefficients \(\VAlphaLinZero,\VAlphaLinHalf,\VAlphaLinOne\); radial error \(\VAlphaRadErr\), \(\zeta_4=\VAlphaZeta\)\\
\Cref{lem:time}, bimodal, \(s=0.3\), \(\sigma=1.7\) & time-\(s\) field equals the rescaled time-zero field; \(c_j(Z_s)=\lambda_s^jc_j\) &
max field error \(\VTimeFieldErr\); max Hermite error \(\VTimeHermErr\) (\(j\le6\), \(\lambda_s=\VTimeLambda\))\\
\Cref{thm:price}, \(\alpha\in\{0,\frac12\}\), exact negative-side profile & slope \(-2\) (bimodal), \(-1\) (skewed) &
\(\alpha=0\): \(\VPriceZeroFour\), \(\VPriceZeroThree\); \(\alpha=\frac12\): \(\VPriceHalfFour\), \(\VPriceHalfThree\)\\
\Cref{thm:trichotomy}, bimodal, \(\sigma=8\), \(\varphi=(u^\top x)u\) & forward \(=0\); smoothed \(=\) quadratic identity; raw \(\approx\mu^4\sigma^{-4}=1.60\times10^{-4}\) &
forward \(\VTriFwdFour\); smoothed \(\VTriSmoothFour\) vs.\ \(\VTriQuadFour\); raw \(\VTriRawFour\)\\
\Cref{thm:trichotomy}, skewed, \(\sigma=8\), \(\varphi=u\) & forward \(=0\); smoothed \(=\) quadratic identity; raw \(\approx-c_3/(2\sigma^2)=-2.41\times10^{-3}\) &
forward \(\VTriFwdThree\); smoothed \(\VTriSmoothThree\) vs.\ \(\VTriQuadThree\); raw \(\VTriRawThree\)\\
\Cref{thm:ess}(1), \(d=256\), \(|x|^2=d\), \(4\times10^5\) samples & exact \(\eta\) at \(\sigma^4/d=0.5,1,4\) &
\(\VEssExactA/\VEssMcA\); \(\VEssExactB/\VEssMcB\); \(\VEssExactC/\VEssMcC\) (exact/Monte Carlo)\\
\Cref{thm:ess}(2), \(d=32\), \(B=2000\), \(2000\) repetitions & \(B\Var(\widehat m^Q_u)=\Gamma^Q_{uu}\) &
\(\VDeltaMc\) (Monte Carlo) vs.\ \(\VDeltaExact\) (exact)\\
\Cref{thm:price}, exact profile maximized over \(\sigma\) & slope of \(\log\max_\sigma(\SNR^2/B)\) in \(\log d\): \(-2\) (bimodal), \(-1\) (skewed) &
\(\VSnrFour\) and \(\VSnrThree\); maximizer \(\sigma^4/d=\VSnrArgFour\) and \(\VSnrArgThree\) at \(d=10^5\)\\
\Cref{thm:laplacian}, anisotropic \& Laplacian ESS &
Gaussian exact; isotropic \(\eta_{\mathrm{Lap}}(\tau{=}1)\to e^{-3/4}\); \(\tau\propto\sqrt m\to1\) &
aniso.\ Gauss (\(d{=}96\)): \(\VAnisoExact/\VAnisoMc\); iso.\ Lap.\ limit \(\VLapLimIso\) vs.\ \(\VLapLarge\); aniso.\ (\(\tau{=}2\)): \(\VLapLimAniso/\VLapMcAniso\); \(\tau{=}0.2\sqrt m\): \(\VLapFlatSqrt\)\\
\Cref{thm:total_samples}, multi-step total samples &
Hájek variance exact; \(\max_\sigma\SNR^2_{\mathrm{tot}}/(TB)\) slope \(-1\) (\(k^\ast{=}3\)), \(-2\) (\(k^\ast{=}4\)) &
Hájek rel.\ err.\ \(\VTotHajekErrOdd\) (odd), \(\VTotHajekErrEven\) (even); slopes \(\VTotSlopeThree\) and \(\VTotSlopeFour\)\\
\Cref{thm:subspace}, rank-\(2\) subspace (\(k^\ast{=}4\)) &
\(\sup_{|t|\le2}|\sigma^4v_\sigma-\pi_4|\to0\) at rate \(\sigma^{-2}\) &
at \(\sigma=32\): \(\VSubErr\); rate exponent \(\VSubRate\)\\
\Cref{thm:encoder}, encoder pullback \& order collapse &
pullback rate \(=-\E|J_\phi^\top S_\sigma V_1|^2\); ReLU collapses \(k^\ast{=}4\to1\) &
pullback FD \(\VEncPullFd\) vs.\ formula \(\VEncPullForm\); ReLU mean gap \(\VEncMeanGap\)\\
\Cref{prop:diagonal}, \(B=64\), \(d=8\), \(\sigma=1.5\) & closed form exact; outward; symmetric mask gives zero &
max error \(\VDiagErr\); min cosine \(\VDiagCos\); max symmetric field \(\VDiagSym\); mean \(\sigma^2|\widehat V|/|y_i-\bar y_i|\): \(\VDiagRatioOne\) (\(\alpha=1\)), \(\VDiagRatioZero\) (\(\alpha=0\))\\
\Cref{thm:horizon}, bimodal, \(10^6\) samples & lower \(\le\W^2\le\) upper at \((t,s)=(0.8,0.4)\); equality at \((1,0)\) &
\(\VHorLower\le\VHorWtwo\le\VHorUpper\); at \((1,0)\): \(\VHorEndWtwo\) vs.\ \(\VHorEndUpper\)\\
\Cref{thm:horizon}, Gaussian data & lower bound attained &
\(\W^2=\VHorGaussWtwo\) vs.\ lower \(\VHorGaussLower\)\\
\Cref{prop:chain}, \(s=0.5\) & chained variance \(1\); target and restart \(0.5\) &
\(\VRestartChain\); \(\VRestartTarget\); \(\VRestartRestart\)\\
\Cref{thm:flow}(1),(3), 1-D grid & noise-injected rate \(=-\E|S_\sigma V_1|^2\); plain rate \(=-\E\inner{S_\sigma V_1}{V_1}\neq-\E|V_1|^2\) &
noise-injected: \(\VFlowInjFd\) (finite difference) vs.\ \(\VFlowInjFormula\); plain: \(\VFlowPlainFd\) vs.\ \(\VFlowPlainFormula\), against \(\VFlowPlainNaive\)\\
\bottomrule
\end{tabular}
\caption{Verification of closed forms. Monte Carlo entries carry sampling error
of a few percent; quadrature entries are accurate to the displayed digits.}
\label{tab:verification}
\end{table}

The one-dimensional gradient-flow check uses
\(P_0=\frac12N(-1.5,0.09)+\frac12N(1.5,0.09)\),
\(Q_0=0.7\,N(-0.2,0.0625)+0.3\,N(0.9,0.04)\) and \(\sigma=0.6\) on a grid of
spacing \(0.005\). It compares a central finite difference of
\(\KL(Q_\sigma\|P_\sigma)\) along the continuity equation with the first-variation
formula of \cref{thm:flow}. The Monte Carlo estimates of \(\eta\) at
\(\sigma^4/d=0.5\) are biased upward by the heavy right tail of \(W^2\), which
is the effective-sample-size problem of \cref{thm:ess} itself.


\begin{thebibliography}{50}
\providecommand{\natexlab}[1]{#1}
\providecommand{\url}[1]{\texttt{#1}}
\expandafter\ifx\csname urlstyle\endcsname\relax
  \providecommand{\doi}[1]{doi: #1}\else
  \providecommand{\doi}{doi: \begingroup \urlstyle{rm}\Url}\fi

\bibitem[Abramowitz and Stegun(1964)]{abramowitz1964handbook}
Milton Abramowitz and Irene~A. Stegun.
\newblock \emph{Handbook of Mathematical Functions with Formulas, Graphs, and
  Mathematical Tables}, volume~55 of \emph{Applied Mathematics Series}.
\newblock National Bureau of Standards, 1964.

\bibitem[Ambrosio et~al.(2008)Ambrosio, Gigli, and Savar{\'e}]{ags2008}
Luigi Ambrosio, Nicola Gigli, and Giuseppe Savar{\'e}.
\newblock \emph{Gradient Flows in Metric Spaces and in the Space of Probability
  Measures}.
\newblock Lectures in Mathematics ETH Z{\"u}rich. Birkh{\"a}user, 2 edition,
  2008.

\bibitem[Arbel et~al.(2019)Arbel, Korba, Salim, and Gretton]{arbel2019mmdflow}
Michael Arbel, Anna Korba, Adil Salim, and Arthur Gretton.
\newblock Maximum mean discrepancy gradient flow.
\newblock In \emph{Advances in Neural Information Processing Systems}, 2019.
\newblock URL \url{https://arxiv.org/abs/1906.04370}.

\bibitem[Basu et~al.(1998)Basu, Harris, Hjort, and Jones]{basu1998dpd}
Ayanendranath Basu, Ian~R. Harris, Nils~L. Hjort, and M.~C. Jones.
\newblock Robust and efficient estimation by minimising a density power
  divergence.
\newblock \emph{Biometrika}, 85\penalty0 (3):\penalty0 549--559, 1998.
\newblock \doi{10.1093/biomet/85.3.549}.

\bibitem[Ben~Arous et~al.(2021)Ben~Arous, Gheissari, and Jagannath]{bgj2021}
G{\'e}rard Ben~Arous, Reza Gheissari, and Aukosh Jagannath.
\newblock Online stochastic gradient descent on non-convex losses from
  high-dimensional inference.
\newblock \emph{Journal of Machine Learning Research}, 22\penalty0
  (106):\penalty0 1--51, 2021.
\newblock URL \url{https://arxiv.org/abs/2003.10409}.

\bibitem[Bi{\'n}kowski et~al.(2018)Bi{\'n}kowski, Sutherland, Arbel, and
  Gretton]{binkowski2018kid}
Miko{\l}aj Bi{\'n}kowski, Danica~J. Sutherland, Michael Arbel, and Arthur
  Gretton.
\newblock Demystifying {MMD} {GANs}.
\newblock In \emph{International Conference on Learning Representations}, 2018.
\newblock URL \url{https://arxiv.org/abs/1801.01401}.

\bibitem[Cao et~al.(2026)Cao, Wei, and Liu]{cao2026gradientflow}
Jiarui Cao, Zixuan Wei, and Yuxin Liu.
\newblock Gradient flow drifting: Generative modeling via {W}asserstein
  gradient flows of {KDE}-approximated divergences, 2026.
\newblock URL \url{https://arxiv.org/abs/2603.10592}.

\bibitem[Carrillo et~al.(2019)Carrillo, Craig, and
  Patacchini]{carrillo2019blob}
Jos{\'e}~Antonio Carrillo, Katy Craig, and Francesco~S. Patacchini.
\newblock A blob method for diffusion.
\newblock \emph{Calculus of Variations and Partial Differential Equations},
  58\penalty0 (2):\penalty0 53, 2019.
\newblock \doi{10.1007/s00526-019-1486-3}.

\bibitem[Chatterjee and Diaconis(2018)]{chatterjee2018is}
Sourav Chatterjee and Persi Diaconis.
\newblock The sample size required in importance sampling.
\newblock \emph{The Annals of Applied Probability}, 28\penalty0 (2):\penalty0
  1099--1135, 2018.
\newblock \doi{10.1214/17-AAP1326}.

\bibitem[Chazal et~al.(2026)Chazal, Wang, N{\"u}sken, and
  Korba]{chazal2026steintransport}
Cl{\'e}mentine Chazal, Linfeng Wang, Nikolas N{\"u}sken, and Anna Korba.
\newblock {S}tein transport for generative data augmentation, 2026.
\newblock URL \url{https://arxiv.org/abs/2612.12733}.

\bibitem[Cheng(1995)]{cheng1995meanshift}
Yizong Cheng.
\newblock Mean shift, mode seeking, and clustering.
\newblock \emph{IEEE Transactions on Pattern Analysis and Machine
  Intelligence}, 17\penalty0 (8):\penalty0 790--799, 1995.
\newblock \doi{10.1109/34.400568}.

\bibitem[Chwialkowski et~al.(2016)Chwialkowski, Strathmann, and
  Gretton]{chwialkowski2016kernel}
Kacper Chwialkowski, Heiko Strathmann, and Arthur Gretton.
\newblock A kernel test of goodness of fit.
\newblock In \emph{International Conference on Machine Learning}, 2016.
\newblock URL \url{https://arxiv.org/abs/1602.02964}.

\bibitem[Comaniciu and Meer(2002)]{comaniciu2002meanshift}
Dorin Comaniciu and Peter Meer.
\newblock Mean shift: A robust approach toward feature space analysis.
\newblock \emph{IEEE Transactions on Pattern Analysis and Machine
  Intelligence}, 24\penalty0 (5):\penalty0 603--619, 2002.
\newblock \doi{10.1109/34.1000236}.

\bibitem[Damian et~al.(2023)Damian, Nichani, Ge, and Lee]{damian2023smoothing}
Alex Damian, Eshaan Nichani, Rong Ge, and Jason~D. Lee.
\newblock Smoothing the landscape boosts the signal for {SGD}: Optimal sample
  complexity for learning single index models.
\newblock In \emph{Advances in Neural Information Processing Systems}, 2023.
\newblock URL \url{https://arxiv.org/abs/2305.10633}.

\bibitem[Damian et~al.(2024)Damian, Pillaud-Vivien, Lee, and
  Bruna]{damian2024gaps}
Alex Damian, Loucas Pillaud-Vivien, Jason~D. Lee, and Joan Bruna.
\newblock Computational-statistical gaps in {G}aussian single-index models.
\newblock In \emph{Conference on Learning Theory}, 2024.
\newblock URL \url{https://arxiv.org/abs/2403.05529}.

\bibitem[Deng et~al.(2026)Deng, Li, Li, Du, and He]{deng2026drifting}
Mingyang Deng, He~Li, Tianhong Li, Yilun Du, and Kaiming He.
\newblock Generative modeling via drifting.
\newblock In \emph{Advances in Neural Information Processing Systems}, 2026.
\newblock URL \url{https://arxiv.org/abs/2602.04770}.

\bibitem[Diakonikolas et~al.(2017)Diakonikolas, Kane, and Stewart]{dks2017}
Ilias Diakonikolas, Daniel~M. Kane, and Alistair Stewart.
\newblock Statistical query lower bounds for robust estimation of
  high-dimensional {G}aussians and {G}aussian mixtures.
\newblock In \emph{IEEE Symposium on Foundations of Computer Science}, 2017.
\newblock URL \url{https://arxiv.org/abs/1611.03473}.

\bibitem[Efron(2011)]{efron2011tweedie}
Bradley Efron.
\newblock Tweedie's formula and selection bias.
\newblock \emph{Journal of the American Statistical Association}, 106\penalty0
  (496):\penalty0 1602--1614, 2011.
\newblock \doi{10.1198/jasa.2011.tm11181}.

\bibitem[Fukunaga and Hostetler(1975)]{fukunaga1975meanshift}
Keinosuke Fukunaga and Larry~D. Hostetler.
\newblock The estimation of the gradient of a density function, with
  applications in pattern recognition.
\newblock \emph{IEEE Transactions on Information Theory}, 21\penalty0
  (1):\penalty0 32--40, 1975.
\newblock \doi{10.1109/TIT.1975.1055330}.

\bibitem[Gorham and Mackey(2015)]{gorham2015stein}
Jackson Gorham and Lester Mackey.
\newblock Measuring sample quality with {S}tein's method.
\newblock In \emph{Advances in Neural Information Processing Systems}, 2015.
\newblock URL \url{https://arxiv.org/abs/1506.03039}.

\bibitem[Heusel et~al.(2017)Heusel, Ramsauer, Unterthiner, Nessler, and
  Hochreiter]{heusel2017fid}
Martin Heusel, Hubert Ramsauer, Thomas Unterthiner, Bernhard Nessler, and Sepp
  Hochreiter.
\newblock {GANs} trained by a two time-scale update rule converge to a local
  {Nash} equilibrium.
\newblock In \emph{Advances in Neural Information Processing Systems}, 2017.
\newblock URL \url{https://arxiv.org/abs/1706.08500}.

\bibitem[Ho et~al.(2020)Ho, Jain, and Abbeel]{ho2020ddpm}
Jonathan Ho, Ajay Jain, and Pieter Abbeel.
\newblock Denoising diffusion probabilistic models.
\newblock In \emph{Advances in Neural Information Processing Systems}, 2020.
\newblock URL \url{https://arxiv.org/abs/2006.11239}.

\bibitem[Hyv{\"a}rinen(2005)]{hyvarinen2005scorematching}
Aapo Hyv{\"a}rinen.
\newblock Estimation of non-normalized statistical models by score matching.
\newblock \emph{Journal of Machine Learning Research}, 6:\penalty0 695--709,
  2005.

\bibitem[Jordan et~al.(1998)Jordan, Kinderlehrer, and Otto]{jko1998}
Richard Jordan, David Kinderlehrer, and Felix Otto.
\newblock The variational formulation of the {F}okker--{P}lanck equation.
\newblock \emph{SIAM Journal on Mathematical Analysis}, 29\penalty0
  (1):\penalty0 1--17, 1998.
\newblock \doi{10.1137/S0036141096303359}.

\bibitem[Karras et~al.(2022)Karras, Aittala, Aila, and Laine]{karras2022edm}
Tero Karras, Miika Aittala, Timo Aila, and Samuli Laine.
\newblock Elucidating the design space of diffusion-based generative models.
\newblock In \emph{Advances in Neural Information Processing Systems}, 2022.
\newblock URL \url{https://arxiv.org/abs/2206.00364}.

\bibitem[Kim et~al.(2024)Kim, Lai, Liao, Murata, Takida, Uesaka, He, Mitsufuji,
  and Ermon]{kim2024ctm}
Dongjun Kim, Chieh-Hsin Lai, Wei-Hsiang Liao, Naoki Murata, Yuhta Takida,
  Toshimitsu Uesaka, Yutong He, Yuki Mitsufuji, and Stefano Ermon.
\newblock Consistency trajectory models: Learning probability flow {ODE}
  trajectory of diffusion.
\newblock In \emph{International Conference on Learning Representations}, 2024.
\newblock URL \url{https://arxiv.org/abs/2310.02279}.

\bibitem[Krizhevsky(2009)]{krizhevsky2009cifar}
Alex Krizhevsky.
\newblock Learning multiple layers of features from tiny images.
\newblock Technical report, University of Toronto, 2009.

\bibitem[Kynk{\"a}{\"a}nniemi et~al.(2019)Kynk{\"a}{\"a}nniemi, Karras, Laine,
  Lehtinen, and Aila]{kynkaanniemi2019pr}
Tuomas Kynk{\"a}{\"a}nniemi, Tero Karras, Samuli Laine, Jaakko Lehtinen, and
  Timo Aila.
\newblock Improved precision and recall metric for assessing generative models.
\newblock In \emph{Advances in Neural Information Processing Systems}, 2019.
\newblock URL \url{https://arxiv.org/abs/1904.06991}.

\bibitem[Lai et~al.(2026)Lai, Nguyen, Murata, Takida, Uesaka, Mitsufuji, Ermon,
  and Tao]{lai2026unified}
Chieh-Hsin Lai, Bac Nguyen, Naoki Murata, Yuhta Takida, Toshimitsu Uesaka, Yuki
  Mitsufuji, Stefano Ermon, and Molei Tao.
\newblock A unified view of score-based and drifting models, 2026.
\newblock URL \url{https://arxiv.org/abs/2603.07514}.

\bibitem[Li et~al.(2015)Li, Swersky, and Zemel]{li2015gmmn}
Yujia Li, Kevin Swersky, and Richard Zemel.
\newblock Generative moment matching networks.
\newblock In \emph{International Conference on Machine Learning}, 2015.
\newblock URL \url{https://arxiv.org/abs/1502.02761}.

\bibitem[Li and Zhu(2026)]{li2026longshort}
Zhiqi Li and Bo~Zhu.
\newblock A long-short flow-map perspective for drifting models, 2026.
\newblock URL \url{https://arxiv.org/abs/2602.20463}.

\bibitem[Lipman et~al.(2023)Lipman, Chen, Ben-Hamu, Nickel, and
  Le]{lipman2023flow}
Yaron Lipman, Ricky T.~Q. Chen, Heli Ben-Hamu, Maximilian Nickel, and Matt Le.
\newblock Flow matching for generative modeling.
\newblock In \emph{International Conference on Learning Representations}, 2023.
\newblock URL \url{https://arxiv.org/abs/2210.02747}.

\bibitem[Liu and Wang(2016)]{liu2016svgd}
Qiang Liu and Dilin Wang.
\newblock {S}tein variational gradient descent: A general purpose {B}ayesian
  inference algorithm.
\newblock In \emph{Advances in Neural Information Processing Systems}, 2016.
\newblock URL \url{https://arxiv.org/abs/1608.04471}.

\bibitem[Liu et~al.(2016)Liu, Lee, and Jordan]{liu2016ksd}
Qiang Liu, Jason~D. Lee, and Michael~I. Jordan.
\newblock A kernelized {S}tein discrepancy for goodness-of-fit tests.
\newblock In \emph{International Conference on Machine Learning}, 2016.
\newblock URL \url{https://arxiv.org/abs/1602.03253}.

\bibitem[Liu et~al.(2023)Liu, Gong, and Liu]{liu2023rectified}
Xingchao Liu, Chengyue Gong, and Qiang Liu.
\newblock Flow straight and fast: Learning to generate and transfer data with
  rectified flow.
\newblock In \emph{International Conference on Learning Representations}, 2023.
\newblock URL \url{https://arxiv.org/abs/2209.03003}.

\bibitem[Oquab et~al.(2024)Oquab, Darcet, Moutakanni, Vo, Szafraniec, Khalidov,
  Fernandez, Haziza, Massa, El-Nouby, Assran, Ballas, Galuba, Howes, Huang, Li,
  Misra, Rabbat, Sharma, Synnaeve, Xu, Jegou, Mairal, Labatut, Joulin, and
  Bojanowski]{oquab2024dinov2}
Maxime Oquab, Timoth{\'e}e Darcet, Th{\'e}o Moutakanni, Huy Vo, Marc
  Szafraniec, Vasil Khalidov, Pierre Fernandez, Daniel Haziza, Francisco Massa,
  Alaaeldin El-Nouby, Mahmoud Assran, Nicolas Ballas, Wojciech Galuba, Russell
  Howes, Po-Yao Huang, Shang-Wen Li, Ishan Misra, Michael Rabbat, Vasu Sharma,
  Gabriel Synnaeve, Hu~Xu, Herv{\'e} Jegou, Julien Mairal, Patrick Labatut,
  Armand Joulin, and Piotr Bojanowski.
\newblock {DINOv2}: Learning robust visual features without supervision.
\newblock \emph{Transactions on Machine Learning Research}, 2024.
\newblock URL \url{https://arxiv.org/abs/2304.07193}.

\bibitem[Polyanskiy and Wu(2025)]{polyanskiy2025information}
Yury Polyanskiy and Yihong Wu.
\newblock \emph{Information Theory: From Coding to Learning}.
\newblock Cambridge University Press, 2025.

\bibitem[Robbins(1956)]{robbins1956empirical}
Herbert Robbins.
\newblock An empirical {B}ayes approach to statistics.
\newblock In Jerzy Neyman, editor, \emph{Proceedings of the Third Berkeley
  Symposium on Mathematical Statistics and Probability, Volume 1}, pages
  157--163. University of California Press, 1956.

\bibitem[Song et~al.(2021)Song, Sohl-Dickstein, Kingma, Kumar, Ermon, and
  Poole]{song2021sde}
Yang Song, Jascha Sohl-Dickstein, Diederik~P. Kingma, Abhishek Kumar, Stefano
  Ermon, and Ben Poole.
\newblock Score-based generative modeling through stochastic differential
  equations.
\newblock In \emph{International Conference on Learning Representations}, 2021.
\newblock URL \url{https://arxiv.org/abs/2011.13456}.

\bibitem[Song et~al.(2023)Song, Dhariwal, Chen, and
  Sutskever]{song2023consistency}
Yang Song, Prafulla Dhariwal, Mark Chen, and Ilya Sutskever.
\newblock Consistency models.
\newblock In \emph{International Conference on Machine Learning}, 2023.
\newblock URL \url{https://arxiv.org/abs/2303.01469}.

\bibitem[Stein et~al.(2023)Stein, Cresswell, Hosseinzadeh, Sui, Ross,
  Villecroze, Liu, Caterini, Taylor, and Loaiza-Ganem]{stein2023exposing}
George Stein, Jesse~C. Cresswell, Rasa Hosseinzadeh, Yi~Sui, Brendan~Leigh
  Ross, Valentin Villecroze, Zhaoyan Liu, Anthony~L. Caterini, J.~Eric~T.
  Taylor, and Gabriel Loaiza-Ganem.
\newblock Exposing flaws of generative model evaluation metrics and their
  unfair treatment of diffusion models.
\newblock In \emph{Advances in Neural Information Processing Systems}, 2023.
\newblock URL \url{https://arxiv.org/abs/2306.04675}.

\bibitem[Tan and Le(2019)]{tan2019efficientnet}
Mingxing Tan and Quoc Le.
\newblock {EfficientNet}: Rethinking model scaling for convolutional neural
  networks.
\newblock In \emph{International Conference on Machine Learning}, 2019.
\newblock URL \url{https://arxiv.org/abs/1905.11946}.

\bibitem[Tan and Vershynin(2018)]{tan2018ngca}
Yan~Shuo Tan and Roman Vershynin.
\newblock Polynomial time and sample complexity for non-{G}aussian component
  analysis: Spectral methods.
\newblock In \emph{Conference on Learning Theory}, 2018.
\newblock URL \url{https://arxiv.org/abs/1704.01041}.

\bibitem[Turan et~al.(2026)Turan, Dufour, and Ovsjanikov]{turan2026drifting}
Erkan Turan, Nicolas Dufour, and Maks Ovsjanikov.
\newblock Generative drifting is secretly score matching: a spectral and
  variational perspective, 2026.
\newblock URL \url{https://arxiv.org/abs/2603.09936}.

\bibitem[Villani(2009)]{villani2009optimal}
C{\'e}dric Villani.
\newblock \emph{Optimal Transport: Old and New}, volume 338 of
  \emph{Grundlehren der mathematischen Wissenschaften}.
\newblock Springer, 2009.

\bibitem[Vincent(2011)]{vincent2011connection}
Pascal Vincent.
\newblock A connection between score matching and denoising autoencoders.
\newblock \emph{Neural Computation}, 23\penalty0 (7):\penalty0 1661--1674,
  2011.
\newblock \doi{10.1162/NECO_a_00142}.

\bibitem[Wang(2026)]{wang2026denoising}
Rui Wang.
\newblock Denoising is {S}tein: Moment access and a resource hierarchy for
  learning hidden structure in diffusion models, 2026.
\newblock URL \url{https://arxiv.org/abs/2611.04043}.

\bibitem[Weber(2023)]{weber2023scorediff}
Romann~M. Weber.
\newblock The score-difference flow for implicit generative modeling.
\newblock \emph{Transactions on Machine Learning Research}, 2023.
\newblock URL \url{https://arxiv.org/abs/2304.12906}.

\bibitem[Yin et~al.(2024)Yin, Gharbi, Zhang, Shechtman, Durand, Freeman, and
  Park]{yin2024dmd}
Tianwei Yin, Micha{\"e}l Gharbi, Richard Zhang, Eli Shechtman, Fr{\'e}do
  Durand, William~T. Freeman, and Taesung Park.
\newblock One-step diffusion with distribution matching distillation.
\newblock In \emph{IEEE/CVF Conference on Computer Vision and Pattern
  Recognition}, 2024.
\newblock URL \url{https://arxiv.org/abs/2311.18828}.

\bibitem[Zhou et~al.(2025)Zhou, Ermon, and Song]{zhou2025imm}
Linqi Zhou, Stefano Ermon, and Jiaming Song.
\newblock Inductive moment matching.
\newblock In \emph{International Conference on Machine Learning}, 2025.
\newblock URL \url{https://arxiv.org/abs/2503.07565}.

\end{thebibliography}
\end{document}